\newif\ifarxiv
\ifdefined\aaaicameraready\arxivfalse\else\arxivtrue\fi
\documentclass[letterpaper]{article} %
\usepackage{aaai2027}  %
\usepackage[hyphens]{url}  %
\usepackage{graphicx} %
\usepackage{natbib}  %
\usepackage{caption} %
\usepackage{algorithm}
\usepackage{algpseudocode}
\usepackage{amsmath}
\usepackage{amssymb}   %
\usepackage{newfloat}
\usepackage{listings}
\DeclareCaptionStyle{ruled}{labelfont=normalfont,labelsep=colon,strut=off} %
\floatstyle{ruled}
\newfloat{listing}{tb}{lst}{}
\floatname{listing}{Listing}
\usepackage{booktabs}
\usepackage{pifont}

\newcommand{\cmark}{\textcolor{green!50!black}{\ding{51}}}
\newcommand{\xmark}{\textcolor{red!70!black}{\ding{55}}}
\newcommand{\pmark}{\textcolor{orange!85!black}{\ding{108}}}

\graphicspath{{Figures/}}
\title{Agent2Figure: Evidence-Grounded Scientific Figure Generation via Geometry Compilation to Editable Vectors}
\ifarxiv
\author{
    Guian Fang\textsuperscript{\rm 1},
    Mengsha Liu\textsuperscript{\rm 2},
    Mike Zheng Shou\textsuperscript{\rm 1}\thanks{Corresponding author.}
}
\else
\author{
    Guian Fang\textsuperscript{\rm 1},
    Mengsha Liu\textsuperscript{\rm 2}
}
\fi
\affiliations{
    \textsuperscript{\rm 1}Show Lab, National University of Singapore\\
    \textsuperscript{\rm 2}Nanyang Technological University\\
    guianfang@u.nus.edu
}
\ifarxiv\nocopyright\fi

\begin{document}

\maketitle

\begin{abstract}
Automatically generating scientific method figures requires both content faithfulness and geometric correctness. Existing approaches fall into two families: one directly produces non-editable raster images, while the other generates vector code but asks the model to predict absolute coordinates, which is where layout errors originate and where they are hardest to repair automatically. We propose Agent2Figure, which reformulates method-figure generation as a compilation process that separates semantic decisions from geometric solving. A language model first produces FigureSpec, a typed, evidence-grounded intermediate representation that describes visual elements, semantic relations, grouping constraints, and their source text in the paper, but contains no coordinates. A deterministic geometry compiler then solves all element positions, connection anchors, and orthogonal paths, so that alignment, non-overlap, and port-to-port connection hold by construction for every object it constrains and every relation FigureSpec declares. A geometry checker and a vision--language reviewer diagnose residual issues, after which the system patches FigureSpec and recompiles rather than editing the final image. On PaperBananaBench (292 samples), Agent2Figure reaches an overall score of 63.9 against 57.4 for PaperBanana under the same judge, on a scale where the author's own figure is 50 by construction, and lowers the alignment, non-orthogonality, and connector-crossing error rates to 3.4\%, 7.2\%, and 1.7\%.

\end{abstract}

\begin{links}
    \link{Project page}{https://enderfga.cn/Agent2Figure}
    \link{Code}{https://github.com/Enderfga/Agent2Figure}
\end{links}

\section{Introduction}

Scientific method figures are structured compressions of the research methodology described in a paper. A high-quality method figure must not only faithfully cover the paper's content with a clear visual hierarchy, but also ensure geometric correctness: overlapping modules, disconnected arrows, and misaligned baselines can alter the reader's understanding of the method's logic. Simultaneously achieving content faithfulness, visual quality, and structural correctness is the central challenge in automatic scientific figure generation, and the primary focus of this paper.

Recent automated figure generation systems have evolved along two main lines. One family of methods leverages vision--language models or image generation models to directly synthesize scientific illustrations~\cite{zhu2026paperbanana,zhu2026autofigure,zhang2025scimage,chang2025sridbench}; these typically achieve good overall visual appearance, but suffer from text distortion, non-editable elements, and local structural errors that are difficult to precisely repair. The other family generates TikZ, SVG, XML, or presentation scripts~\cite{belouadi2024automatikz,belouadi2024detikzify,rodriguez2025starvector,greisinger2026tikzilla,huang2026scifig,lin2026autofigureedit,wu2025chat2svg,shao2026livefigure}, providing editable output, but still asks the model to predict absolute coordinates, object sizes, and connector endpoints, which is where structural errors begin.
 
Our key observation is that \emph{semantic decisions and geometric decisions should not be handled by the same generative mechanism}. Language models excel at determining what a figure should contain and how elements relate, yet holding dozens of precise alignment, spacing, and routing constraints at once is work that suits a deterministic compiler.
 
\begin{figure*}[t]
    \centering
    \includegraphics[width=\textwidth]{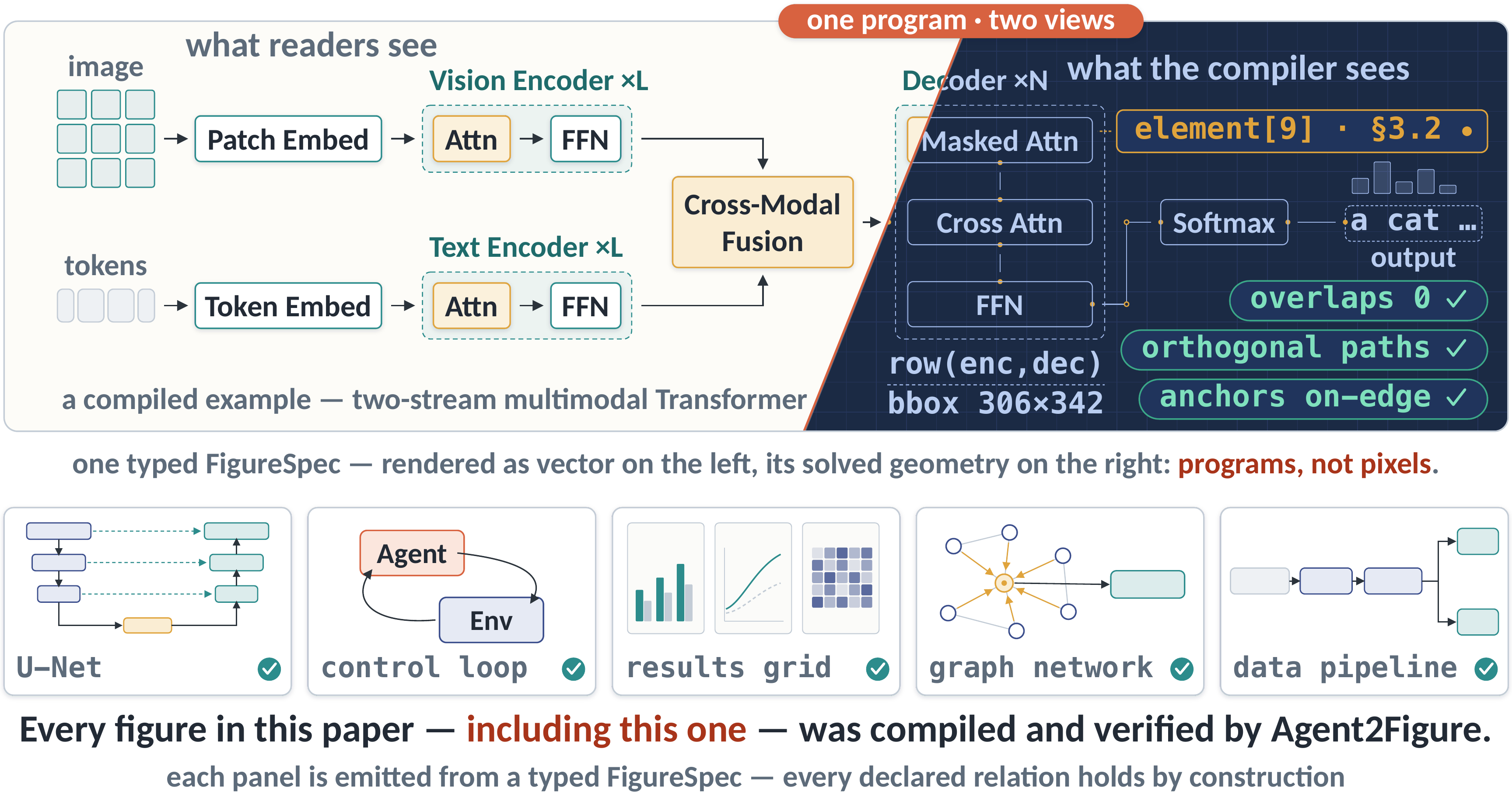}
    \caption{
        \textbf{Agent2Figure compiles paper text into editable vector method figures.}
        Top: one FigureSpec seen two ways, as the delivered vector figure (left) and as the compiler's structural view of bounding boxes, connection anchors, and verification results (right).
        Bottom: five further examples, namely encoder--decoder, control loop, result grid, graph network, and data pipeline.
        This figure was produced by Agent2Figure.
    }
    \label{fig:teaser}
\end{figure*}

\begin{figure*}[!t]
    \centering
    \includegraphics[width=\textwidth]{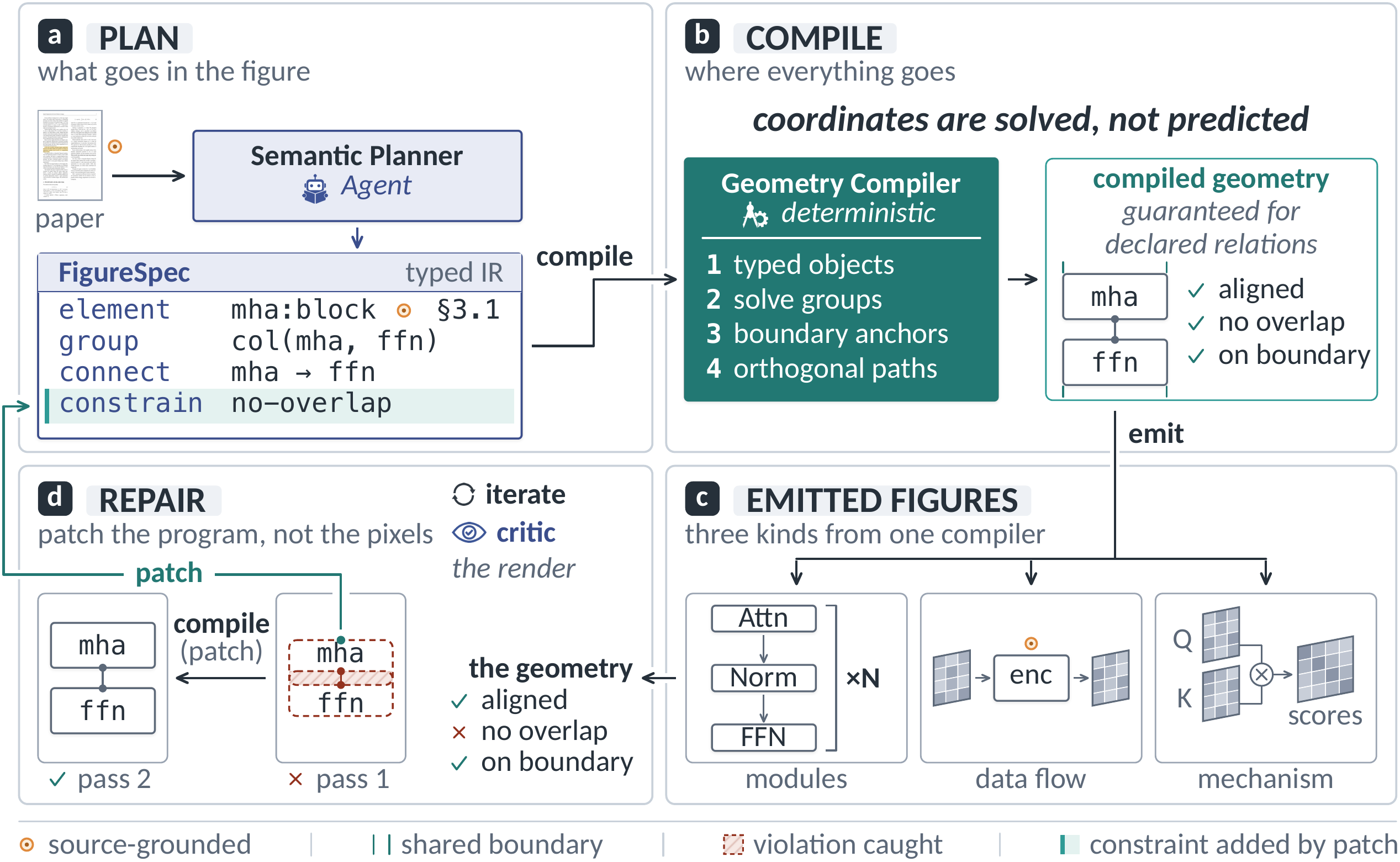}
    \caption{
        \textbf{Agent2Figure separates content decisions from geometric solving and repairs at the program level.}
        (a)~The planner turns the paper into FigureSpec: elements, groups, connections, constraints, with source spans, no coordinates.
        (b)~The compiler solves positions; alignment and non-overlap hold by construction.
        (c)~One compiler emits module stacks, data-flow chains, and mechanism panels.
        (d)~A checker and a reviewer flag violations, repaired by patching the spec and recompiling.
    }
    \label{fig:framework}
\end{figure*}

Building on this observation, we propose \textbf{Agent2Figure}, which reformulates the generation of method figures from papers as a compilation process from visual plans to vector graphics. Given the paper text and a target caption, a language model generates a typed, evidence-grounded visual program called \textbf{FigureSpec}: it records panels, elements, relations, and source spans, but contains no final pixel coordinates. A deterministic geometry compiler then translates FigureSpec into structured SVG. A geometry checker and a vision--language reviewer diagnose the result; modifications are applied as FigureSpec patches and recompiled, rather than directly altering the final image. Both Figure~\ref{fig:teaser} and Figure~\ref{fig:framework} are automatically generated by this framework.
 
Table~\ref{tab:comparison} compares Agent2Figure with representative systems along six design dimensions, each of which existing systems advance only in part.
 
\begin{table*}[t]
    \centering
    \small
    \setlength{\tabcolsep}{5pt}

    \begin{tabular}{l cccccc}
        \toprule
        \textbf{Method}
          & \textbf{Struct.\ IR}
          & \textbf{Grounding}
          & \textbf{Det.\ Geo.}
          & \textbf{Editable}
          & \textbf{Spec Repair}
          & \textbf{Ref-free Audit} \\
        \midrule
        PaperBanana~\cite{zhu2026paperbanana}
          & \pmark & \xmark & \xmark & \xmark & \xmark & \xmark \\
        AutomaTikZ~\cite{belouadi2024automatikz}
          & \xmark & \xmark & \xmark & \cmark & \xmark & \xmark \\
        Paper2Figure~\cite{han2026paper2figure}
          & \cmark & \xmark & \xmark & \cmark & \pmark & \xmark \\
        SciFig~\cite{huang2026scifig}
          & \cmark & \xmark & \xmark & \cmark & \pmark & \pmark \\
        AutoFigure-Edit~\cite{lin2026autofigureedit}
          & \pmark & \xmark & \xmark & \cmark & \xmark & \xmark \\
        FigAgent~\cite{li2026figagent}
          & \pmark & \xmark & \xmark & \cmark & \pmark & \xmark \\
        Paper2SysArch~\cite{guo2026paper2sysarch}
          & \cmark & \xmark & \pmark & \cmark & \pmark & \pmark \\
        GeoSVG-RL~\cite{li2026geosvgrl}
          & \pmark & \xmark & \xmark & \cmark & \xmark & \cmark \\
        \midrule
        \textbf{Agent2Figure}
          & \textbf{\cmark}
          & \textbf{\cmark}
          & \textbf{\cmark}
          & \textbf{\cmark}
          & \textbf{\cmark}
          & \textbf{\cmark} \\
        \bottomrule
    \end{tabular}
        \caption{
        \textbf{Agent2Figure is the only system that meets all six design dimensions.}
        Struct.\ IR: a structured intermediate representation. Grounding: elements bound to paper source text. Det.\ Geo.: deterministic geometry guarantees. Editable: element-wise editable vector output. Spec Repair: spec-level repair with recompilation. Ref-free Audit: reference-free structural audit.
        \cmark\ fully, \pmark\ partially, \xmark\ not satisfied, assigned from each system's own published description.
    }
    \label{tab:comparison}
\end{table*}

The main contributions of this paper are as follows:
\begin{itemize}
    \item \textbf{FigureSpec: an evidence-grounded visual intermediate representation.}
    We formulate scientific method-figure generation as a compilation process from a structured visual specification to vector graphics, and propose FigureSpec, which separates the semantic structure of a figure from its final geometry, with every non-decorative element explicitly linked to its source text in the paper.
 
    \item \textbf{Deterministic geometry compiler.}
    We implement rows, columns, grids, hierarchical nesting, boundary anchoring, and orthogonal routing as solver constraints, and emit the solved layout as editable SVG and PDF, so that alignment, non-overlap, and port-to-port connection hold by construction for every object the compiler constrains and every relation the specification declares.
 
    \item \textbf{Design knowledge encoding and program-level refinement.}
    We encode design knowledge (composition templates, color schemes~\cite{harrower2003colorbrewer}, and principles of visual encoding~\cite{cleveland1984graphical}) as reusable rules, and combine a geometry checker with a vision--language reviewer to iteratively repair issues at the FigureSpec level.
 
    \item \textbf{Structural evaluation and systematic experiments.}
We introduce layout-correctness metrics targeting overlap and alignment, and conduct systematic experiments on PaperBananaBench where Agent2Figure surpasses public baselines; ablation studies isolate the effect of the compiler, the refinement loop, and evidence grounding.
\end{itemize}
 
\section{Related Work}
\label{sec:related_work}
 
We position Agent2Figure along four research threads, using the six design dimensions in Table~\ref{tab:comparison} to delineate the capability boundaries of each category.
 
\paragraph{Scientific method-figure generation.}
PaperBanana~\cite{zhu2026paperbanana} and AutoFigure~\cite{zhu2026autofigure} convert papers into illustrations through content planning and iterative review, but final element positions are implicitly determined by the image model, lacking geometric guarantees, and their outputs are raster images. SciFig~\cite{huang2026scifig} decomposes the pipeline into planning--layout--rendering--refinement stages, producing editable XML and providing partial structural checks based on image heuristics, but the layout is still iteratively adjusted by the agent. AutoFigure-Edit~\cite{lin2026autofigureedit} guides SVG generation with an indexed skeleton, FigAgent~\cite{li2026figagent} orchestrates drawing through reusable middleware, and LiveFigure~\cite{shao2026livefigure} generates presentation scripts programmatically. SciSketch~\cite{wang2025scisketch} plans the layout as graphical code and refines it through self-verification, and Paper2Figure~\cite{han2026paper2figure} encodes the layout in a script that its agents edit directly. Related systems reach editable scientific graphics from other angles: multi-agent harnesses~\cite{zhao2026crafter}, educational diagrams~\cite{kukreja2026cage}, diagram editing~\cite{sun2026scdiagramedit}, and posters~\cite{pang2025paper2poster}. These systems employ intermediate representations that fall between plain-text plans and full type systems, with final coordinates still predicted by the model or produced via agent iteration. None of these methods binds non-decorative elements to source text spans, so content faithfulness cannot be traced element by element; FigureSpec closes that gap.
 
\paragraph{Graphics programs and diagram generation.}
AutomaTikZ~\cite{belouadi2024automatikz}, DeTikZify~\cite{belouadi2024detikzify}, and TikZero~\cite{belouadi2025tikzero,greisinger2026tikzilla} synthesize TikZ programs from text or sketches; DiagrammerGPT~\cite{zala2024diagrammergpt} and DiagramAgent~\cite{wei2025structuredvisuals} separate diagram planning from code generation; Text2Arch~\cite{garg2026text2arch} supplies paired data. Programmatic output makes objects editable and scalable, but the programs still directly encode absolute coordinates; \emph{editability} does not imply \emph{geometric correctness}. Moreover, these methods typically do not provide a systematic repair loop or a reference-free structural audit during inference. Agent2Figure explicitly separates the \emph{semantic program} from the \emph{geometric realization}: FigureSpec declares only relations and constraints, while the compiler is responsible for computing all coordinates and paths.
 
\paragraph{Constraint layout and executable visual programs.}
Our compiler builds on the classical paradigm of declaring spatial relations and solving them algorithmically~\cite{badros2001cassowary,sugiyama1981methods,gansner1993technique,wybrow2010orthogonal,dwyer2006fastnode,hegemann2024orthogonalpipeline}. A separate line learns layout from data~\cite{jiang2023layoutformer,lin2023layoutprompter,inoue2023layoutdm}. Paper2SysArch~\cite{guo2026paper2sysarch} is the closest scientific diagram system: it represents architectures with a three-layer GraphJSON and uses ELK RectPacking to compute non-overlapping layouts, but ELK handles only rectangular packing and cannot cover row-column alignment, grids, hierarchical nesting, boundary anchoring, and orthogonal routing. Agent2Figure extends these classical ideas to heterogeneous layouts, enforcing deterministic geometry guarantees over a broader set of layout primitives.
 
\paragraph{Scientific diagram evaluation.}
Existing benchmarks predominantly use vision--language models to compare generated figures against reference figures~\cite{zhu2026paperbanana,han2026paper2figure,chen2024mllmjudge,chang2025sridbench,aibench2026}, with evaluation granularity limited to the whole-figure level. GeoSVG-RL~\cite{li2026geosvgrl} introduces a geometry verifier as a reinforcement learning reward during training but does not perform iterative repair at inference time. DiagramEval~\cite{liang2025diagrameval} and SciFlow-Bench~\cite{zhang2026sciflow} evaluate diagrams through graph alignment and reverse structural parsing, respectively. Our audit directly inspects the SVG DOM at inference time for overlap, alignment, connectivity, orthogonality, and crossings, feeding diagnostics back to the FigureSpec level to trigger patching and recompilation, forming a complete detect--repair loop.

\section{Method}
\label{sec:method}
 
\subsection{Problem Definition and Overall Framework}
\label{sec:overview}
 
Given the paper body $T$, a target caption $C$, optional tables $D$, and reusable visual assets $A$ from the paper, Agent2Figure produces a natively editable vector figure $G^{\mathrm{svg}}$ and further exports $G^{\mathrm{pdf}}$ for paper typesetting. We write the input as $\mathcal{X}=(T,C,D,A)$.

Unlike methods that directly predict pixels or object coordinates, Agent2Figure first generates a visual program that describes what the figure contains and how it is organized, and then delegates concrete geometry to a deterministic compiler. The overall process is written as
\begin{equation}
G
=
\operatorname{Render}
\!\left(
\Gamma
\!\left(
P_{\theta}
\!\left(
\operatorname{IndexEvidence}(\mathcal{X});
\Pi_{\mathrm{design}}
\right)
\right)
\right).
\label{eq:pipeline}
\end{equation}
Here, $\operatorname{IndexEvidence}(\mathcal{X})$ retrieves evidence from the paper relevant to the target method figure, $P_{\theta}(\cdot;\Pi_{\mathrm{design}})$ generates a structured visual specification (FigureSpec) from the evidence, $\Gamma(\cdot)$ compiles the FigureSpec into a geometry-satisfying layout, and $\operatorname{Render}(\cdot)$ renders the layout into the final vector figure.
 
Figure~\ref{fig:framework} shows the three stages of the system. In the \textbf{semantic planning} stage, a language model $P_\theta$ distills a structured visual specification, FigureSpec, from the paper evidence, determining the elements and their relations without specifying any coordinates. The \textbf{geometry compiler} $\Gamma$ then transforms the declarative description into positions, sizes, anchors, and connection paths. \textbf{Program-level refinement} employs a geometry checker and a vision--language reviewer to diagnose issues; a patch generator modifies only the FigureSpec, which is then recompiled. Only planning, review, and patch proposal rely on learned models; evidence indexing, text measurement, constraint solving, and SVG construction are deterministic, so a fixed FigureSpec compiles to the same geometry whenever the fonts, the assets, and the compiler settings are held fixed.

\subsection{Evidence-Grounded Semantic Planning}
\label{sec:figurespec}
 
\paragraph{FigureSpec.}
The system first parses the input paper into a set of evidence units $\mathcal{U}=\{u_1,\ldots,u_N\}$, where each $u_i$ corresponds to a body sentence, caption, equation, or table entry. On this basis, FigureSpec represents a method figure as a typed, evidence-grounded, declarative visual program:
\begin{equation}
S=
\left(
m,\mathcal{P},\mathcal{E},\mathcal{R},
\mathcal{H},\mathcal{Y},\mathcal{Q},\gamma
\right),
\label{eq:figurespec}
\end{equation}
where $m$ describes the core claim and compositional intent, $\mathcal{P}$ is the panel set, $\mathcal{E}$ is the set of typed visual elements, $\mathcal{R}$ describes inter-element semantic relations, $\mathcal{H}$ encodes grouping and spatial organization, $\mathcal{Y}$ assigns semantic style roles, $\mathcal{Q}$ records design constraints and verification requirements, and $\gamma$ maps non-decorative objects to source evidence. FigureSpec describes only objects, relations, and relative organization; all absolute geometry is solved by the compiler.
 
\paragraph{Planning process and evidence grounding.}
Semantic planning follows a three-stage ``extract--organize--instantiate'' pipeline: it first retrieves evidence from $\mathcal{U}$ relevant to the target caption and distills the core claim, then constructs an element--relation graph to determine visual objects and their semantic relations, and finally instantiates the FigureSpec. Based on the provenance, each object is labeled as \texttt{explicit} (directly supported by a single evidence unit), \texttt{derived} (induced from multiple evidence units), or \texttt{missing} (lacking valid source evidence), establishing a traceable link from objects to paper evidence that provides a consistency-checking basis for subsequent review.
 
\subsection{Deterministic Geometry Compilation}
\label{sec:compiler}
 
The compiler $\Gamma$ compiles FigureSpec into a vector layout that satisfies the declared geometric constraints.
 
\paragraph{Primitive instantiation and constraint solving.}
The compiler instantiates vector objects according to element types, obtaining dimensions through deterministic text measurement. Each object is represented as a bounding box $b_i=(x_i,y_i,w_i,h_i)$, with named connection ports defined on each edge. Panels and nested modules are treated as container nodes, recursively expanded until all leaf objects are instantiated.
 
The compiler then progressively expands grouping declarations level by level according to the containment hierarchy, converting them into hard constraints and soft objectives. For example, objects in the same horizontal row must satisfy approximate vertical-center alignment with spacing close to a target value $g$:
\begin{equation}
\begin{aligned}
    \left|c_y(b_i)-c_y(b_j)\right| &\leq \epsilon_a, \\
    \left|x_{i+1}-x_i-w_i-g\right| &\leq \epsilon_g.
\end{aligned}
\end{equation}
Hard constraints require canvas containment, minimum padding, legal nesting, and a minimum readable size, and forbid unintended overlap, which is encoded as linear separation along the declared sibling order. Soft objectives encourage compactness, balanced whitespace, and reasonable aspect ratios. We solve both tiers with Kiwisolver, an implementation of Cassowary~\cite{badros2001cassowary}: the hard constraints, including the alignments above with $\epsilon_a{=}0.5$\,px, are required, and the soft objectives act only inside the feasible region. If the hard constraints are infeasible, the round renders nothing, and a deletion filter extracts a minimal conflicting set of constraints that becomes the geometric diagnosis for patch generation.
 
\paragraph{Boundary anchoring and connection routing.}
Each semantic relation $r=(s,t)$ in FigureSpec must be realized as a visible connector from $b_s$ to $b_t$. The compiler first selects a boundary port for each end, $q_0\in\partial b_s$ and $q_m\in\partial b_t$, based on the primary information-flow direction and the relative positions of the objects, and then plans an orthogonal polyline path $\pi_r=(q_0,\ldots,q_m)$ in which every segment is axis-aligned, that is $q_{j+1}^{x}=q_j^{x}$ or $q_{j+1}^{y}=q_j^{y}$ for $j=0,\ldots,m{-}1$. Paths are found by Dijkstra search on an orthogonal grid around the bounding boxes of all non-target objects, inflated by 10\,px, with a cost of path length plus 60 per bend. The final layout is serialized into an SVG DOM with stable identifiers and semantic layering; each non-decorative node writes its FigureSpec identifier and source pointer, making final objects traceable to specification fields and paper evidence. Annotations and imported assets are also declared in FigureSpec and placed by anchor, but they lie outside the overlap and routing constraints, so these guarantees cover the compiler-constrained objects and the relations FigureSpec declares.
 
\subsection{Program-Level Verification and Auto-Refinement}
\label{sec:refinement}
 
After figure generation, Agent2Figure verifies the candidate figure through two complementary diagnostic channels~\cite{gou2024critic,madaan2023selfrefine}.
 
\paragraph{Dual-channel diagnostics.}
The geometry checker $C_{\mathrm{geo}}$ parses the layout and SVG, detecting structural issues such as canvas overflow, element overlap, and alignment deviation; the vision--language reviewer $V_{\phi}$ examines the candidate figure $G_k$, the current specification $S_k$, and the original input $\mathcal{X}$, assessing content coverage, relation correctness, visual hierarchy, and readability. The two channels produce their respective diagnostics:
\begin{equation}
  d_k^{\mathrm{geo}} = C_{\mathrm{geo}}(G_k, S_k),\qquad
  d_k^{\mathrm{vis}} = V_{\phi}(G_k, S_k, \mathcal{X}).
\end{equation}
To keep earlier explanations from biasing the judgment, each round of visual review starts a fresh session.

\paragraph{Patch generation and termination.}
The patch generator $R_{\psi}$ produces specification patches based on the diagnostics and applies them to the current specification:
\begin{equation}
  S_{k+1} = \operatorname{Apply}\!\left(S_k,\;
  R_{\psi}(S_k, d_k^{\mathrm{geo}}, d_k^{\mathrm{vis}})\right).
\end{equation}
Permitted operations include adding or removing elements, correcting labels, adjusting grouping and connection preferences, and switching composition templates. The refinement loop terminates when no hard-constraint violation remains and the visual review passes:
\begin{equation}
  \operatorname{Hard}\!\left(d_k^{\mathrm{geo}}\right) = \varnothing
  \quad\land\quad
  \operatorname{Decision}\!\left(d_k^{\mathrm{vis}}\right) = \texttt{PASS}.
\end{equation}
If $K$ rounds are reached without both conditions holding, the system returns the candidate that passes all hard checks with the highest review score, along with a record of unresolved diagnostics. Algorithm~\ref{alg:agent2figure} gives the procedure.

\begin{algorithm}[tb]
\caption{Agent2Figure: Spec--Compile--Verify--Repair}
\label{alg:agent2figure}
\begin{algorithmic}[1]
\Require Paper input $\mathcal{X}=(T,C,D,A)$, maximum refinement rounds $K$
\Ensure Editable vector figure $G$
\State $\mathcal{U}\gets\textsc{IndexEvidence}(\mathcal{X})$
\State $S_0\gets P_{\theta}(\mathcal{U};\Pi_{\mathrm{design}})$
\State $\textsc{ValidateSpec}(S_0,\mathcal{U})$
\State $(G_{\mathrm{best}},s_{\mathrm{best}})
       \gets(\varnothing,-\infty)$
\For{$k=0,\ldots,K$}
    \State $L_k\gets\Gamma(S_k)$
    \If{$L_k$ is infeasible}
        \State $d_k^{\mathrm{geo}}\gets\textsc{MinimalConflictSet}(S_k)$; $d_k^{\mathrm{vis}}\gets\varnothing$
    \Else
        \State $G_k\gets\mathsf{Render}(L_k)$
        \State $d_k^{\mathrm{geo}}
               \gets C_{\mathrm{geo}}(G_k,S_k)$
        \State $d_k^{\mathrm{vis}}
               \gets V_{\phi}(G_k,S_k,\mathcal{X})$
        \If{$\operatorname{Hard}(d_k^{\mathrm{geo}})
             =\varnothing$}
            \State $(G_{\mathrm{best}},s_{\mathrm{best}})\gets\textsc{UpdateBest}(G_k,d_k^{\mathrm{vis}})$
            \If{$\operatorname{Decision}(d_k^{\mathrm{vis}})
                 =\texttt{PASS}$}
                \State \Return $G_k$
            \EndIf
        \EndIf
    \EndIf
    \If{$k<K$}
        \State $\Delta S_k
        \gets
        \textsc{ProposePatch}
        (S_k,d_k^{\mathrm{geo}},d_k^{\mathrm{vis}})$
        \State $S_{k+1}
        \gets
        \textsc{ApplyValidatedPatch}
        (S_k,\Delta S_k,\mathcal{U})$
    \EndIf
\EndFor
\If{$G_{\mathrm{best}}\neq\varnothing$}
    \State \Return $G_{\mathrm{best}}$ along with unresolved diagnostics
\Else
    \State \Return compilation failure report
\EndIf
\end{algorithmic}
\end{algorithm}

\begin{table*}[t]
  \centering
  \small
  \setlength{\tabcolsep}{8pt}

  \begin{tabular}{lccccc}
    \toprule
    \textbf{Method}
      & \textbf{Faithfulness}
      & \textbf{Conciseness}
      & \textbf{Readability}
      & \textbf{Aesthetics}
      & \textbf{Overall} \\
    \midrule
    \multicolumn{6}{l}{\textit{Published with the benchmark, Gemini-3-Pro judge}} \\
    Author Reference Figure
      & 50.0 & 50.0 & 50.0 & 50.0 & 50.0 \\
    Direct T2I (M1)
      & 4.5 & 37.5 & 30.0 & 37.0 & 11.5 \\
    Nano-Banana-Pro~\cite{google2025nanobanana}
      & 43.0 & 43.5 & 38.5 & 65.5 & 43.2 \\
    PaperBanana (M2)
      & \textbf{45.8} & \textbf{80.7} & \textbf{51.4} & \textbf{72.1} & \textbf{60.2} \\
    \midrule
    \multicolumn{6}{l}{\textit{Our protocol, Gemini-2.5-Pro judge}} \\
    Author Reference Figure
      & 50.0 & 50.0 & 50.0 & 50.0 & 50.0 \\
    PaperBanana (M2)
      & 42.3 & \textbf{72.3} & 52.9 & 66.8 & 57.4 \\
    \textbf{Agent2Figure (M5)}
      & \textbf{47.6}
      & 61.5
      & \textbf{54.3}
      & \textbf{75.2}
      & \textbf{63.9} \\
    \bottomrule
  \end{tabular}

  \caption{
    \textbf{Agent2Figure has the highest overall score under the same judge.}
    Reference-based evaluation on PaperBananaBench
    ($N=292$, scores in $[0,100]$, higher is better), where the author figure is $50.0$ by definition.
    Scores are comparable only within a block. The upper block is published in~\cite{zhu2026paperbanana}.
  }

  \label{tab:main_results}
\end{table*}

\section{Experiments}
\label{sec:experiments}
 
Our experiments address two questions. (i)~Does Agent2Figure generate method figures closer to publishable quality in faithfulness, readability, and overall quality? (ii)~Does the deterministic compiler eliminate structural errors such as overlap, misalignment, dangling endpoints, and anomalous routing, as measured directly on the SVG?

\subsection{Experimental Setup}
\label{sec:setup}
 
\paragraph{Benchmark and samples.}
Experiments are conducted on the method-figure test split of PaperBananaBench, comprising $N{=}292$ public samples~\cite{zhu2026paperbanana}. Each sample provides the method text and target caption of a paper; author reference figures are used only for evaluation.

\paragraph{Compared methods.}
\textbf{M1}: direct text-to-image baseline;
\textbf{M2}: PaperBanana~\cite{zhu2026paperbanana};
\textbf{M3}: direct-coordinate ablation (same source content but the model directly produces SVG coordinates, without FigureSpec or the compiler);
\textbf{M4}: Agent2Figure without refinement (compiler retained but the refinement loop disabled);
\textbf{M5}: Agent2Figure full system.
Table~\ref{tab:main_results} reports M1, M2, and Nano-Banana-Pro as published with the benchmark and also re-judges M2 with our protocol. SciFig and Paper2SysArch have not released their implementations, so we also run SciSketch~\cite{wang2025scisketch}, the closest open-source system, whose model writes the coordinates and refines them.

 \paragraph{Implementation details.}
  The three learned components (the semantic planner $P_{\theta}$, the
  vision--language reviewer $V_{\phi}$, and the patch generator
  $R_{\psi}$) share a single backbone, Claude Opus 4.8; evidence indexing, text measurement, the geometry compiler,
  and the SVG renderer involve no learned model. The refinement loop is
  capped at $K{=}10$ rounds. The median sample uses two rounds (mean 1.7),
  three samples reach the cap and return the best candidate, and two samples
  whose first run failed were rerun with fresh sampling. Each figure takes a
  median of 19.9 minutes (mean 24.9) and costs about US\$5.3. All judgments in evaluation protocols
  (a) and (b) are produced by an external judge, Gemini-2.5-Pro
  (temperature $0.2$), a different model family from the generation
  backbone, so the system is not evaluated by its own backbone.

\paragraph{Evaluation protocol.}
We employ three complementary evaluations:
 
\emph{(a)~Reference-based judgment} follows the pairwise scoring protocol of PaperBananaBench: for each sample, a vision--language judge selects the better figure between the generated and author figures along faithfulness, conciseness, readability, and aesthetics, mapping win/tie/loss to $100$/$50$/$0$ and averaging across samples:
\begin{equation}
\label{eq:refscore}
\begin{split}
S &= \frac{100N_{\mathrm{win}} + 50N_{\mathrm{tie}}}{N},\\
N &= N_{\mathrm{win}} + N_{\mathrm{tie}} + N_{\mathrm{lose}} = 292.
\end{split}
\end{equation}
Under this convention, the author figure scores a constant $50.0$. For faithfulness, the judge sees the method text, the caption, and both figures. \emph{Overall} is a fifth, independent judgment rather than an average over the four dimensions, and need not equal them.
 
\emph{(b)~Pairwise preference} uses the same external judge to compare the outputs of two automated methods, selecting the better figure along four dimensions: faithfulness, readability, layout correctness, and overall publishability. We replace conciseness and aesthetics with \emph{layout correctness}, as geometric structural errors constitute the most observable quality difference when comparing automated methods without a reference figure.
 
\emph{(c)~External layout audit} uses an independent checker $E_{\mathrm{ext}}$ to parse the final SVG and detect five categories of structural errors: per-shape overlap, dangling endpoints, alignment errors, non-orthogonal connectors, and connector crossings. Each metric is a within-figure rate over the objects it applies to, shapes or connectors depending on the error, averaged over the split; Mean averages the five. For the raster outputs of M1 and M2, annotators trace every box and connector into SVG, snapping each endpoint to the box it points at and keeping unattached ones as drawn, and the same checker scores the traced SVG.
 
For both (a) and (b), we swap the presentation order of the two candidate figures to mitigate position bias~\cite{zheng2023judging,wang2024fairevaluators,shi2025judging,chen2024mllmjudge}. Each pair is judged in both orders. When the two judgments agree the outcome is kept, and when they disagree the pair counts as a tie, so the totals remain $N$.

\subsection{Reference-Based Judgment Results}
\label{sec:reference_results}
 
Table~\ref{tab:main_results} summarizes the reference-based judgment results. Under the same judge, Agent2Figure scores $63.9$ overall against $57.4$ for PaperBanana and leads it on faithfulness, readability, and aesthetics. PaperBanana leads on conciseness by $10.8$ points, the one dimension it wins: Agent2Figure keeps every element its evidence supports, which raises element counts. The per-dimension ordering is the same against PaperBanana's published scores. Table~\ref{tab:winloss} gives the win/tie/loss counts behind our scores.

\paragraph{Open-source system and open-weight backbone.} On a random subset of 50 samples, SciSketch scores $51.0$ overall, with a shape overlap of $0.39$ and a non-orthogonality of $0.26$, against $0.075$ and $0.072$ for Agent2Figure on the full split. Replacing the planner, the reviewer, and the patch generator with Qwen3-VL-235B-A22B, again on 50 random samples, gives an overall score of $60.0$, with faithfulness $43$, readability $55$, and aesthetics $68$. Its compiler-managed connectors keep zero non-orthogonality and crossings, and its overlap among constrained objects is $0.027$ against $0.018$ with the default backbone, so the geometry comes from the compiler while the semantics depend partly on the backbone.

\begin{table}[ht]
  \centering
  \small
 
  \setlength{\tabcolsep}{5pt}
  \begin{tabular}{lcccc}
    \toprule
    Dimension & Win & Tie & Loss & Score \\
    \midrule
    Faithfulness & 105 & 68 & 119 & 47.6 \\
    Conciseness  & 160 & 39 & 93  & 61.5 \\
    Readability  & 120 & 77 & 95  & 54.3 \\
    Aesthetics   & 177 & 85 & 30  & 75.2 \\
    \midrule
    Overall      & 155 & 63 & 74  & 63.9 \\
    \bottomrule
  \end{tabular}
    \caption{
    \textbf{Faithfulness is the only dimension below the author figure.}
    Per-dimension win/tie/loss, $N{=}292$.
  }
  \label{tab:winloss}
\end{table}

\begin{table*}[t]
    \centering
    \small

    \setlength{\tabcolsep}{3.5pt}
    \begin{tabular}{lcccccc}
        \toprule
        Metric & M1 & M2 & M3 & M4 & \textbf{M5} & Mechanism \\
        \midrule
        Per-shape overlap      & 0.267 & 0.140 & 0.161 & 0.123 & \textbf{0.075} & Relational layout \\
        Dangling endpoints     & 0.288 & 0.182 & 0.158 & 0.140 & \textbf{0.123} & Boundary anchors \\
        Alignment errors       & 0.182 & 0.151 & 0.147 & 0.082 & \textbf{0.034} & Declarative grouping \\
        Non-orthogonal conn.   & 0.250 & 0.161 & 0.188 & 0.120 & \textbf{0.072} & Orthogonal routing \\
        Connector crossings    & 0.219 & 0.089 & 0.106 & 0.089 & \textbf{0.017} & Obstacle-avoiding routing \\
        \midrule
        Mean                   & 0.241 & 0.145 & 0.152 & 0.111 & \textbf{0.064} & --- \\
        \bottomrule
    \end{tabular}
        \caption{
        \textbf{The full system has the lowest rate in every structural error category.}
        External layout audit: per-figure error rates averaged over the split ($N{=}292$, lower is better).
    }
    \label{tab:layout_results}
\end{table*}

\begin{table*}[t]
    \centering
    \small

    \setlength{\tabcolsep}{6pt}
    \begin{tabular}{lccccc}
        \toprule
        Comparison & Faithful.\ (W/T/L) & Readab.\ (W/T/L) & Layout Corr.\ (W/T/L) & Publishab.\ (W/T/L) & Corrected $p$ \\
        \midrule
        M5 vs.\ M1     & 222/42/28  & 205/51/36  & 238/31/23  & 214/45/33  & ${<}10^{-4}$ \\
        M5 vs.\ M2     & 198/49/45  & 184/58/50  & 212/44/36  & 192/51/49  & ${<}10^{-4}$ \\
        M5 vs.\ M3     & 174/61/57  & 156/69/67  & 181/60/51  & 165/64/63  & ${<}10^{-4}$ \\
        M5 vs.\ M4     & 150/68/74  & 131/72/89  & 143/72/77  & 132/74/86  & $0.0022$ \\
        \bottomrule
    \end{tabular}
        \caption{
        \textbf{Agent2Figure is preferred over every baseline on all four dimensions.}
        Pairwise preference of M5 against each opponent ($N{=}292$, order-swapped aggregation).
        $p$-values are from two-sided exact sign tests on the publishability dimension, Holm-corrected across the four comparisons~\cite{holm1979simple}.
    }
    \label{tab:pairwise_results}
\end{table*}

\subsection{External Layout Audit Results}
\label{sec:layout_results}

Table~\ref{tab:layout_results} reports the geometric audit results from the external checker. M5 achieves the lowest rate on all five metrics, and the mean falls from $0.241$ at M1 to $0.064$ at M5. Among the vector outputs it falls at every stage, from $0.152$ at M3 to $0.111$ at M4 and $0.064$ at M5. The drop from M4 to M5 shows that the refinement loop repairs layout issues the compiler alone leaves behind.

The five error types respond to different stages. Alignment and non-orthogonality fall furthest between M3 and M4, from $0.147$ to $0.082$ and from $0.188$ to $0.120$: both are decided once positions are solved, so declaring a row or an orthogonal route removes them. Overlap and crossings fall furthest between M4 and M5, from $0.123$ to $0.075$ and from $0.089$ to $0.017$. Much of this overlap involves annotations and imported assets, which lie outside the non-overlap constraints, and refinement removes it by editing the specification. Dangling endpoints move only from $0.158$ to $0.140$ to $0.123$. Every compiler-managed connector ends on a port of an existing target, but where several connectors share a port the arrowhead retracts by about 7\,px to avoid stacking, which the half-pixel audit counts as detached. The remaining cases are annotation leader lines without an anchor.

The compiler guarantees geometry for the objects it constrains and the relations FigureSpec \emph{declares}, whereas the external audit scans the \emph{entire} rendered SVG. Table~\ref{tab:scope} separates the two. Constrained objects cover 86.1\% of shapes and 91.9\% of connectors, and on them no connector is non-orthogonal or crossing and shape overlap falls to $0.018$. Declared alignments err at $0.022$, within $\epsilon_a$ but beyond the stricter audit tolerance after coordinate rounding.

\begin{table}[t]
  \centering
  \small
  \setlength{\tabcolsep}{6pt}
  \begin{tabular}{lcc}
    \toprule
    Metric & Constrained & Whole figure \\
    \midrule
    Per-shape overlap      & 0.018 & 0.075 \\
    Dangling endpoints     & 0.106 & 0.123 \\
    Alignment errors       & 0.022 & 0.034 \\
    Non-orthogonal conn.   & 0.000 & 0.072 \\
    Connector crossings    & 0.000 & 0.017 \\
    \bottomrule
  \end{tabular}
  \caption{
    \textbf{No compiler-constrained connector is non-orthogonal or crossing.}
    External audit of M5 on compiler-constrained objects and on the whole figure.
  }
  \label{tab:scope}
\end{table}

\subsection{Pairwise Preference Results}
\label{sec:pairwise_results}
 
Table~\ref{tab:pairwise_results} reports the pairwise comparison results. For each baseline and each sample, the judge selected the preferred figure along four evaluation dimensions. Two-sided exact sign tests, Holm-corrected across the four comparisons~\cite{holm1979simple}, were significant in every case ($p < 0.01$). Agent2Figure was preferred over every baseline, and the margin narrows in a readable order. Against M1 and M2 the widest advantage is on layout correctness ($238$ and $212$ wins), the dimension the compiler targets directly. Against M3, which shares the same source content and differs only in whether coordinates are solved or predicted, layout correctness still leads at $181$ against $51$ while faithfulness sits at $174$ against $57$: separating semantics from geometry changes where elements are placed more than what they contain. Against M4 both systems share the specification and the compiler, and the ordering inverts, with faithfulness widest ($150$ against $74$) and readability narrowest ($131$ against $89$) as the refinement loop revises what the specification says before it revises how the result looks.

\subsection{Component Ablations}
\label{sec:ablations}
M3 and M4 isolate the contributions of the geometry compiler and the
refinement loop, respectively. Adding the compiler (M3 to M4) lowers the
mean structural error rate from $0.152$ to $0.111$, with the largest
gains on alignment and connector orthogonality. Adding refinement (M4 to
M5) lowers the mean further to $0.064$ and contributes about $80\%$ of
the total drop in connector crossings; it also improves pairwise
publishability substantially ($132$ wins vs.\ $86$ losses). This
indicates that \textbf{the compiler establishes structural correctness
for whatever the specification declares, while the refinement loop
contributes comparably to geometric quality by revising the
specification itself}.

\paragraph{Evidence grounding.} Removing evidence extraction and source spans from planning, with everything else fixed and the same judge on all 292 samples, lowers faithfulness from $47.6$ to $42.1$ and the overall score from $63.9$ to $59.8$, while conciseness rises from $61.5$ to $70.7$. Grounding therefore trades some conciseness for faithfulness and overall quality. An audit of 9,684 non-decorative elements finds 99.2\% consistent with their papers. By support, 70.6\% are stated directly in one evidence unit, 27.3\% are derived from several, and the remaining 2.1\% have no source and are mostly schematic marks such as $\times$N.
 
\section{Discussion and Limitations}
\label{sec:discussion}
 
\paragraph{Evaluation scope and limitations.}
PaperBananaBench covers diverse AI method figures but all originate from a single conference~\cite{zhu2026paperbanana}; our conclusions may not directly generalize to other domains. The judge may exhibit systematic preferences despite order-swapped presentation~\cite{zheng2023judging,shi2025judging,chen2024mllmjudge}; we therefore supplement with deterministic geometric metrics. The geometric audit parses the SVG DOM directly, giving it higher measurement precision than raster baselines that require structure recovery; the strongest causal evidence for compiler effectiveness thus comes from the M3--M5 ablation, where all outputs are vector-based. The M4 to M5 comparison measures the refinement loop as a whole and does not separate specification-level repair from the additional inference that the loop spends.
 
\paragraph{Future directions.}
Faithfulness is the only dimension still below the author baseline: authors know which details of their own method to keep or drop, whereas the model reasons from the text alone and can miss implicit design intent. A next step is relation-level entailment checking together with cross-section evidence aggregation, and selecting grounded elements by the intent of the caption to recover conciseness while keeping the provenance of every element.

\section{Conclusion}
\label{sec:conclusion}
 
We present Agent2Figure, which reframes scientific method-figure generation as compilation from an evidence-grounded, typed specification to editable vector graphics. The compiler enforces structural constraints on every relation the specification declares, and a repair edits FigureSpec rather than the rendered figure. On PaperBananaBench this attains an overall score of $63.9$ against $57.4$ for PaperBanana under the same judge and cuts the alignment, non-orthogonality, and crossing error rates to $3.4\%$, $7.2\%$, and $1.7\%$, with the compiler and the refinement loop contributing comparably.

\ifarxiv\else
\section{Acknowledgments}
We thank Mike Zheng Shou for his guidance on this work.
\fi

\begingroup
\small
\bibliography{aaai2027}

\begin{thebibliography}{47}
\providecommand{\natexlab}[1]{#1}

\bibitem[{Badros, Borning, and Stuckey(2001)}]{badros2001cassowary}
Badros, G.~J.; Borning, A.; and Stuckey, P.~J. 2001.
\newblock The {Cassowary} Linear Arithmetic Constraint Solving Algorithm.
\newblock \emph{ACM Transactions on Computer-Human Interaction}, 8(4):
  267--306.

\bibitem[{Belouadi et~al.(2025)Belouadi, Ilg, Keuper, Tanaka, Utiyama, Dabre,
  Eger, and Ponzetto}]{belouadi2025tikzero}
Belouadi, J.; Ilg, E.; Keuper, M.; Tanaka, H.; Utiyama, M.; Dabre, R.; Eger,
  S.; and Ponzetto, S.~P. 2025.
\newblock {TikZero}: Zero-Shot Text-Guided Graphics Program Synthesis.
\newblock In \emph{Proceedings of the IEEE/CVF International Conference on
  Computer Vision}, 17793--17806.

\bibitem[{Belouadi, Lauscher, and Eger(2024)}]{belouadi2024automatikz}
Belouadi, J.; Lauscher, A.; and Eger, S. 2024.
\newblock {AutomaTikZ}: Text-Guided Synthesis of Scientific Vector Graphics
  with {TikZ}.
\newblock In \emph{International Conference on Learning Representations}.

\bibitem[{Belouadi, Ponzetto, and Eger(2024)}]{belouadi2024detikzify}
Belouadi, J.; Ponzetto, S.~P.; and Eger, S. 2024.
\newblock {DeTikZify}: Synthesizing Graphics Programs for Scientific Figures
  and Sketches with {TikZ}.
\newblock In \emph{Advances in Neural Information Processing Systems},
  volume~37, 85074--85108.

\bibitem[{Chang et~al.(2025)Chang, Feng, Sun, Ai, Li, Zhou, and
  Zhang}]{chang2025sridbench}
Chang, Y.; Feng, Y.; Sun, J.; Ai, J.; Li, C.; Zhou, S.~K.; and Zhang, K. 2025.
\newblock {SridBench}: Benchmark of Scientific Research Illustration Drawing of
  Image Generation Model.
\newblock \emph{arXiv preprint arXiv:2505.22126}.

\bibitem[{Chen et~al.(2024)Chen, Chen, Zhang, Liu, Wang, Zhou, Zhang, Zhou,
  Wan, and Sun}]{chen2024mllmjudge}
Chen, D.; Chen, R.; Zhang, S.; Liu, Y.; Wang, Y.; Zhou, H.; Zhang, Q.; Zhou,
  P.; Wan, Y.; and Sun, L. 2024.
\newblock {MLLM}-as-a-Judge: Assessing Multimodal {LLM}-as-a-Judge with
  Vision-Language Benchmark.
\newblock In \emph{Proceedings of the 41st International Conference on Machine
  Learning (ICML)}.
\newblock ArXiv:2402.04788.

\bibitem[{Cleveland and McGill(1984)}]{cleveland1984graphical}
Cleveland, W.~S.; and McGill, R. 1984.
\newblock Graphical Perception: Theory, Experimentation, and Application to the
  Development of Graphical Methods.
\newblock \emph{Journal of the American Statistical Association}, 79(387):
  531--554.

\bibitem[{Dwyer, Marriott, and Stuckey(2006)}]{dwyer2006fastnode}
Dwyer, T.; Marriott, K.; and Stuckey, P.~J. 2006.
\newblock Fast Node Overlap Removal.
\newblock In \emph{Graph Drawing (GD 2005)}, volume 3843 of \emph{LNCS},
  153--164. Springer.

\bibitem[{Gansner et~al.(1993)Gansner, Koutsofios, North, and
  Vo}]{gansner1993technique}
Gansner, E.~R.; Koutsofios, E.; North, S.~C.; and Vo, K.-P. 1993.
\newblock A Technique for Drawing Directed Graphs.
\newblock \emph{IEEE Transactions on Software Engineering}, 19(3): 214--230.

\bibitem[{Garg et~al.(2026)}]{garg2026text2arch}
Garg, S.; et~al. 2026.
\newblock {Text2Arch}: A Dataset for Generating Scientific Architecture
  Diagrams from Natural Language Descriptions.
\newblock \emph{arXiv preprint arXiv:2604.14941}.

\bibitem[{{Google DeepMind}(2025)}]{google2025nanobanana}
{Google DeepMind}. 2025.
\newblock Nano Banana Pro ({Gemini} Image Generation).
\newblock \url{https://deepmind.google/models/gemini-image/}.
\newblock Model release.

\bibitem[{Gou et~al.(2024)Gou, Shao, Gong, Shen, Yang, Duan, and
  Chen}]{gou2024critic}
Gou, Z.; Shao, Z.; Gong, Y.; Shen, Y.; Yang, Y.; Duan, N.; and Chen, W. 2024.
\newblock {CRITIC}: Large Language Models Can Self-Correct with
  Tool-Interactive Critiquing.
\newblock In \emph{International Conference on Learning Representations}.

\bibitem[{Greisinger and Eger(2026)}]{greisinger2026tikzilla}
Greisinger, C.; and Eger, S. 2026.
\newblock {TikZilla}: Scaling Text-to-{TikZ} with High-Quality Data and
  Reinforcement Learning.
\newblock \emph{arXiv preprint arXiv:2603.03072}.

\bibitem[{Guo, Liu, and Zhang(2025)}]{guo2026paper2sysarch}
Guo, Z.; Liu, Z.; and Zhang, W. 2025.
\newblock {Paper2SysArch}: Structure-Constrained System Architecture Generation
  from Scientific Papers.
\newblock \emph{arXiv preprint arXiv:2511.18036}.

\bibitem[{Han et~al.(2026)Han, Ji, Xin, Shi, Qiu, Ye, Xia, Liu, Chen, Zhou, Li,
  Wang, and Yao}]{han2026paper2figure}
Han, S.; Ji, H.; Xin, S.; Shi, J.; Qiu, S.; Ye, X.; Xia, P.; Liu, J.; Chen, Z.;
  Zhou, Y.; Li, L.; Wang, L.; and Yao, H. 2026.
\newblock {Paper2Figure}: A Multi-Agent Collaborative System for Figure
  Generation Towards Academic Research Paper.
\newblock In \emph{Proceedings of the IEEE/CVF Conference on Computer Vision
  and Pattern Recognition}, 29157--29166.

\bibitem[{Harrower and Brewer(2003)}]{harrower2003colorbrewer}
Harrower, M.; and Brewer, C.~A. 2003.
\newblock {ColorBrewer.org}: An Online Tool for Selecting Colour Schemes for
  Maps.
\newblock \emph{The Cartographic Journal}, 40(1): 27--37.

\bibitem[{Hegemann and Wolff(2024)}]{hegemann2024orthogonalpipeline}
Hegemann, T.; and Wolff, A. 2024.
\newblock A Simple Pipeline for Orthogonal Graph Drawing.
\newblock In \emph{Graph Drawing and Network Visualization (GD 2023)}, volume
  14465 of \emph{LNCS}, 218--233. Springer.
\newblock ArXiv:2309.01671.

\bibitem[{Holm(1979)}]{holm1979simple}
Holm, S. 1979.
\newblock A Simple Sequentially Rejective Multiple Test Procedure.
\newblock \emph{Scandinavian Journal of Statistics}, 6(2): 65--70.

\bibitem[{Huang et~al.(2026)Huang, Zhou, Gao, Yin, Bai, Liu, Chellappa, Lau,
  Peng, Nag, and Pramanick}]{huang2026scifig}
Huang, S.; Zhou, Y.; Gao, Y.; Yin, Z.; Bai, J.; Liu, X.; Chellappa, R.; Lau,
  C.~P.; Peng, C.; Nag, S.; and Pramanick, S. 2026.
\newblock {SciFig}: Towards Automating Editable Figure Generation for
  Scientific Papers.
\newblock \emph{arXiv preprint arXiv:2601.04390}.

\bibitem[{Inoue et~al.(2023)Inoue, Kikuchi, Simo-Serra, Otani, and
  Yamaguchi}]{inoue2023layoutdm}
Inoue, N.; Kikuchi, K.; Simo-Serra, E.; Otani, M.; and Yamaguchi, K. 2023.
\newblock {LayoutDM}: Discrete Diffusion Model for Controllable Layout
  Generation.
\newblock In \emph{Proceedings of the IEEE/CVF Conference on Computer Vision
  and Pattern Recognition}, 10167--10176.

\bibitem[{Jiang et~al.(2023)Jiang, Guo, Sun, Deng, Wu, Mijovic, Yang, Lou, and
  Zhang}]{jiang2023layoutformer}
Jiang, Z.; Guo, J.; Sun, S.; Deng, H.; Wu, Z.; Mijovic, V.; Yang, Z.~J.; Lou,
  J.-G.; and Zhang, D. 2023.
\newblock {LayoutFormer++}: Conditional Graphic Layout Generation via
  Constraint Serialization and Decoding Space Restriction.
\newblock In \emph{Proceedings of the IEEE/CVF Conference on Computer Vision
  and Pattern Recognition}, 18403--18412.

\bibitem[{Kukreja et~al.(2026)Kukreja, Sah, Goyal, Mohania, and
  Goyal}]{kukreja2026cage}
Kukreja, D.; Sah, K.; Goyal, K.; Mohania, M.; and Goyal, V. 2026.
\newblock {CAGE}: Bridging the Accuracy-Aesthetics Gap in Educational Diagrams
  via Code-Anchored Generative Enhancement.
\newblock \emph{arXiv preprint arXiv:2604.09691}.

\bibitem[{Li et~al.(2026{\natexlab{a}})Li, Cai, Chen, and
  Wang}]{li2026geosvgrl}
Li, S.; Cai, Y.; Chen, H.; and Wang, Y. 2026{\natexlab{a}}.
\newblock {GeoSVG-RL}: Geometry-Aware Reinforcement Learning for
  Layout-Constrained Text-to-{SVG} Diagram Generation.
\newblock \emph{arXiv preprint arXiv:2605.25447}.

\bibitem[{Li et~al.(2026{\natexlab{b}})Li, Zhang, Hu, Kuen, Gu, Rahmani, and
  Liu}]{li2026figagent}
Li, Z.; Zhang, J.; Hu, P.; Kuen, J.; Gu, J.; Rahmani, H.; and Liu, J.
  2026{\natexlab{b}}.
\newblock Automatic Method Illustration Generation for {AI} Scientific Papers
  via Drawing Middleware Creation, Evolution, and Orchestration.
\newblock \emph{arXiv preprint arXiv:2603.29590}.

\bibitem[{Liang and You(2025)}]{liang2025diagrameval}
Liang, C.; and You, J. 2025.
\newblock Evaluating {LLM}-Generated Diagrams as Graphs.
\newblock In \emph{Proceedings of the 2025 Conference on Empirical Methods in
  Natural Language Processing}, 12678--12690.

\bibitem[{Liao et~al.(2026)Liao, Jiang, Liu, Wei, Yu, Li, Yu, Li, Wang, Xing,
  Zhang, Xie, Zheng, and Liu}]{aibench2026}
Liao, Z.; Jiang, K.; Liu, Z.; Wei, Y.; Yu, J.; Li, Q.; Yu, H.-T.; Li, P.; Wang,
  Y.; Xing, Z.; Zhang, S.; Xie, C.-W.; Zheng, Y.; and Liu, X. 2026.
\newblock {AIBench}: Evaluating Visual-Logical Consistency in Academic
  Illustration Generation.
\newblock \emph{arXiv preprint arXiv:2603.28068}.

\bibitem[{Lin et~al.(2023)Lin, Guo, Sun, Yang, Lou, and
  Zhang}]{lin2023layoutprompter}
Lin, J.; Guo, J.; Sun, S.; Yang, Z.~J.; Lou, J.-G.; and Zhang, D. 2023.
\newblock {LayoutPrompter}: Awaken the Design Ability of Large Language Models.
\newblock In \emph{Advances in Neural Information Processing Systems},
  volume~36, 43852--43879.

\bibitem[{Lin et~al.(2026)Lin, Xie, Zhu, Li, Sun, Gu, Ding, Sun, Guo, Lu, Ning,
  Weng, and Zhang}]{lin2026autofigureedit}
Lin, Z.; Xie, Q.; Zhu, M.; Li, S.; Sun, Q.; Gu, E.; Ding, Y.; Sun, K.; Guo, F.;
  Lu, P.; Ning, Z.; Weng, Y.; and Zhang, Y. 2026.
\newblock {AutoFigure-Edit}: Generating Editable Scientific Illustration.
\newblock \emph{arXiv preprint arXiv:2603.06674}.

\bibitem[{Madaan et~al.(2023)Madaan, Tandon, Gupta, Hallinan, Gao, Wiegreffe,
  Alon, Dziri, Prabhumoye, Yang, Gupta, Majumder, Hermann, Welleck,
  Yazdanbakhsh, and Clark}]{madaan2023selfrefine}
Madaan, A.; Tandon, N.; Gupta, P.; Hallinan, S.; Gao, L.; Wiegreffe, S.; Alon,
  U.; Dziri, N.; Prabhumoye, S.; Yang, Y.; Gupta, S.; Majumder, B.~P.; Hermann,
  K.; Welleck, S.; Yazdanbakhsh, A.; and Clark, P. 2023.
\newblock Self-Refine: Iterative Refinement with Self-Feedback.
\newblock In \emph{Advances in Neural Information Processing Systems},
  volume~36.

\bibitem[{Pang et~al.(2025)Pang, Lin, Jian, He, and
  Torr}]{pang2025paper2poster}
Pang, W.; Lin, K.~Q.; Jian, X.; He, X.; and Torr, P. 2025.
\newblock {Paper2Poster}: Towards Multimodal Poster Automation from Scientific
  Papers.
\newblock \emph{arXiv preprint arXiv:2505.21497}.

\bibitem[{Rodriguez et~al.(2025)Rodriguez, Puri, Agarwal, Laradji, Rodriguez,
  Rajeswar, Vazquez, Pal, and Pedersoli}]{rodriguez2025starvector}
Rodriguez, J.~A.; Puri, A.; Agarwal, S.; Laradji, I.~H.; Rodriguez, P.;
  Rajeswar, S.; Vazquez, D.; Pal, C.; and Pedersoli, M. 2025.
\newblock {StarVector}: Generating Scalable Vector Graphics Code from Images
  and Text.
\newblock In \emph{Proceedings of the IEEE/CVF Conference on Computer Vision
  and Pattern Recognition (CVPR)}.
\newblock ArXiv:2312.11556.

\bibitem[{Shao et~al.(2026)Shao, Liu, Xu, and Li}]{shao2026livefigure}
Shao, C.; Liu, J.; Xu, F.; and Li, Y. 2026.
\newblock {LiveFigure}: Generating Editable Scientific Illustration with {VLM}
  Agents.
\newblock \emph{arXiv preprint arXiv:2605.23527}.

\bibitem[{Shi et~al.(2025)Shi, Ma, Liang, Diao, Ma, and
  Vosoughi}]{shi2025judging}
Shi, L.; Ma, C.; Liang, W.; Diao, X.; Ma, W.; and Vosoughi, S. 2025.
\newblock Judging the Judges: A Systematic Study of Position Bias in
  {LLM}-as-a-Judge.
\newblock In \emph{Proceedings of the 14th International Joint Conference on
  Natural Language Processing and the 4th Conference of the Asia-Pacific
  Chapter of the Association for Computational Linguistics (Volume 1: Long
  Papers)}, 292--314.

\bibitem[{Sugiyama, Tagawa, and Toda(1981)}]{sugiyama1981methods}
Sugiyama, K.; Tagawa, S.; and Toda, M. 1981.
\newblock Methods for Visual Understanding of Hierarchical System Structures.
\newblock \emph{IEEE Transactions on Systems, Man, and Cybernetics}, 11(2):
  109--125.

\bibitem[{Sun et~al.(2026)Sun, Zeng, Yang, Luo, Wang, Liu, and
  Schmidhuber}]{sun2026scdiagramedit}
Sun, Y.; Zeng, Z.; Yang, Y.; Luo, C.; Wang, W.; Liu, Z.; and Schmidhuber, J.
  2026.
\newblock {SciDiagramEdit}: Learning to Edit Scientific Diagrams from Paper
  Revisions.
\newblock \emph{arXiv preprint arXiv:2607.15272}.

\bibitem[{Wang et~al.(2024)Wang, Li, Chen, Cai, Zhu, Lin, Cao, Kong, Liu, Liu,
  and Sui}]{wang2024fairevaluators}
Wang, P.; Li, L.; Chen, L.; Cai, Z.; Zhu, D.; Lin, B.; Cao, Y.; Kong, L.; Liu,
  Q.; Liu, T.; and Sui, Z. 2024.
\newblock Large Language Models are not Fair Evaluators.
\newblock In \emph{Proceedings of the 62nd Annual Meeting of the Association
  for Computational Linguistics (Volume 1: Long Papers)}, 9440--9450.

\bibitem[{Wang et~al.(2025)Wang, Zhao, Zhang, Zhao, Patwardhan, and
  Cohan}]{wang2025scisketch}
Wang, Z.; Zhao, Y.; Zhang, K.; Zhao, C.; Patwardhan, M.; and Cohan, A. 2025.
\newblock {SciSketch}: An Open-source Framework for Automated Schematic Diagram
  Generation in Scientific Papers.
\newblock In \emph{Proceedings of the 2025 Conference on Empirical Methods in
  Natural Language Processing: System Demonstrations}, 403--417.

\bibitem[{Wei et~al.(2025)Wei, Tan, Chen, Wu, Li, Gao, Sun, Yu, and
  Guo}]{wei2025structuredvisuals}
Wei, J.; Tan, C.; Chen, Q.; Wu, G.; Li, S.; Gao, Z.; Sun, L.; Yu, B.; and Guo,
  R. 2025.
\newblock From Words to Structured Visuals: A Benchmark and Framework for
  Text-to-Diagram Generation and Editing.
\newblock In \emph{Proceedings of the IEEE/CVF Conference on Computer Vision
  and Pattern Recognition}, 13315--13325.

\bibitem[{Wu, Su, and Liao(2025)}]{wu2025chat2svg}
Wu, R.; Su, W.; and Liao, J. 2025.
\newblock {Chat2SVG}: Vector Graphics Generation with Large Language Models and
  Image Diffusion Models.
\newblock In \emph{Proceedings of the IEEE/CVF Conference on Computer Vision
  and Pattern Recognition (CVPR)}.
\newblock ArXiv:2411.16602.

\bibitem[{Wybrow, Marriott, and Stuckey(2010)}]{wybrow2010orthogonal}
Wybrow, M.; Marriott, K.; and Stuckey, P.~J. 2010.
\newblock Orthogonal Connector Routing.
\newblock In \emph{Graph Drawing}, volume 5849 of \emph{Lecture Notes in
  Computer Science}, 219--231. Springer.

\bibitem[{Zala et~al.(2024)Zala, Lin, Cho, and Bansal}]{zala2024diagrammergpt}
Zala, A.; Lin, H.; Cho, J.; and Bansal, M. 2024.
\newblock {DiagrammerGPT}: Generating Open-Domain, Open-Platform Diagrams via
  {LLM} Planning.
\newblock In \emph{Conference on Language Modeling}.

\bibitem[{Zhang et~al.(2025)Zhang, Cheng, Zhai, Eger, Belouadi, Moafian, and
  Zhao}]{zhang2025scimage}
Zhang, L.; Cheng, Y.; Zhai, W.; Eger, S.; Belouadi, J.; Moafian, F.; and Zhao,
  Z. 2025.
\newblock {ScImage}: How Good Are Multimodal Large Language Models at
  Scientific Text-to-Image Generation?
\newblock In \emph{The Thirteenth International Conference on Learning
  Representations (ICLR)}.
\newblock ArXiv:2412.02368.

\bibitem[{Zhang et~al.(2026)Zhang, Lin, Liu, Chen, and
  Zhang}]{zhang2026sciflow}
Zhang, T.; Lin, H.; Liu, Z.; Chen, C.; and Zhang, W. 2026.
\newblock {SciFlow-Bench}: Evaluating Structure-Aware Scientific Diagram
  Generation via Inverse Parsing.
\newblock In \emph{Proceedings of the 64th Annual Meeting of the Association
  for Computational Linguistics (Volume 1: Long Papers)}, 17747--17765.

\bibitem[{Zhao et~al.(2026)Zhao, Si, Wang, Wang, Chen, Li, Liang, Sun, and
  Zhang}]{zhao2026crafter}
Zhao, H.; Si, S.; Wang, Z.; Wang, Z.; Chen, L.; Li, X.; Liang, Z.; Sun, M.; and
  Zhang, M. 2026.
\newblock {Crafter}: A Multi-Agent Harness for Editable Scientific Figure
  Generation from Diverse Inputs.
\newblock \emph{arXiv preprint arXiv:2605.30611}.

\bibitem[{Zheng et~al.(2023)Zheng, Chiang, Sheng, Zhuang, Wu, Zhuang, Lin, Li,
  Li, Xing, Zhang, Gonzalez, and Stoica}]{zheng2023judging}
Zheng, L.; Chiang, W.-L.; Sheng, Y.; Zhuang, S.; Wu, Z.; Zhuang, Y.; Lin, Z.;
  Li, Z.; Li, D.; Xing, E.~P.; Zhang, H.; Gonzalez, J.~E.; and Stoica, I. 2023.
\newblock Judging {LLM}-as-a-Judge with {MT-Bench} and {Chatbot Arena}.
\newblock In \emph{Advances in Neural Information Processing Systems},
  volume~36.

\bibitem[{Zhu et~al.(2026{\natexlab{a}})Zhu, Meng, Song, Wei, Li, Pfister, and
  Yoon}]{zhu2026paperbanana}
Zhu, D.; Meng, R.; Song, Y.; Wei, X.; Li, S.; Pfister, T.; and Yoon, J.
  2026{\natexlab{a}}.
\newblock {PaperBanana}: Automating Academic Illustration for {AI} Scientists.
\newblock \emph{arXiv preprint arXiv:2601.23265}.

\bibitem[{Zhu et~al.(2026{\natexlab{b}})Zhu, Lin, Weng, Lu, Xie, Wei, Liu, Sun,
  and Zhang}]{zhu2026autofigure}
Zhu, M.; Lin, Z.; Weng, Y.; Lu, P.; Xie, Q.; Wei, Y.; Liu, S.; Sun, Q.; and
  Zhang, Y. 2026{\natexlab{b}}.
\newblock {AutoFigure}: Generating and Refining Publication-Ready Scientific
  Illustrations.
\newblock \emph{arXiv preprint arXiv:2602.03828}.

\end{thebibliography}
\endgroup

\ifarxiv
\clearpage
\setcounter{totalnumber}{12}
\setcounter{dbltopnumber}{12}
\renewcommand{\dbltopfraction}{0.95}
\renewcommand{\dblfloatpagefraction}{0.5}
\appendix

\section{A\quad Evaluation Protocol}

\noindent\textbf{Benchmark.} All results are computed on the method-figure test
split of PaperBananaBench, $N{=}292$ public samples. Each sample provides the
method text and the target caption of one paper. The author's own figure is used
only as the reference side of the reference-based comparison; it is never shown
to the generator.

\noindent\textbf{Judge.} Protocols (a) and (b) are decided by an external
vision--language judge, Gemini-2.5-Pro at temperature $0.2$. The judge is from a
different model family than the generation backbone, so no system is scored by
the model that produced it. The upper block of Table~\ref{tab:main_results} is published with the
benchmark and scored by a Gemini-3-Pro judge, and the lower block re-judges
PaperBanana with the same judge, prompts, and order swapping as Agent2Figure.

\noindent\textbf{Order swapping.} For both pairwise protocols each pair is shown
to the judge in both left--right orders. When the two judgments agree the outcome is
kept, and when they disagree the pair counts as a tie, so every comparison still
totals $N$. Order swapping is applied uniformly to every comparison, including
the ablations, so any residual position preference affects all systems in the
same way.

\noindent\textbf{Reference-based scoring.} A win, tie, and loss against the
author figure map to $100$, $50$, and $0$, and the reported score is the mean
over the $292$ samples. Under this convention the author figure scores exactly
$50.0$, which is a property of the scale rather than a measured baseline.
\emph{Overall} is a fifth judgment made on its own, not an average of the four
named dimensions, so it does not equal their mean for any system.

\section{B\quad Structural Metrics}

The external audit parses the delivered SVG and derives five structural
quantities. It does not import the generator's layout code, so a figure is
measured only through what it actually renders.

\noindent\textbf{Per-shape overlap.} Every pair of layout shapes is tested for
intersection. Pairs where one shape contains the other are treated as intentional
nesting, not overlap, since panels and grouping frames legitimately enclose their
children. Shapes below a minimum area, and decorative background bands, are
excluded so that a page frame does not register as overlapping everything on it.

\noindent\textbf{Dangling endpoints.} Each connector endpoint is tested against
the boundary of every shape. An endpoint that lies in open space, or inside a
shape but away from its boundary, is dangling. This is the property a reader
notices as an arrow that fails to meet the box it points at.

\noindent\textbf{Alignment errors.} Shapes are clustered into candidate rows and
columns by their centres, and a shape is an alignment error when it belongs to
such a cluster yet deviates from the shared baseline. Isolated shapes that
participate in no row or column are not counted, since they have no baseline to
violate.

\noindent\textbf{Non-orthogonal connectors.} A connector segment is
non-orthogonal when it is neither horizontal nor vertical. Deliberately diagonal
links are rare in method figures and are counted the same way for every system.

\noindent\textbf{Connector crossings.} Two connectors cross when their drawn
paths intersect away from a shared endpoint. Connectors below a minimum length
are ignored, because very short stubs intersect for reasons of rounding rather
than routing.

Each quantity is a rate inside one figure, normalised by the objects it can
apply to, and the denominator differs by metric: layout shapes for per-shape
overlap and for alignment errors, connector endpoints for dangling endpoints,
and connectors for non-orthogonality and crossings. Reported values average
these per-figure rates over the split, and the mean row averages the five rates
rather than pooling their counts. Table~\ref{tab:scope} reports the same audit restricted to the objects the
compiler constrains.

\section{C\quad Released Material}

\noindent\textbf{Figures.} Section~D shows forty generated method figures. The
same figures are available as SVG on the project page, so every box, label, and
connector in them can be edited. Each caption carries the benchmark sample id and
the refinement round that produced the delivered figure, so \texttt{test\_100\_rev2}
is sample $100$ after two rounds.

\noindent\textbf{Selection.} Fifty figures were generated. We show the forty
whose generation program is available at the same refinement round as the
delivered figure. In the remaining ten the stored program is from an earlier
round and would not reproduce the delivered figure. Selection therefore depends
only on record completeness, and no figure was excluded for how it looks.

\noindent\textbf{Code.} The implementation is available at
\url{https://github.com/Enderfga/Agent2Figure}. It is maintained as a reusable
tool, so its outputs are not expected to match the tables of this paper entry by
entry.

\section{D\quad Figure Gallery}

The pages that follow show all forty released figures at full width, in benchmark order, each
labelled with its sample id (Figure~\ref{fig:gallery} onwards). Nothing was retouched, recropped, or
regenerated for this appendix, and the forty were fixed by the record-completeness rule in
Section~C before any of them was viewed.
The main paper reports the quantitative comparisons; this section is what those numbers look like.

These are unedited machine output and not finished artwork. Some panels are denser than an author
would leave them, some labels would be reworded, and some groupings would be rebalanced. Showing
them unedited is the point. Each figure is an editable vector program rather than a bitmap, so the
distance between what the system delivers and what an author would submit is closed by editing
elements and recompiling, not by regenerating the figure and hoping for a better sample. The
gallery is best read as the starting point a user is handed, and the quality of that starting point
is what decides whether the remaining work is revision or redrawing.

\begin{figure*}[p]
\centering
\vspace*{\fill}
\includegraphics[width=\textwidth,height=0.40\textheight,keepaspectratio]{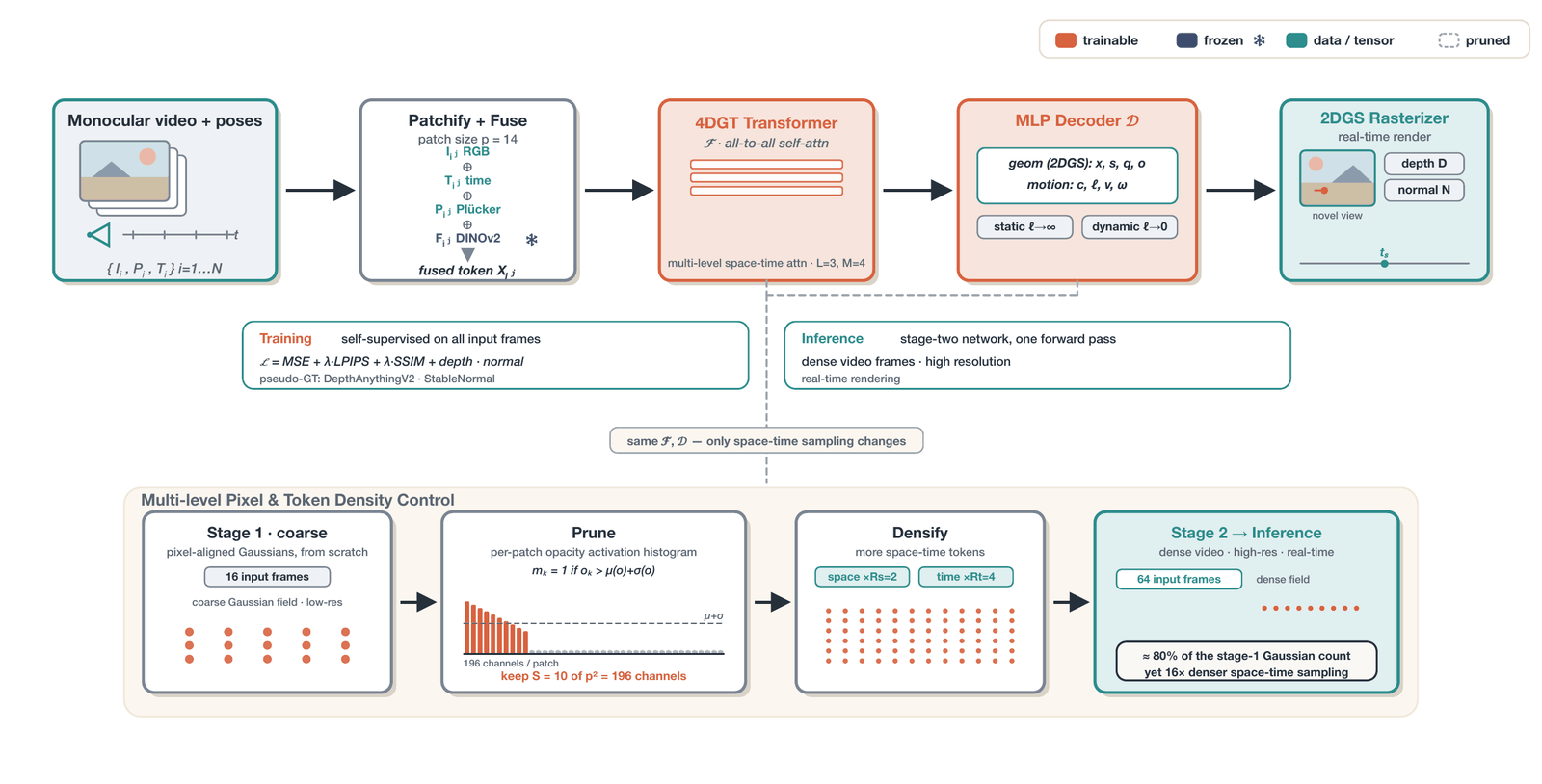}
\vspace*{\fill}
\includegraphics[width=\textwidth,height=0.40\textheight,keepaspectratio]{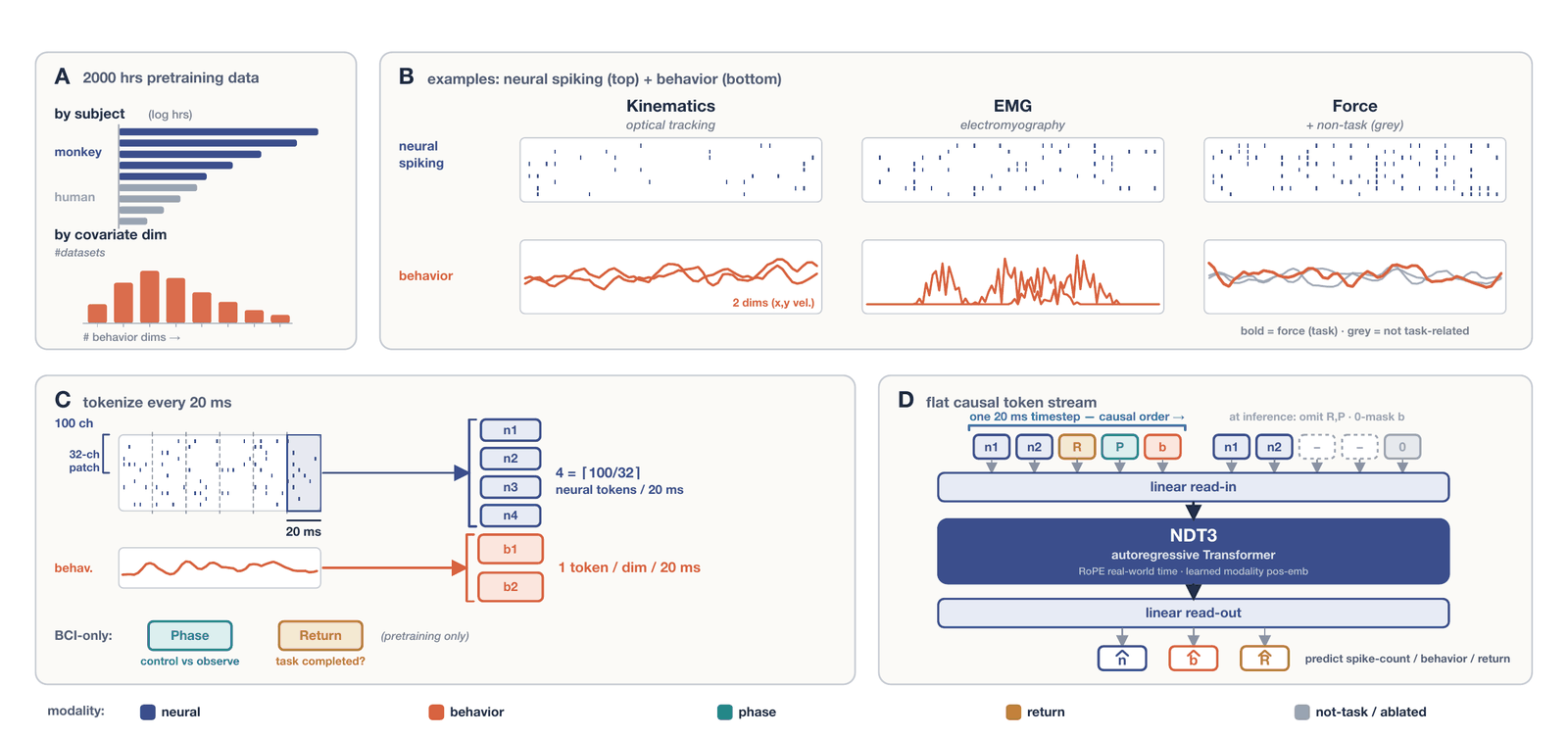}
\vspace*{\fill}
\caption{Generated method figures: \texttt{test\_3\_rev1} (top) and \texttt{test\_4\_rev1} (bottom).}
\label{fig:gallery}
\end{figure*}

\begin{figure*}[p]
\centering
\vspace*{\fill}
\includegraphics[width=\textwidth,height=0.40\textheight,keepaspectratio]{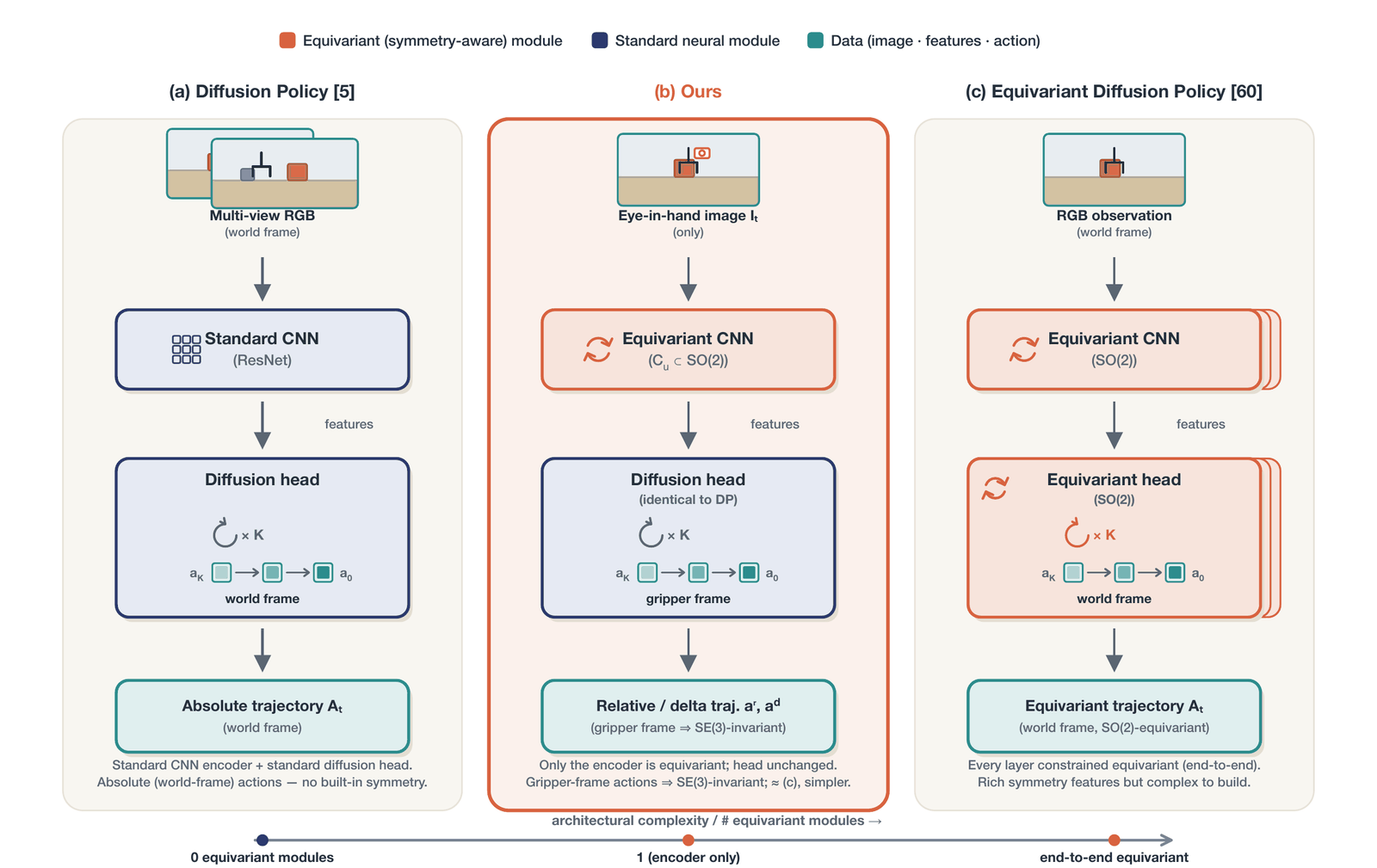}
\vspace*{\fill}
\includegraphics[width=\textwidth,height=0.40\textheight,keepaspectratio]{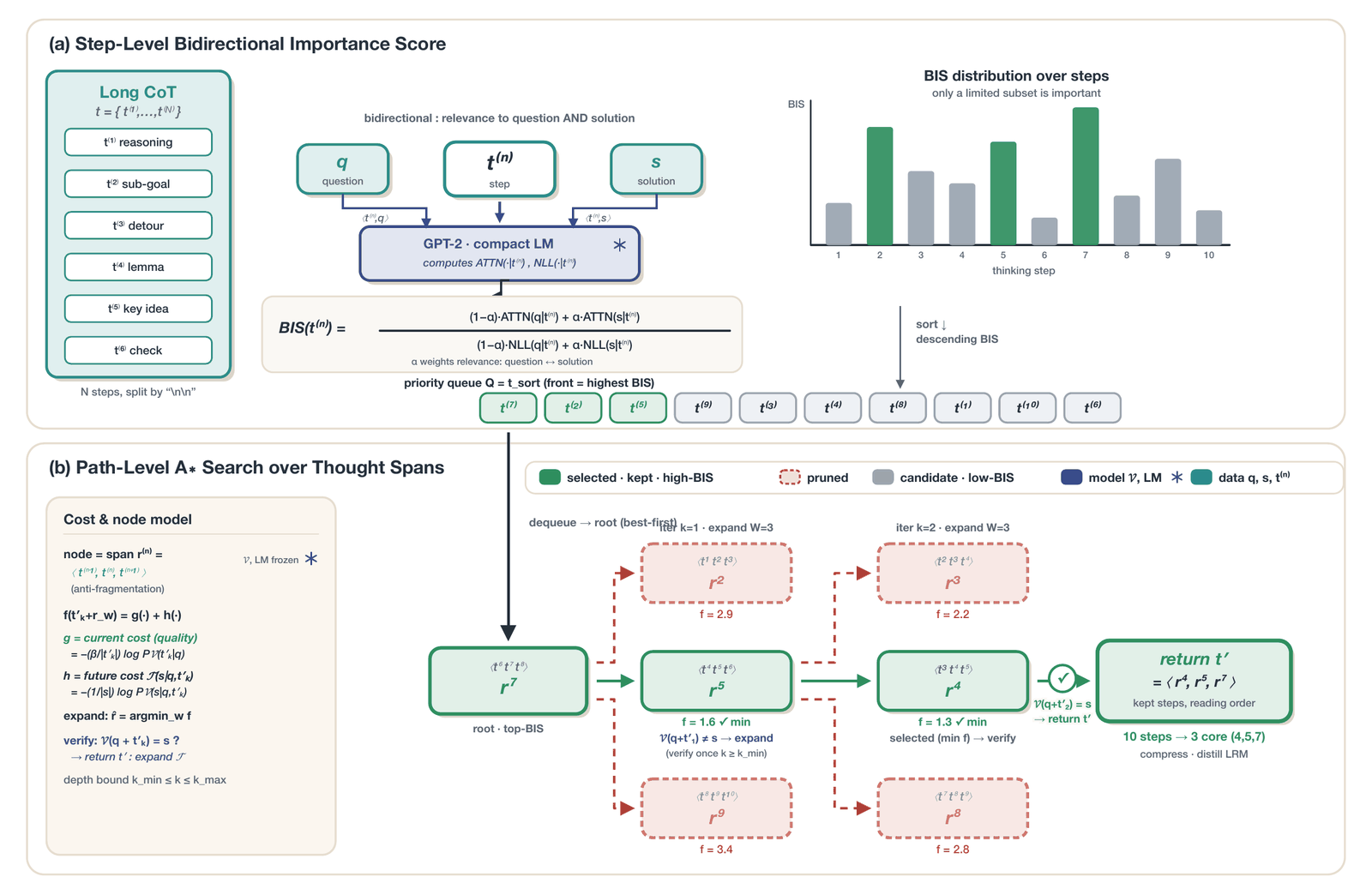}
\vspace*{\fill}
\caption{Generated method figures: \texttt{test\_6\_rev1} (top) and \texttt{test\_10\_rev1} (bottom).}
\end{figure*}

\begin{figure*}[p]
\centering
\vspace*{\fill}
\includegraphics[width=\textwidth,height=0.40\textheight,keepaspectratio]{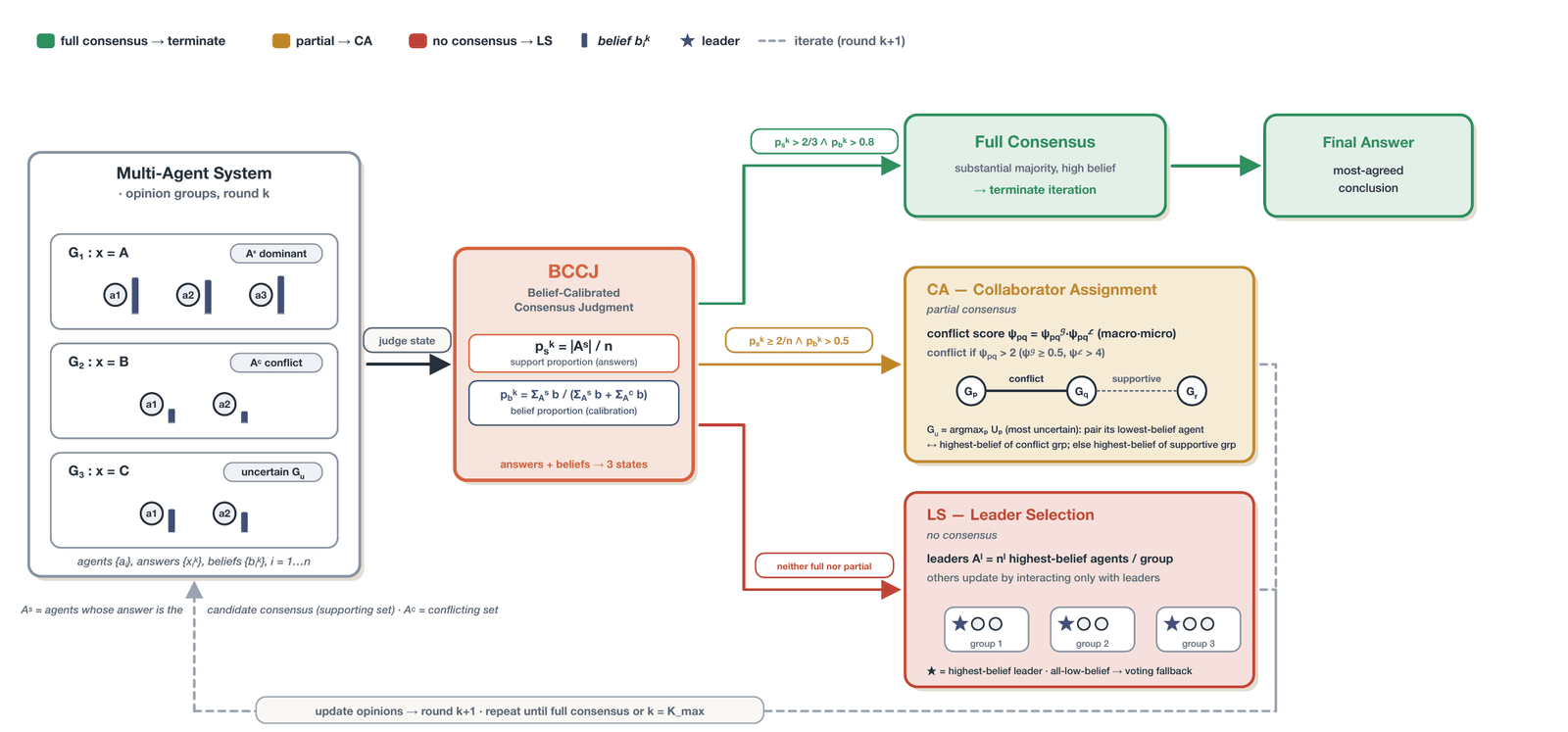}
\vspace*{\fill}
\includegraphics[width=\textwidth,height=0.40\textheight,keepaspectratio]{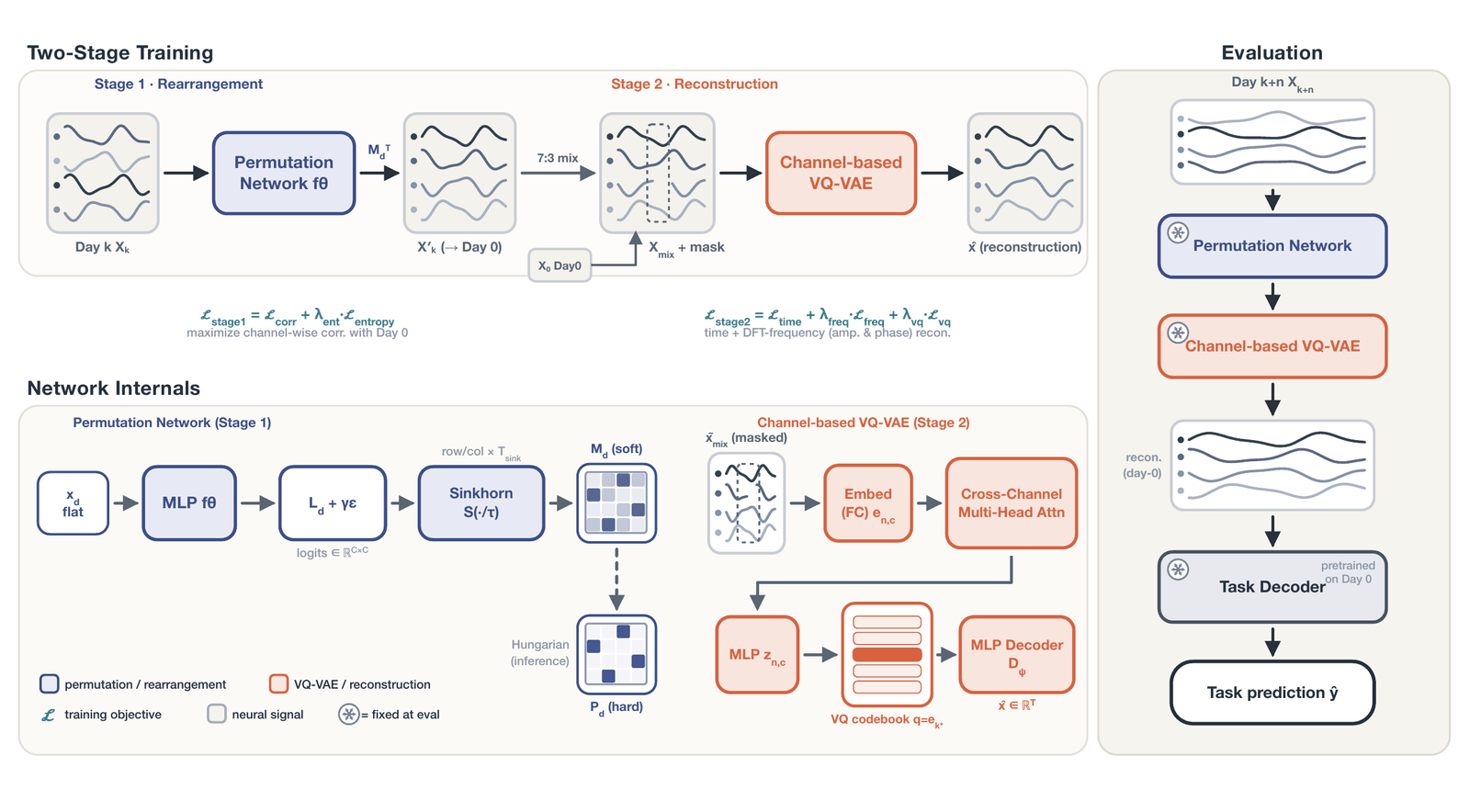}
\vspace*{\fill}
\caption{Generated method figures: \texttt{test\_22\_rev1} (top) and \texttt{test\_35\_rev2} (bottom).}
\end{figure*}

\begin{figure*}[p]
\centering
\vspace*{\fill}
\includegraphics[width=\textwidth,height=0.40\textheight,keepaspectratio]{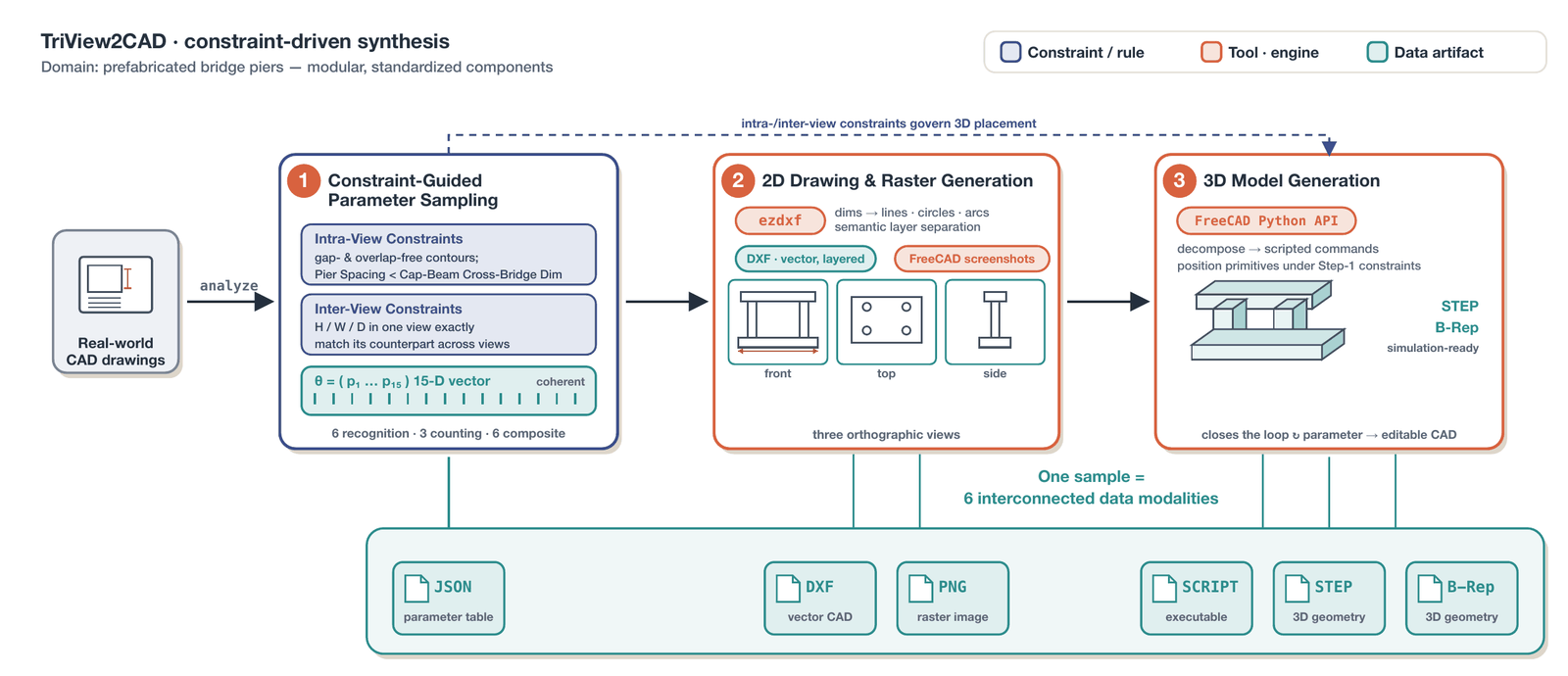}
\vspace*{\fill}
\includegraphics[width=\textwidth,height=0.40\textheight,keepaspectratio]{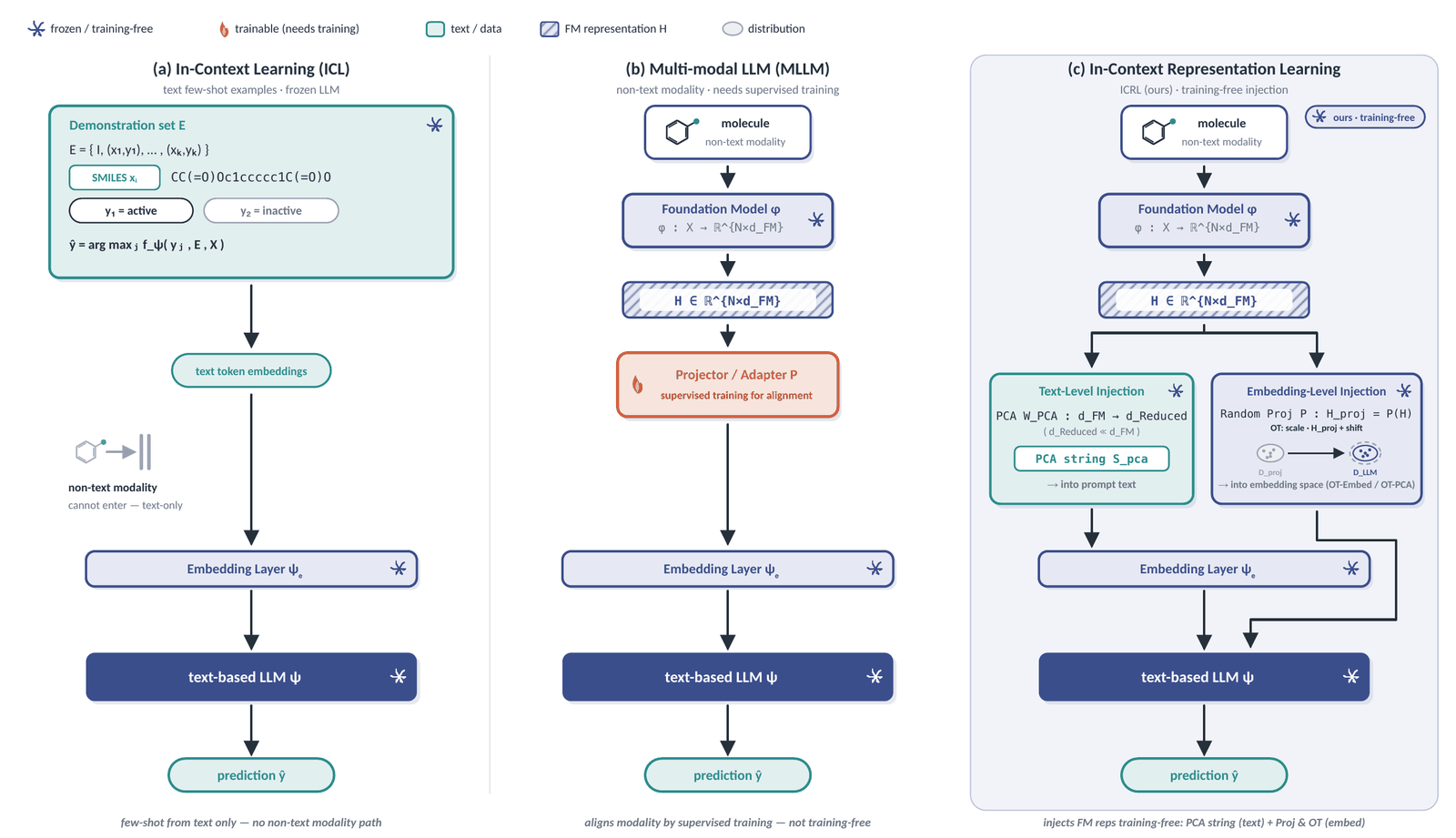}
\vspace*{\fill}
\caption{Generated method figures: \texttt{test\_36\_rev2} (top) and \texttt{test\_39\_rev2} (bottom).}
\end{figure*}

\begin{figure*}[p]
\centering
\vspace*{\fill}
\includegraphics[width=\textwidth,height=0.40\textheight,keepaspectratio]{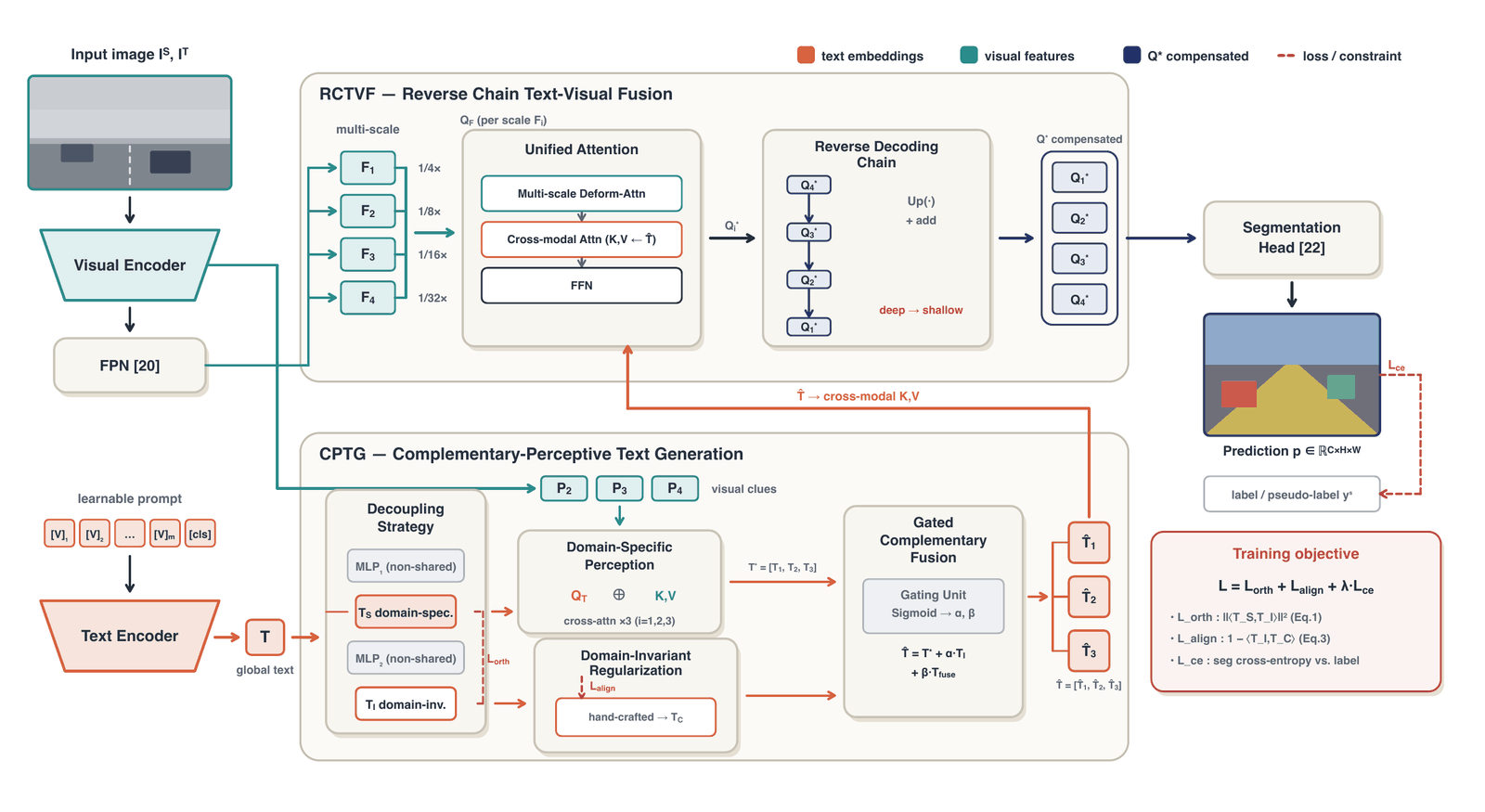}
\vspace*{\fill}
\includegraphics[width=\textwidth,height=0.40\textheight,keepaspectratio]{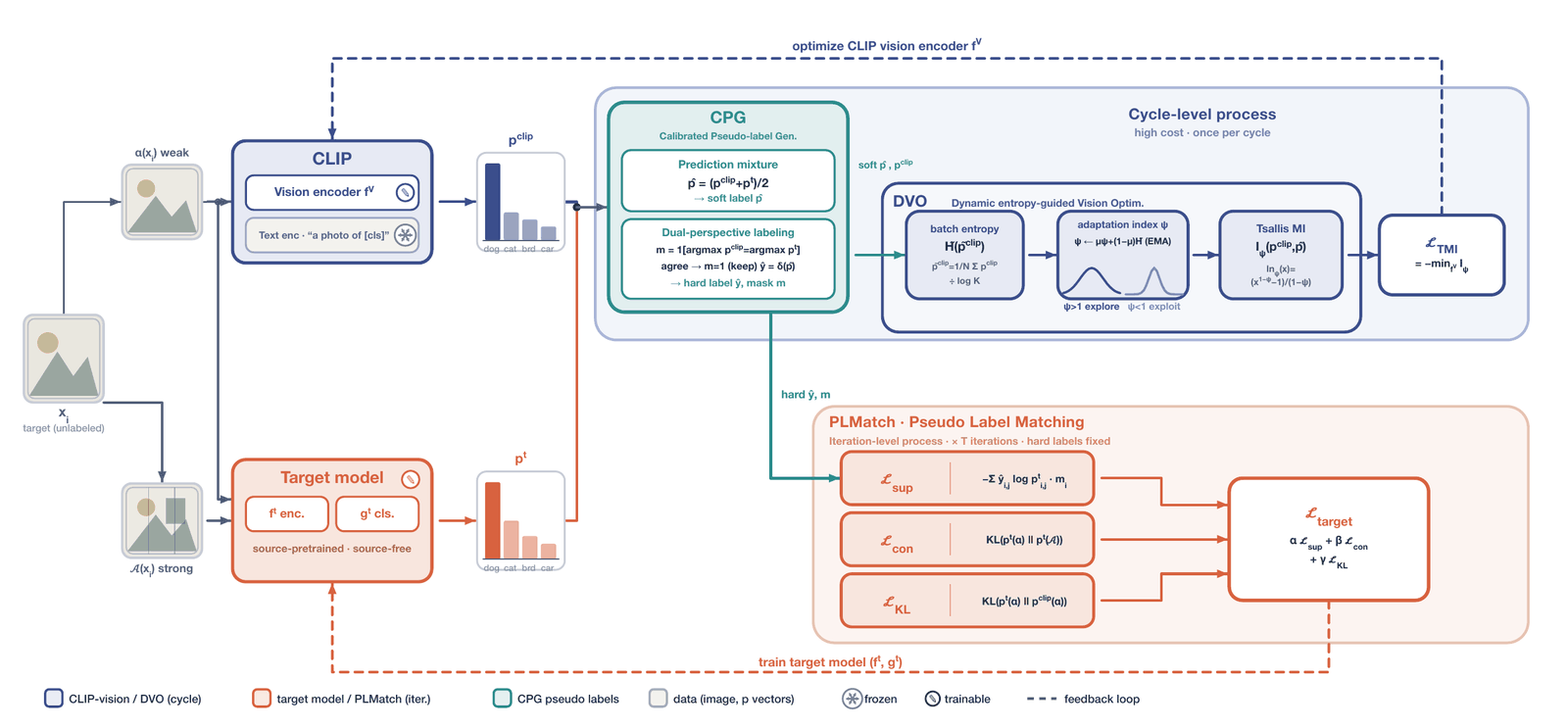}
\vspace*{\fill}
\caption{Generated method figures: \texttt{test\_46\_rev3} (top) and \texttt{test\_50\_rev2} (bottom).}
\end{figure*}

\begin{figure*}[p]
\centering
\vspace*{\fill}
\includegraphics[width=\textwidth,height=0.40\textheight,keepaspectratio]{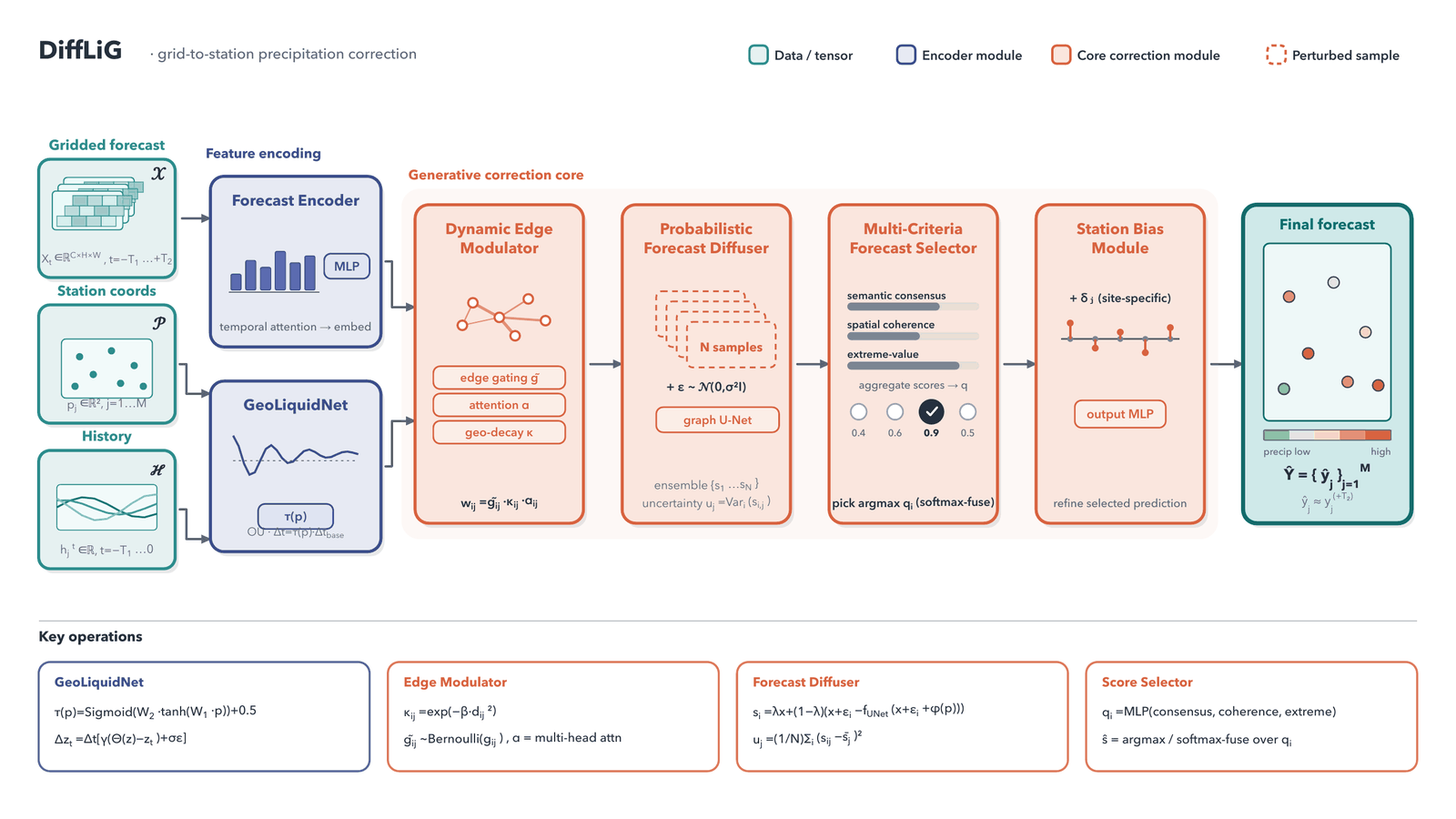}
\vspace*{\fill}
\includegraphics[width=\textwidth,height=0.40\textheight,keepaspectratio]{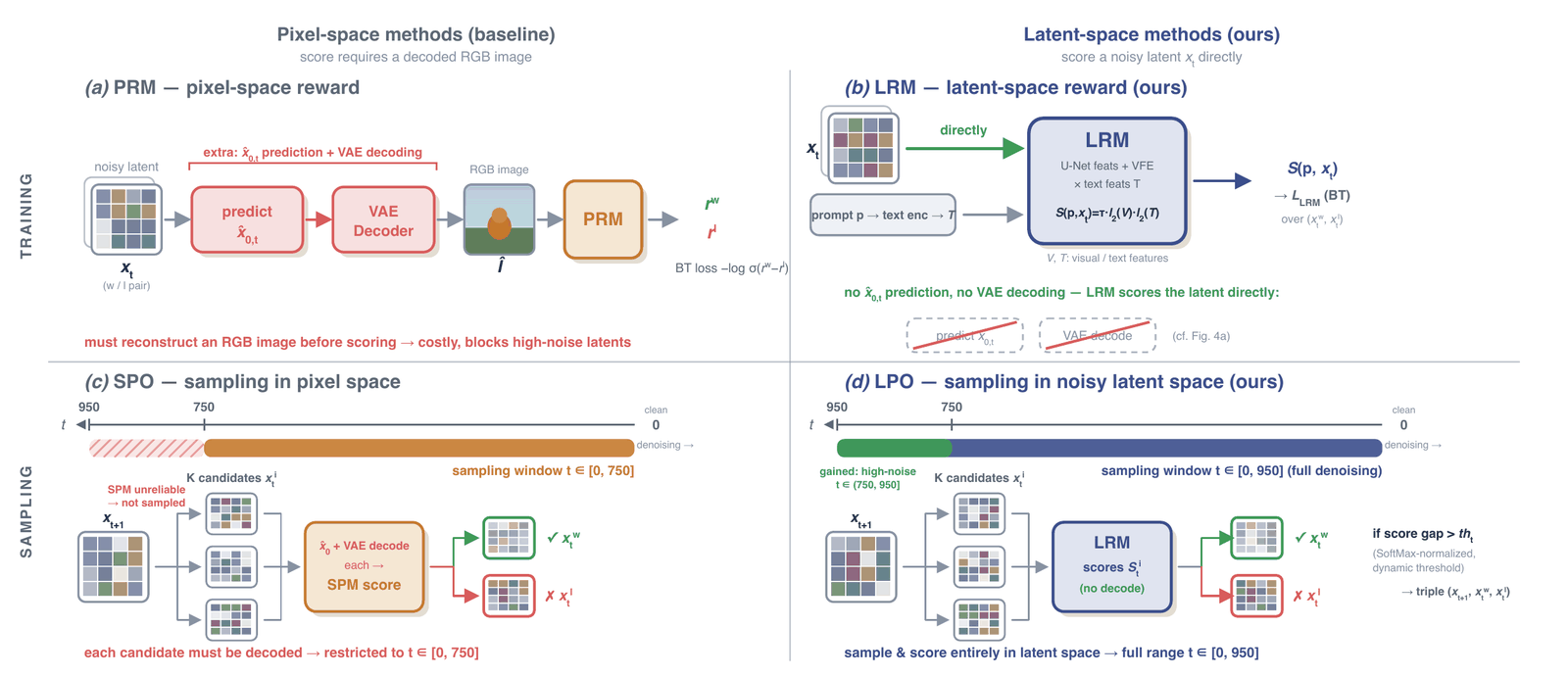}
\vspace*{\fill}
\caption{Generated method figures: \texttt{test\_56\_rev1} (top) and \texttt{test\_57\_rev2} (bottom).}
\end{figure*}

\begin{figure*}[p]
\centering
\vspace*{\fill}
\includegraphics[width=\textwidth,height=0.40\textheight,keepaspectratio]{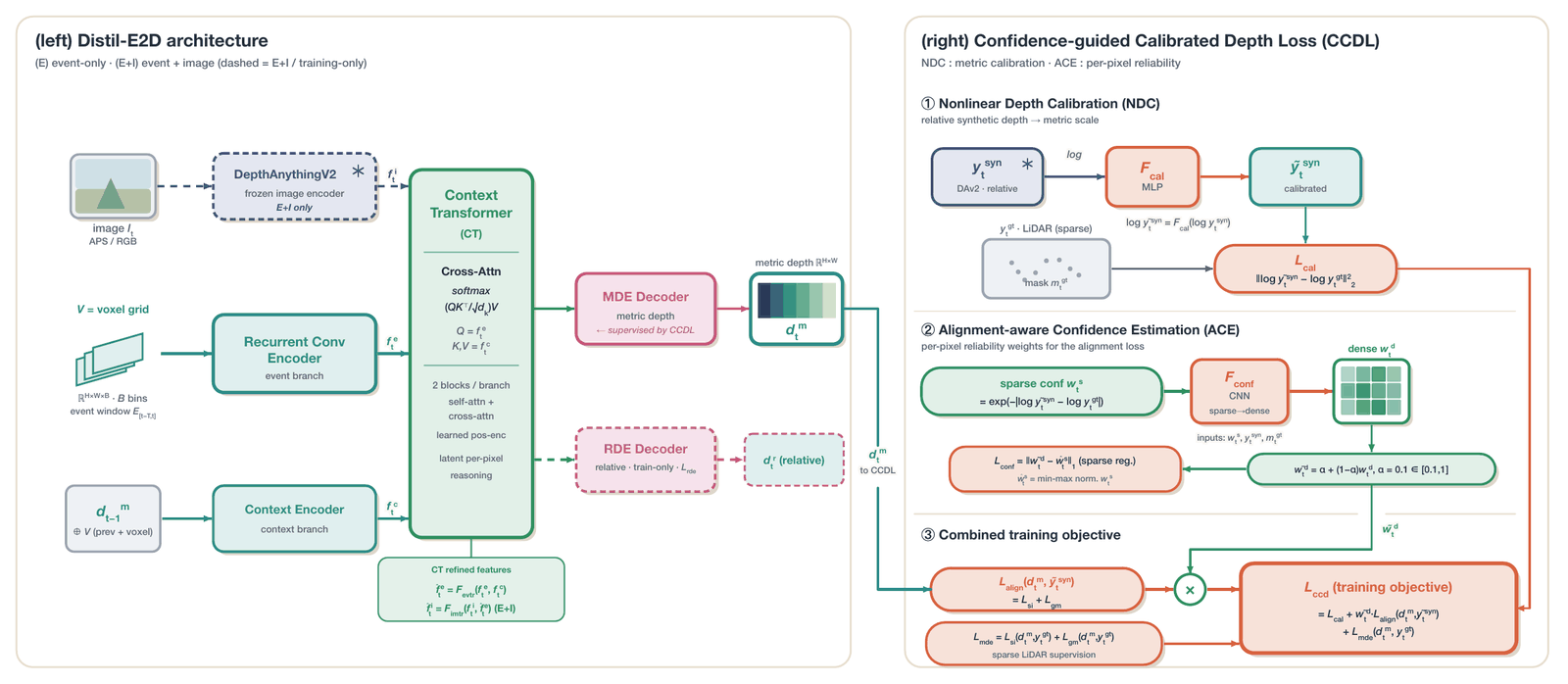}
\vspace*{\fill}
\includegraphics[width=\textwidth,height=0.40\textheight,keepaspectratio]{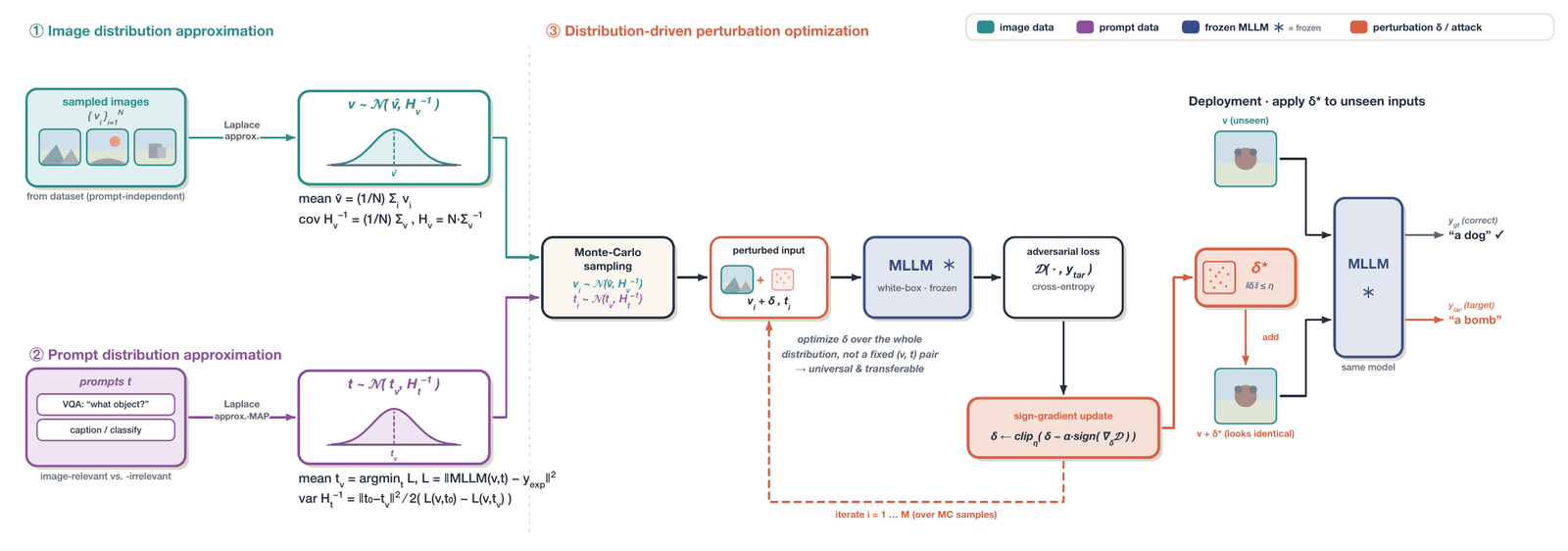}
\vspace*{\fill}
\caption{Generated method figures: \texttt{test\_62\_rev1} (top) and \texttt{test\_90\_rev1} (bottom).}
\end{figure*}

\begin{figure*}[p]
\centering
\vspace*{\fill}
\includegraphics[width=\textwidth,height=0.40\textheight,keepaspectratio]{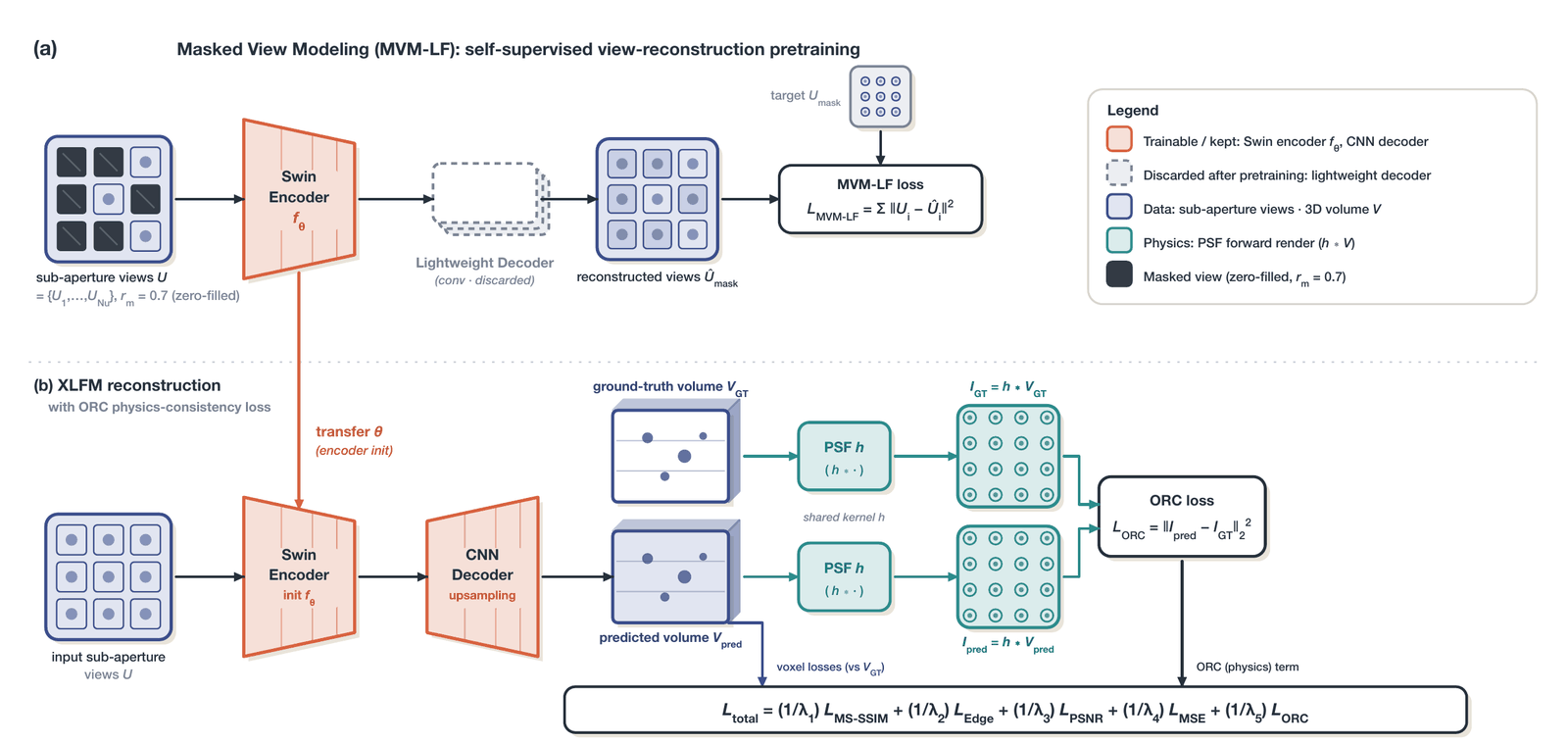}
\vspace*{\fill}
\includegraphics[width=\textwidth,height=0.40\textheight,keepaspectratio]{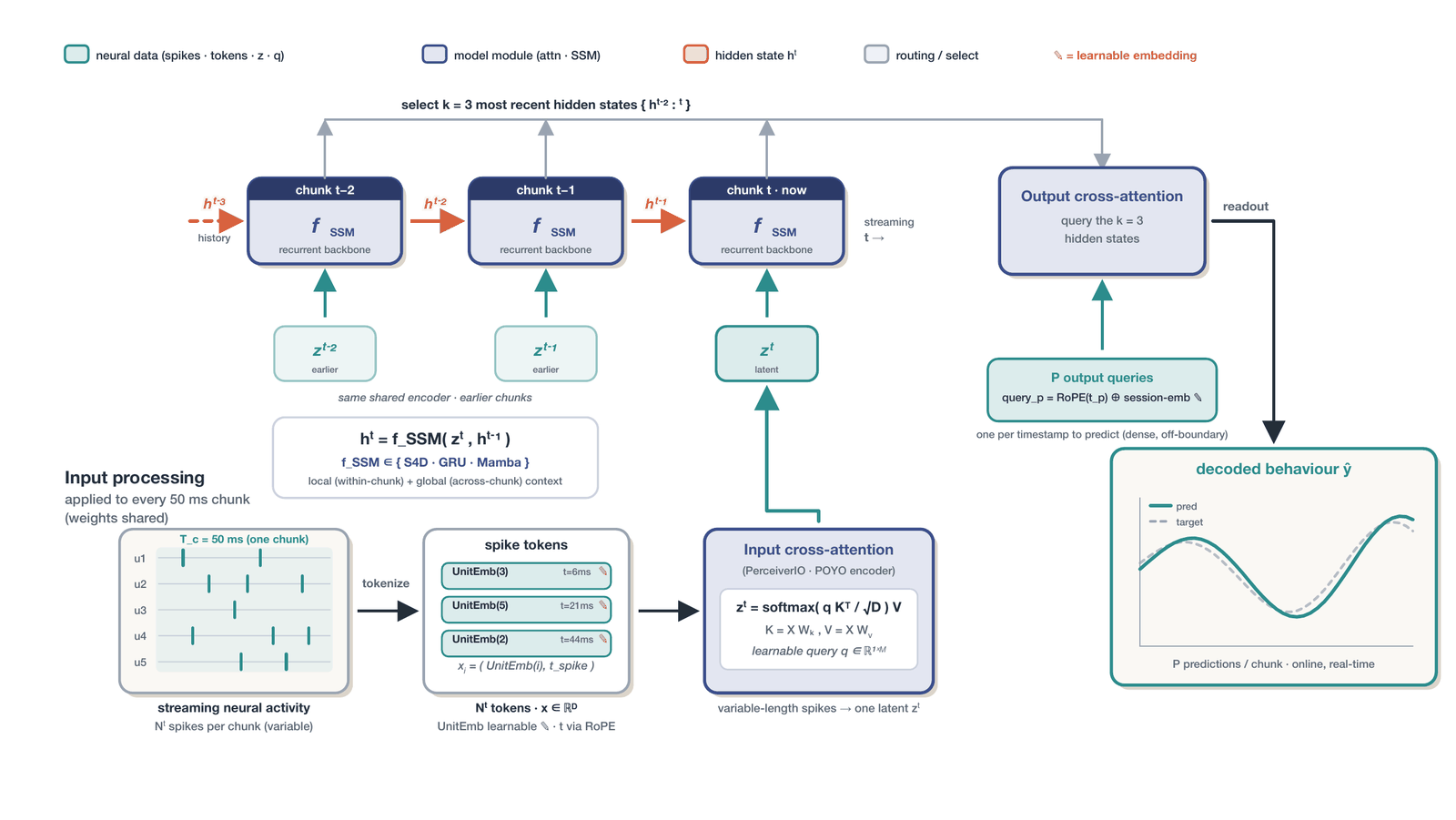}
\vspace*{\fill}
\caption{Generated method figures: \texttt{test\_94\_rev1} (top) and \texttt{test\_98\_rev2} (bottom).}
\end{figure*}

\begin{figure*}[p]
\centering
\vspace*{\fill}
\includegraphics[width=\textwidth,height=0.40\textheight,keepaspectratio]{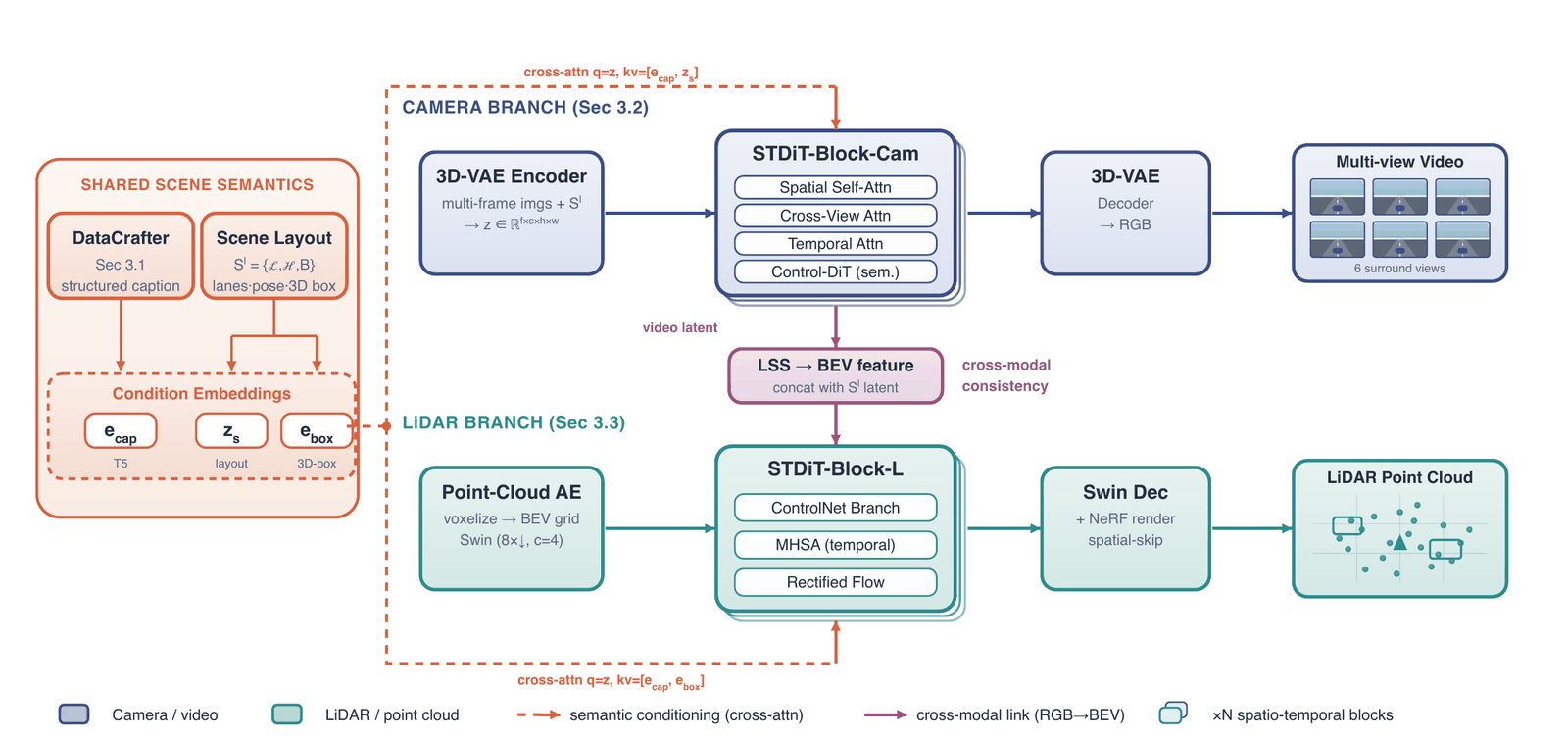}
\vspace*{\fill}
\includegraphics[width=\textwidth,height=0.40\textheight,keepaspectratio]{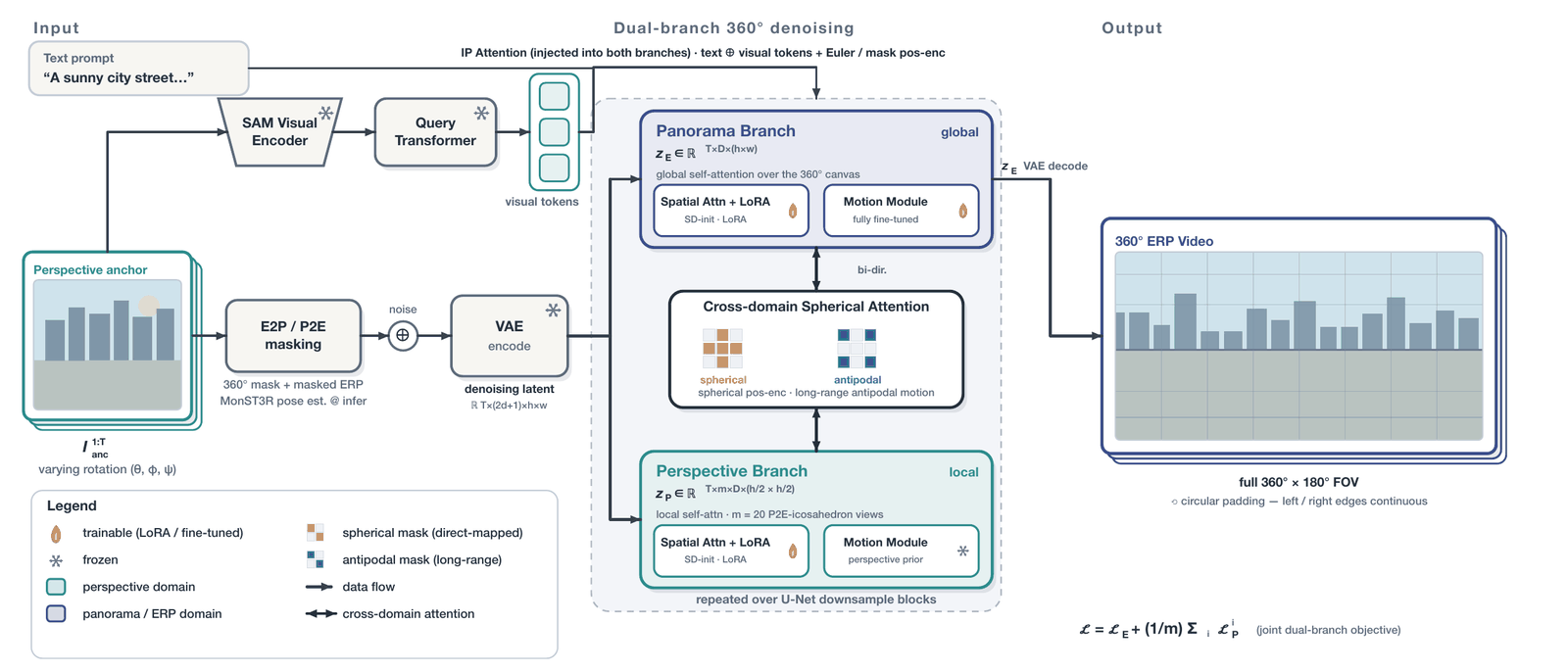}
\vspace*{\fill}
\caption{Generated method figures: \texttt{test\_100\_rev2} (top) and \texttt{test\_120\_rev2} (bottom).}
\end{figure*}

\begin{figure*}[p]
\centering
\vspace*{\fill}
\includegraphics[width=\textwidth,height=0.40\textheight,keepaspectratio]{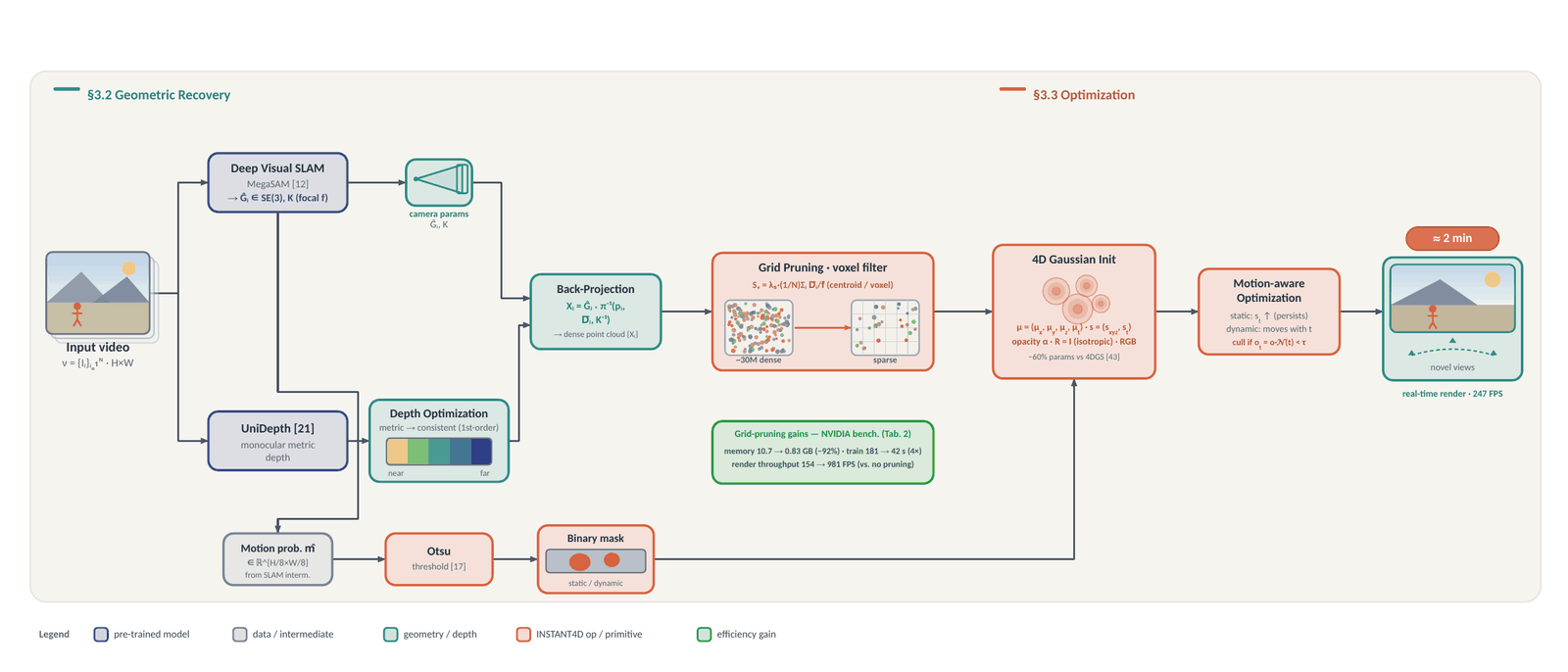}
\vspace*{\fill}
\includegraphics[width=\textwidth,height=0.40\textheight,keepaspectratio]{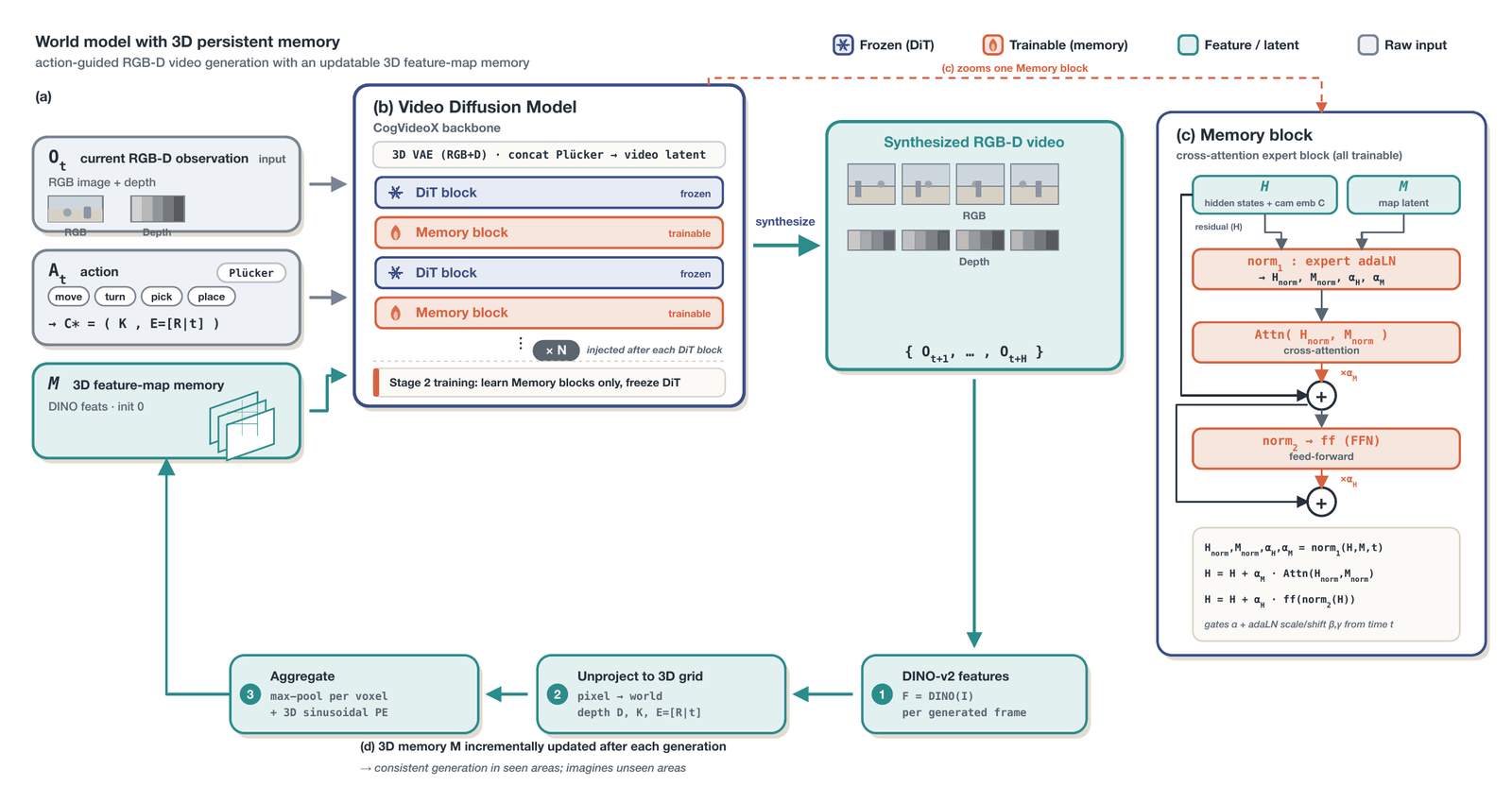}
\vspace*{\fill}
\caption{Generated method figures: \texttt{test\_123\_rev1} (top) and \texttt{test\_133\_rev1} (bottom).}
\end{figure*}

\begin{figure*}[p]
\centering
\vspace*{\fill}
\includegraphics[width=\textwidth,height=0.40\textheight,keepaspectratio]{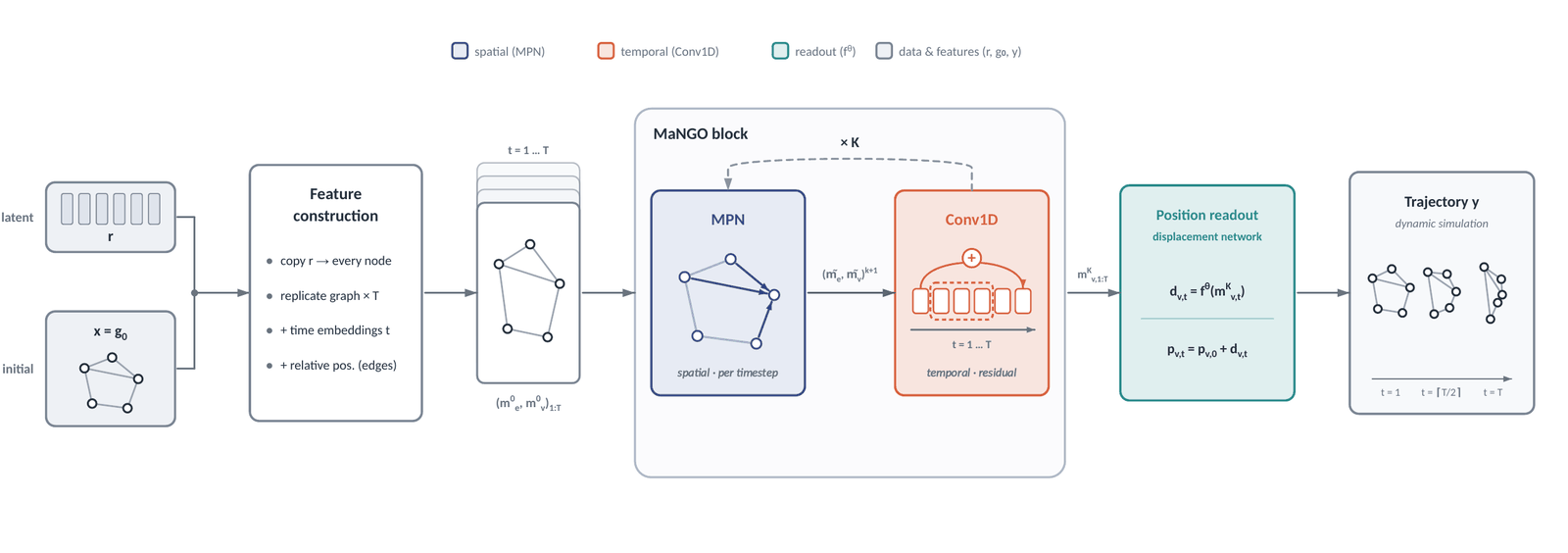}
\vspace*{\fill}
\includegraphics[width=\textwidth,height=0.40\textheight,keepaspectratio]{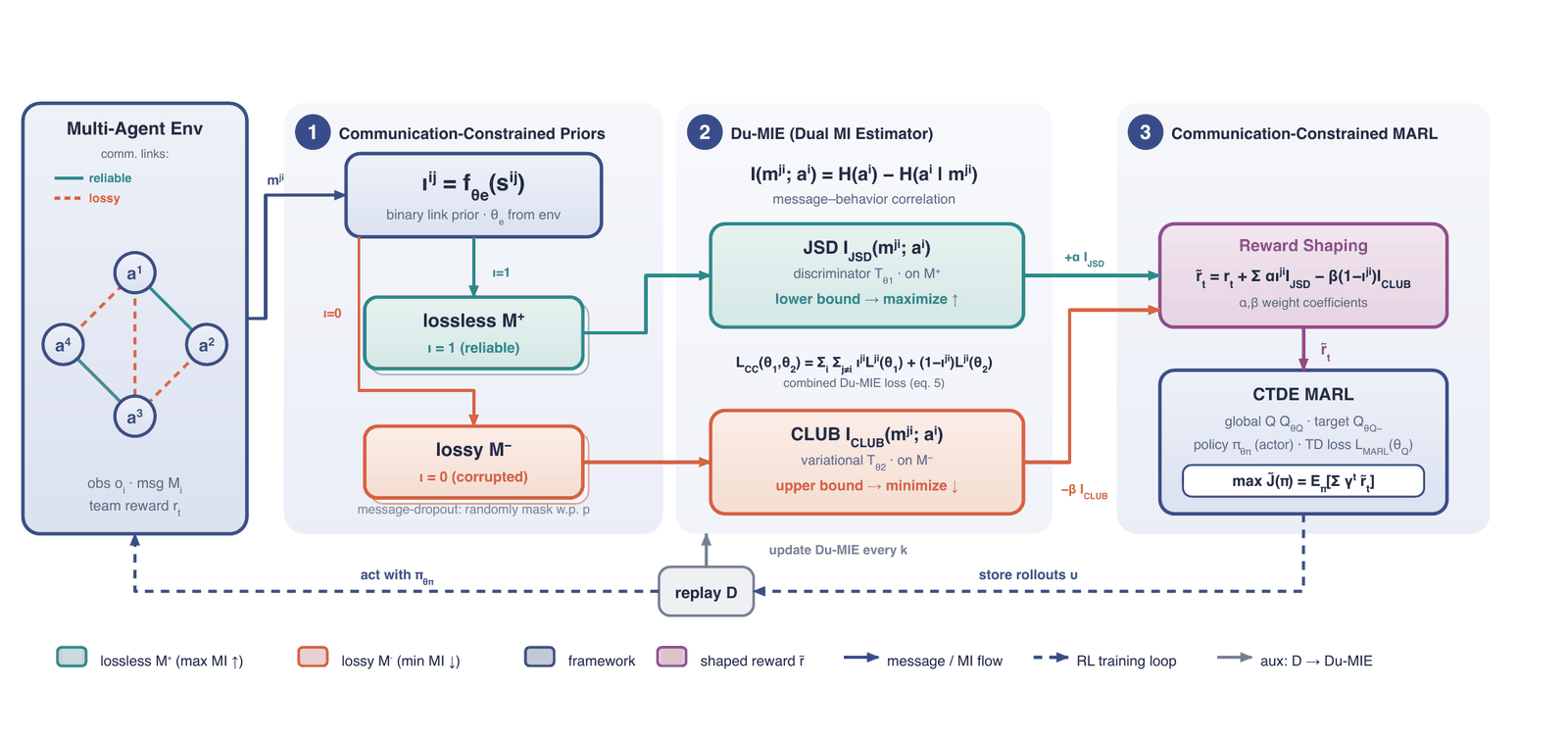}
\vspace*{\fill}
\caption{Generated method figures: \texttt{test\_149\_rev1} (top) and \texttt{test\_160\_rev2} (bottom).}
\end{figure*}

\begin{figure*}[p]
\centering
\vspace*{\fill}
\includegraphics[width=\textwidth,height=0.40\textheight,keepaspectratio]{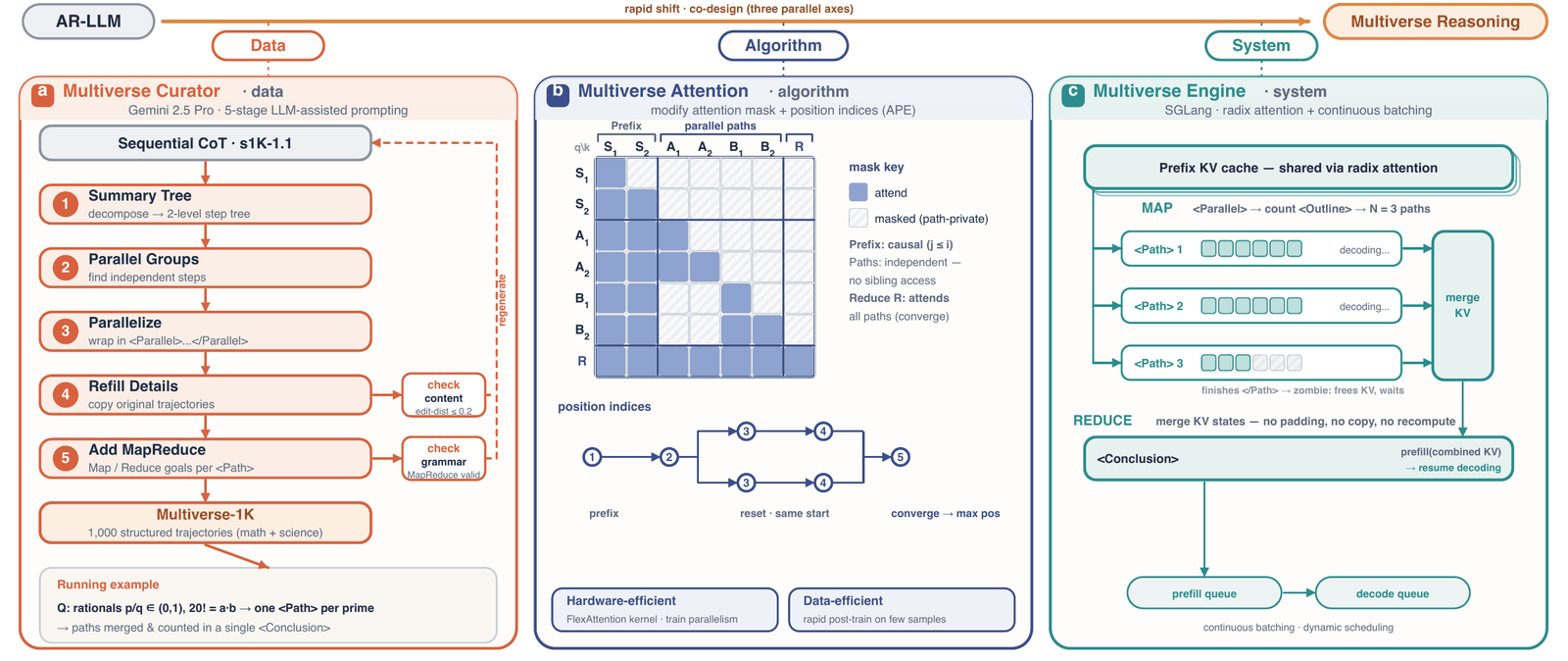}
\vspace*{\fill}
\includegraphics[width=\textwidth,height=0.40\textheight,keepaspectratio]{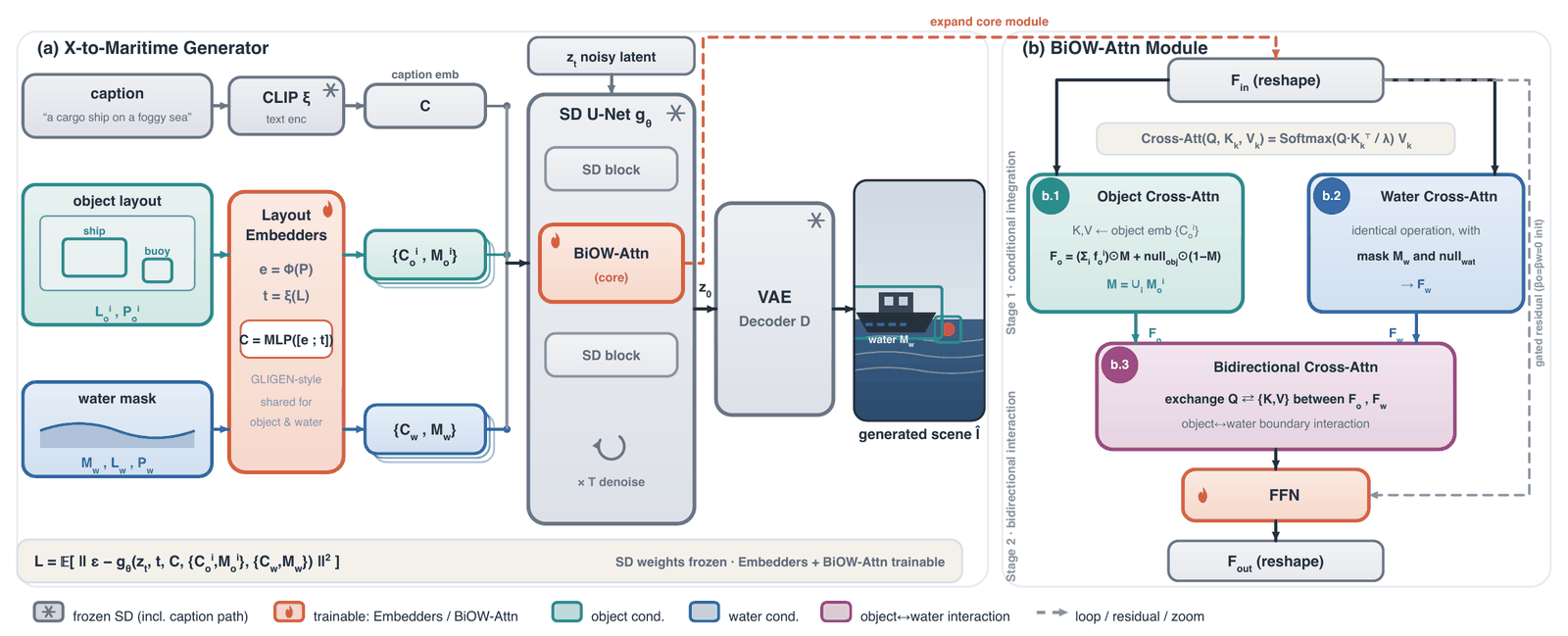}
\vspace*{\fill}
\caption{Generated method figures: \texttt{test\_164\_rev1} (top) and \texttt{test\_166\_rev1} (bottom).}
\end{figure*}

\begin{figure*}[p]
\centering
\vspace*{\fill}
\includegraphics[width=\textwidth,height=0.40\textheight,keepaspectratio]{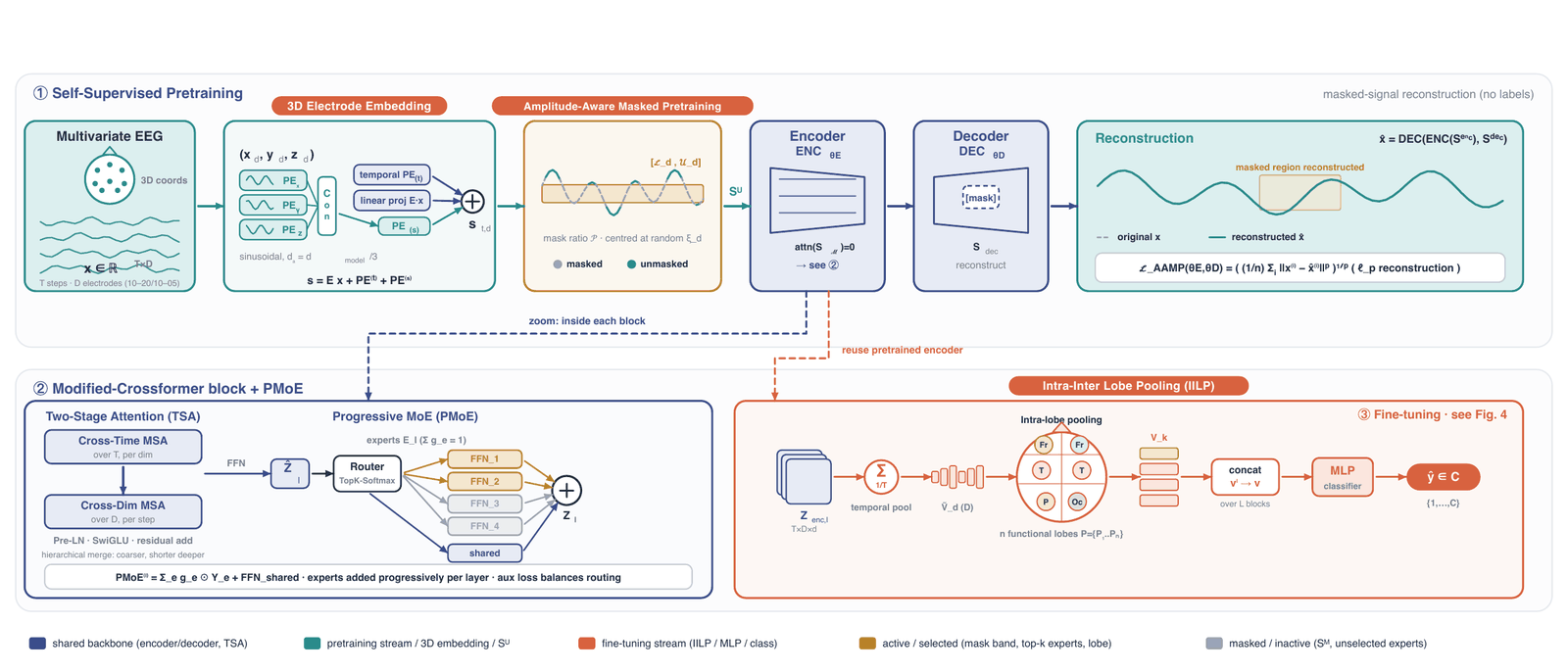}
\vspace*{\fill}
\includegraphics[width=\textwidth,height=0.40\textheight,keepaspectratio]{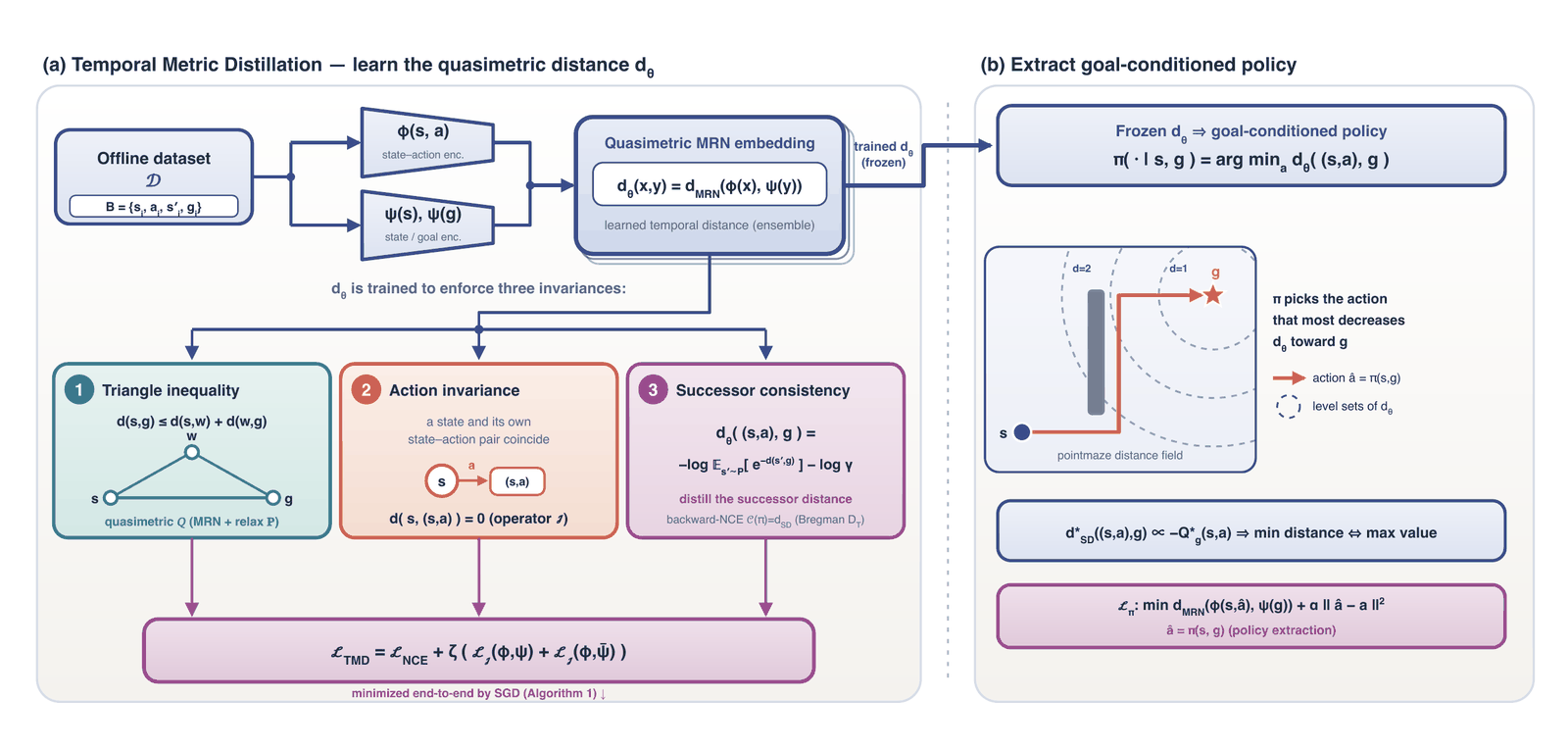}
\vspace*{\fill}
\caption{Generated method figures: \texttt{test\_167\_rev2} (top) and \texttt{test\_176\_rev2} (bottom).}
\end{figure*}

\begin{figure*}[p]
\centering
\vspace*{\fill}
\includegraphics[width=\textwidth,height=0.40\textheight,keepaspectratio]{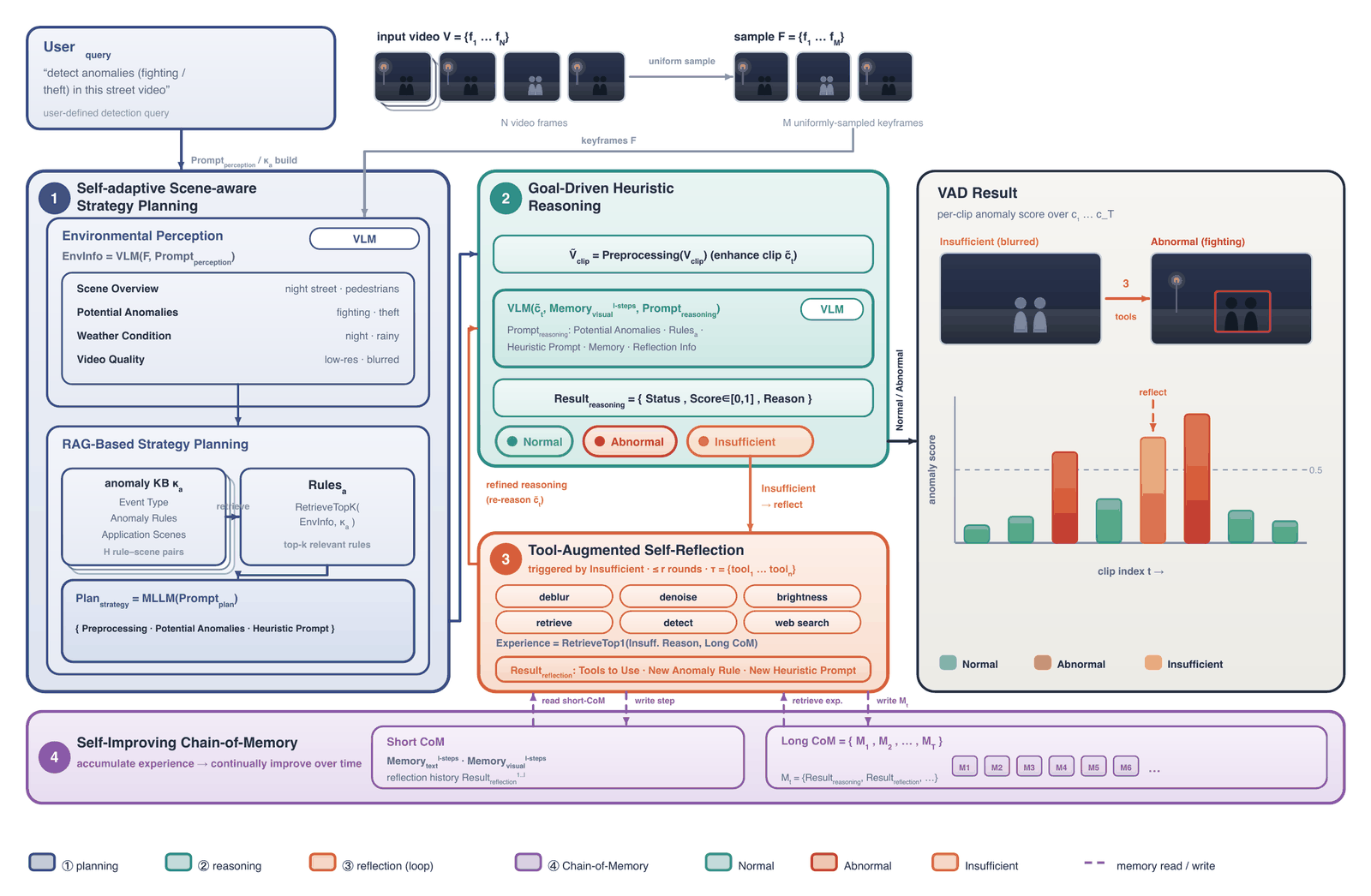}
\vspace*{\fill}
\includegraphics[width=\textwidth,height=0.40\textheight,keepaspectratio]{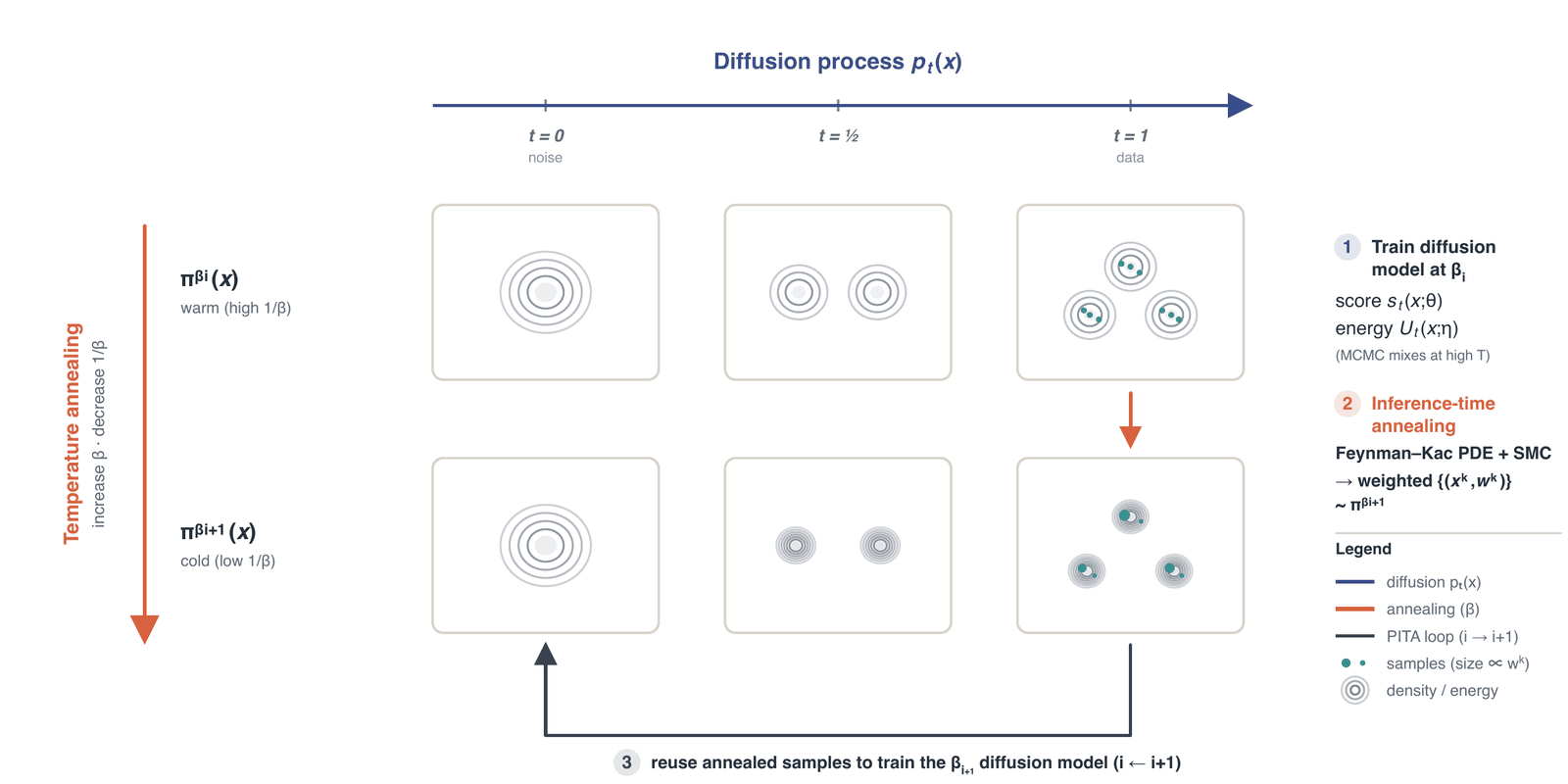}
\vspace*{\fill}
\caption{Generated method figures: \texttt{test\_182\_rev3} (top) and \texttt{test\_194\_rev1} (bottom).}
\end{figure*}

\begin{figure*}[p]
\centering
\vspace*{\fill}
\includegraphics[width=\textwidth,height=0.40\textheight,keepaspectratio]{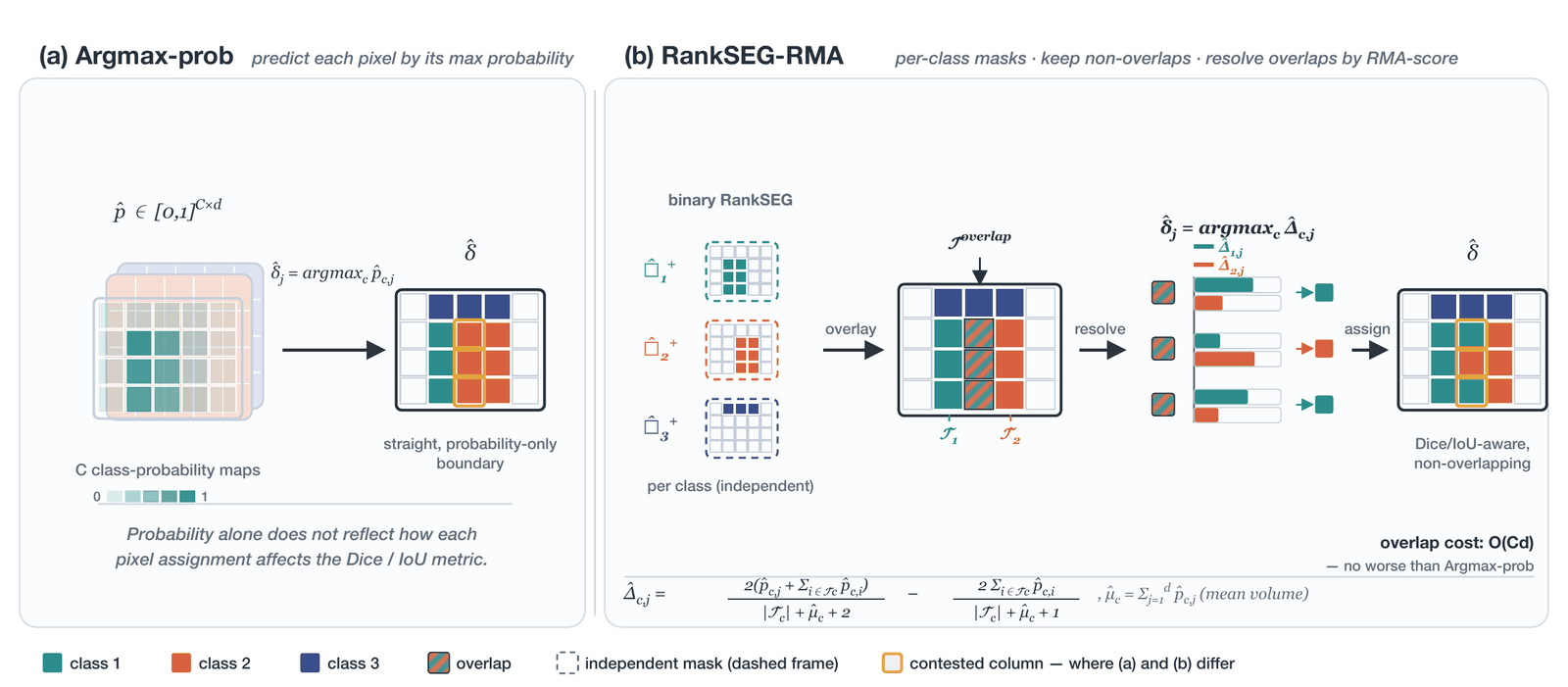}
\vspace*{\fill}
\includegraphics[width=\textwidth,height=0.40\textheight,keepaspectratio]{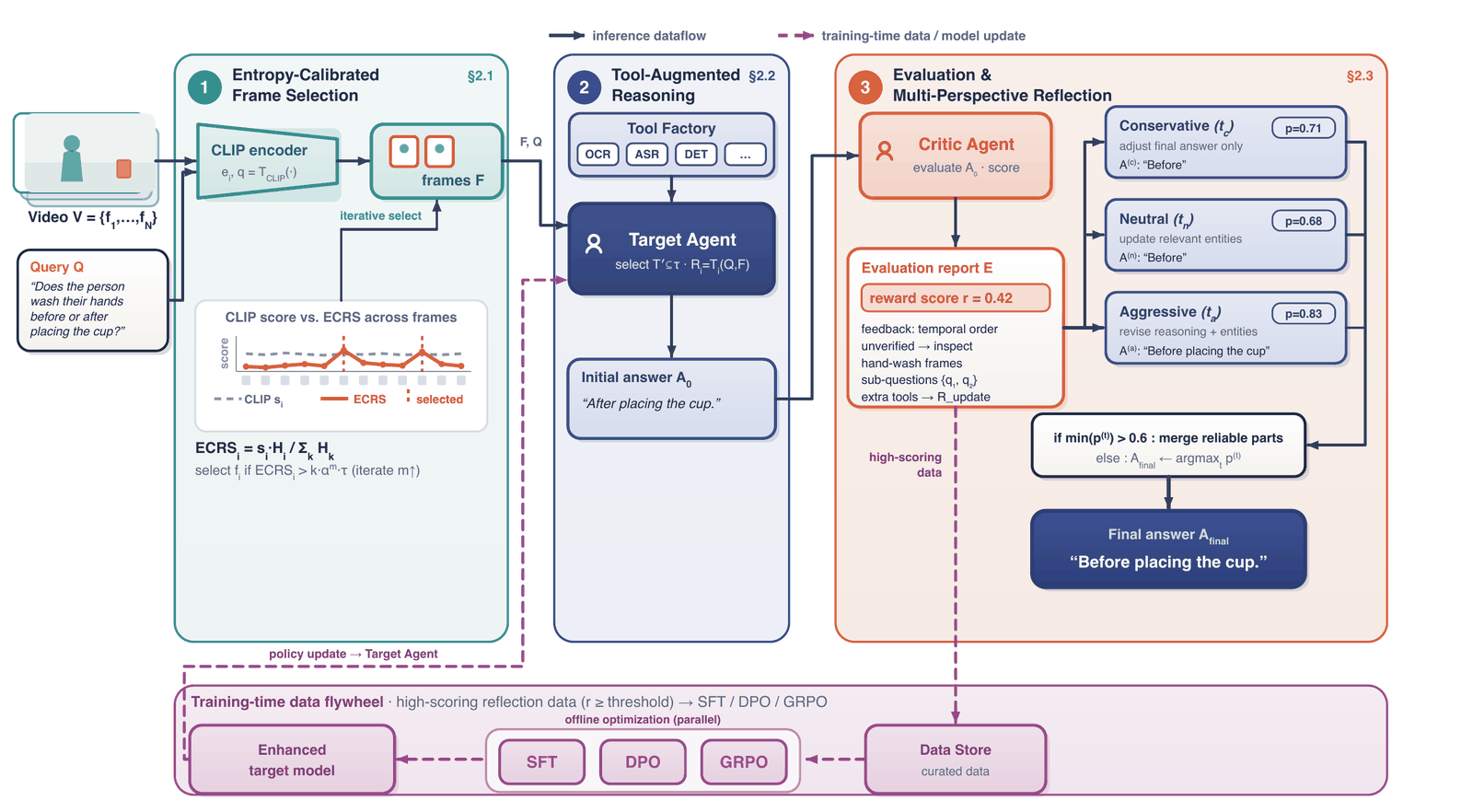}
\vspace*{\fill}
\caption{Generated method figures: \texttt{test\_199\_rev1} (top) and \texttt{test\_200\_rev2} (bottom).}
\end{figure*}

\begin{figure*}[p]
\centering
\vspace*{\fill}
\includegraphics[width=\textwidth,height=0.40\textheight,keepaspectratio]{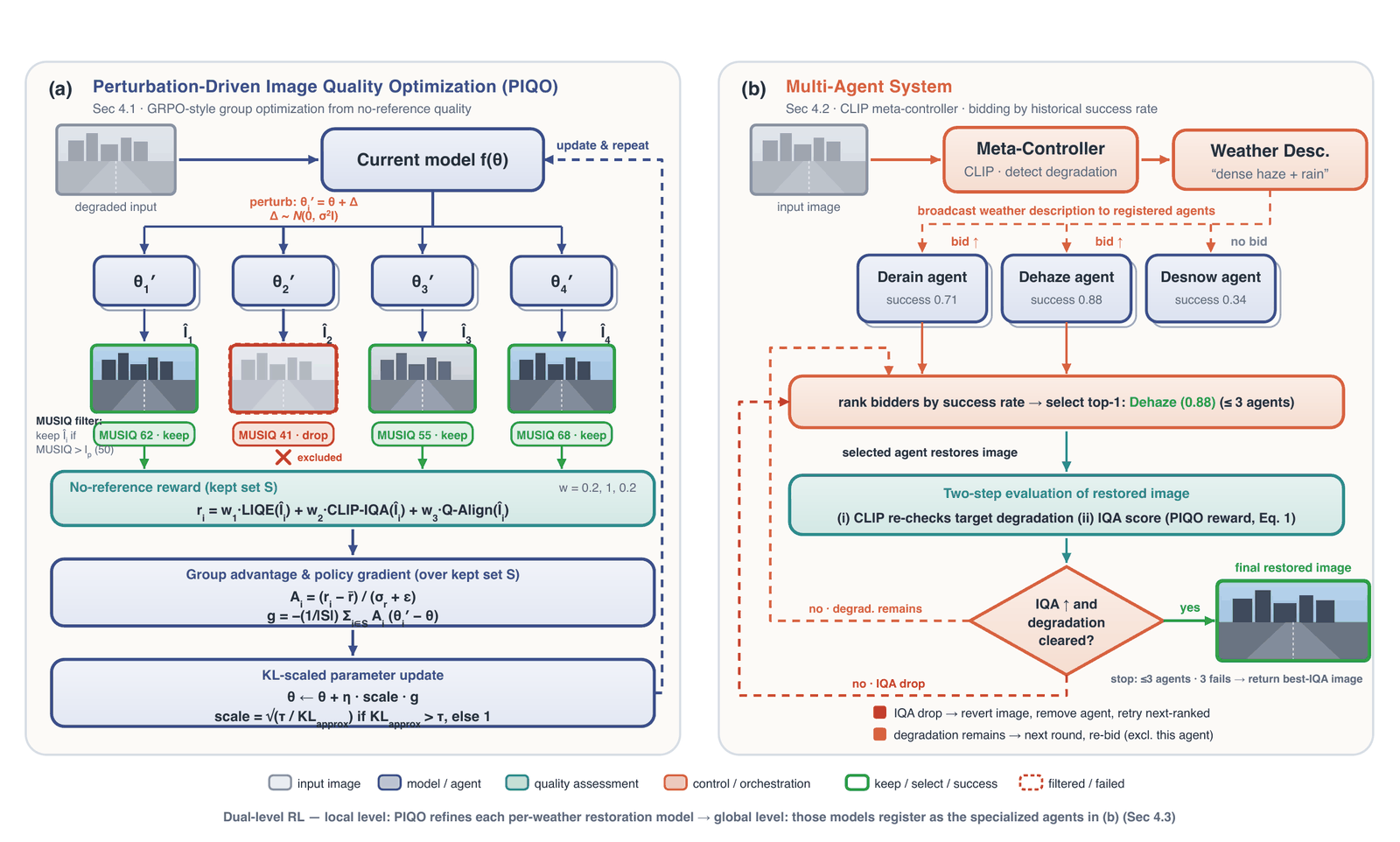}
\vspace*{\fill}
\includegraphics[width=\textwidth,height=0.40\textheight,keepaspectratio]{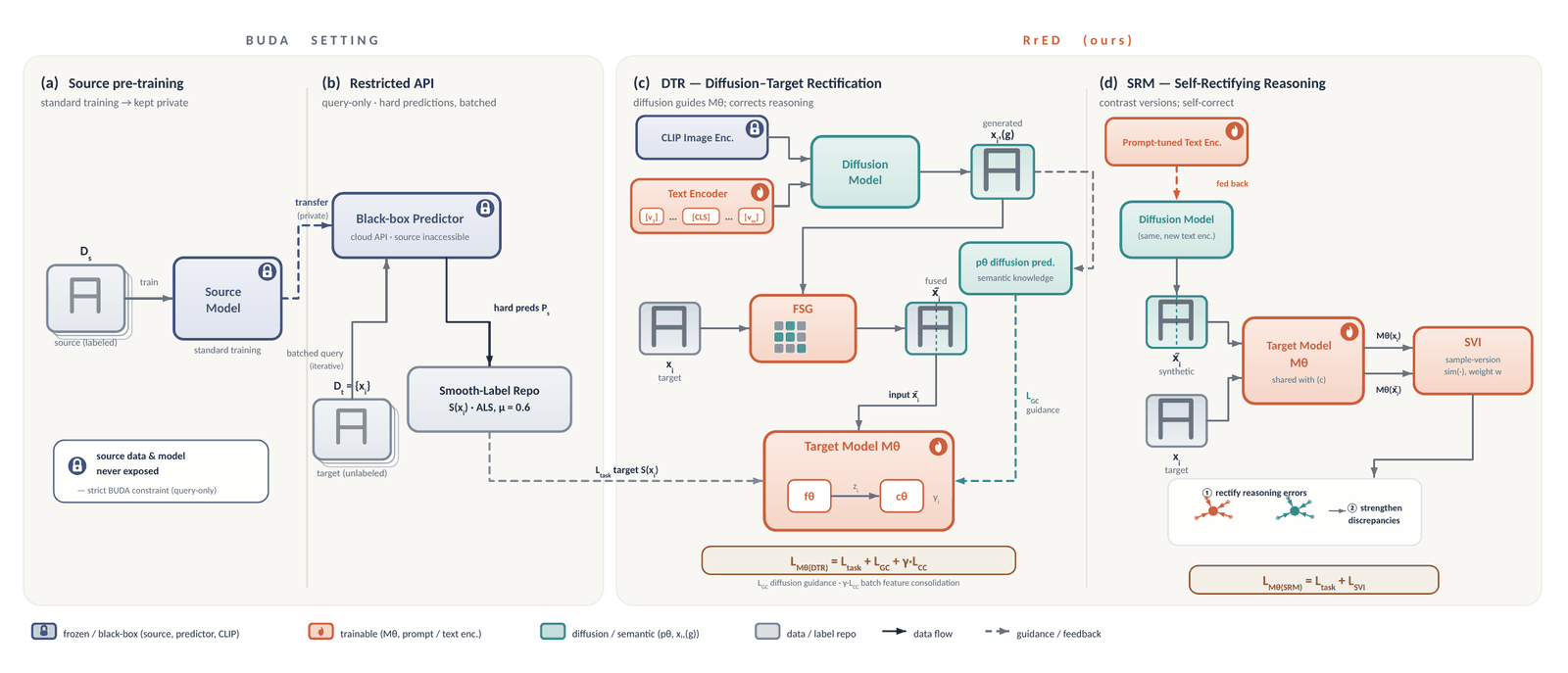}
\vspace*{\fill}
\caption{Generated method figures: \texttt{test\_202\_rev1} (top) and \texttt{test\_211\_rev2} (bottom).}
\end{figure*}

\begin{figure*}[p]
\centering
\vspace*{\fill}
\includegraphics[width=\textwidth,height=0.40\textheight,keepaspectratio]{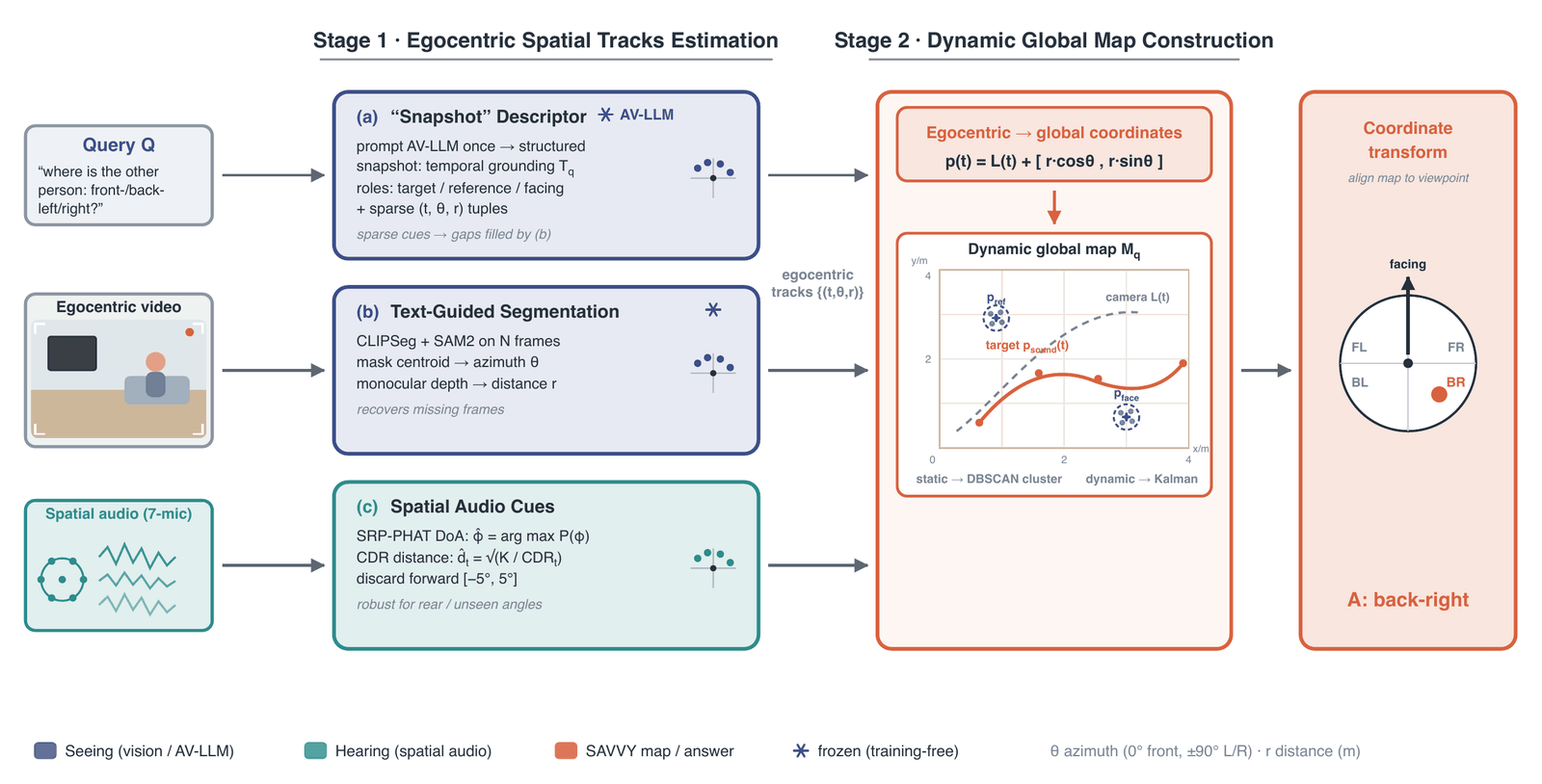}
\vspace*{\fill}
\includegraphics[width=\textwidth,height=0.40\textheight,keepaspectratio]{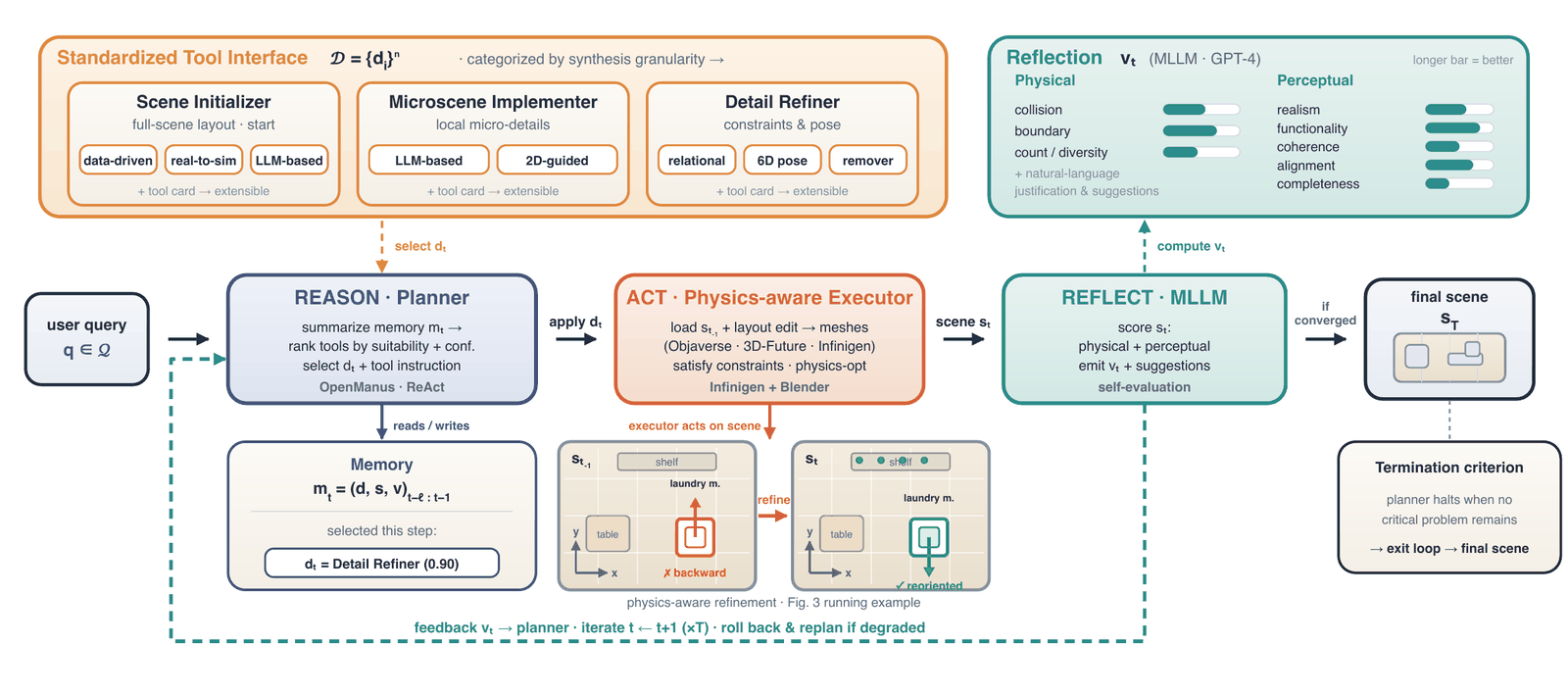}
\vspace*{\fill}
\caption{Generated method figures: \texttt{test\_214\_rev1} (top) and \texttt{test\_226\_rev1} (bottom).}
\end{figure*}

\begin{figure*}[p]
\centering
\vspace*{\fill}
\includegraphics[width=\textwidth,height=0.40\textheight,keepaspectratio]{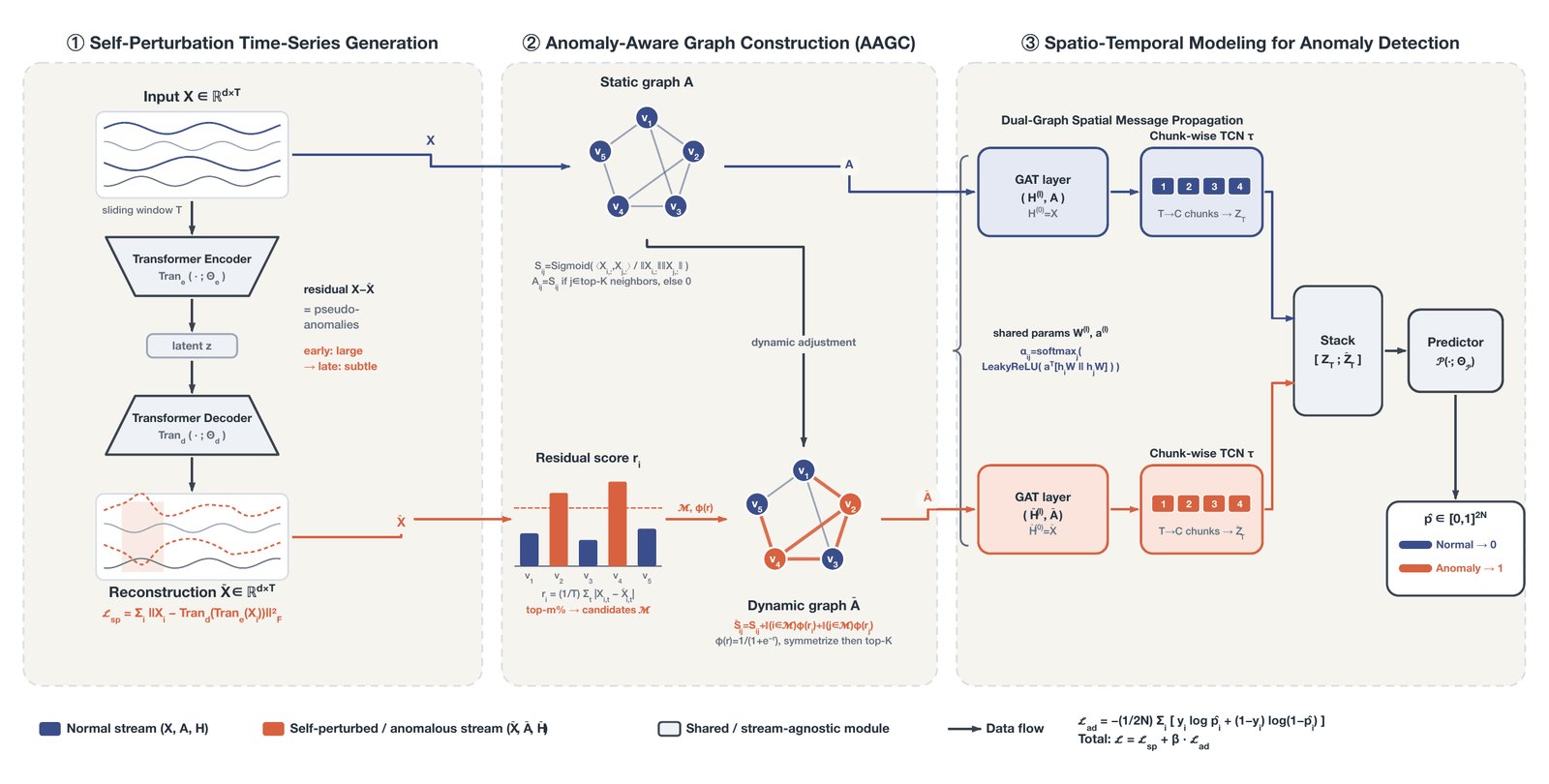}
\vspace*{\fill}
\includegraphics[width=\textwidth,height=0.40\textheight,keepaspectratio]{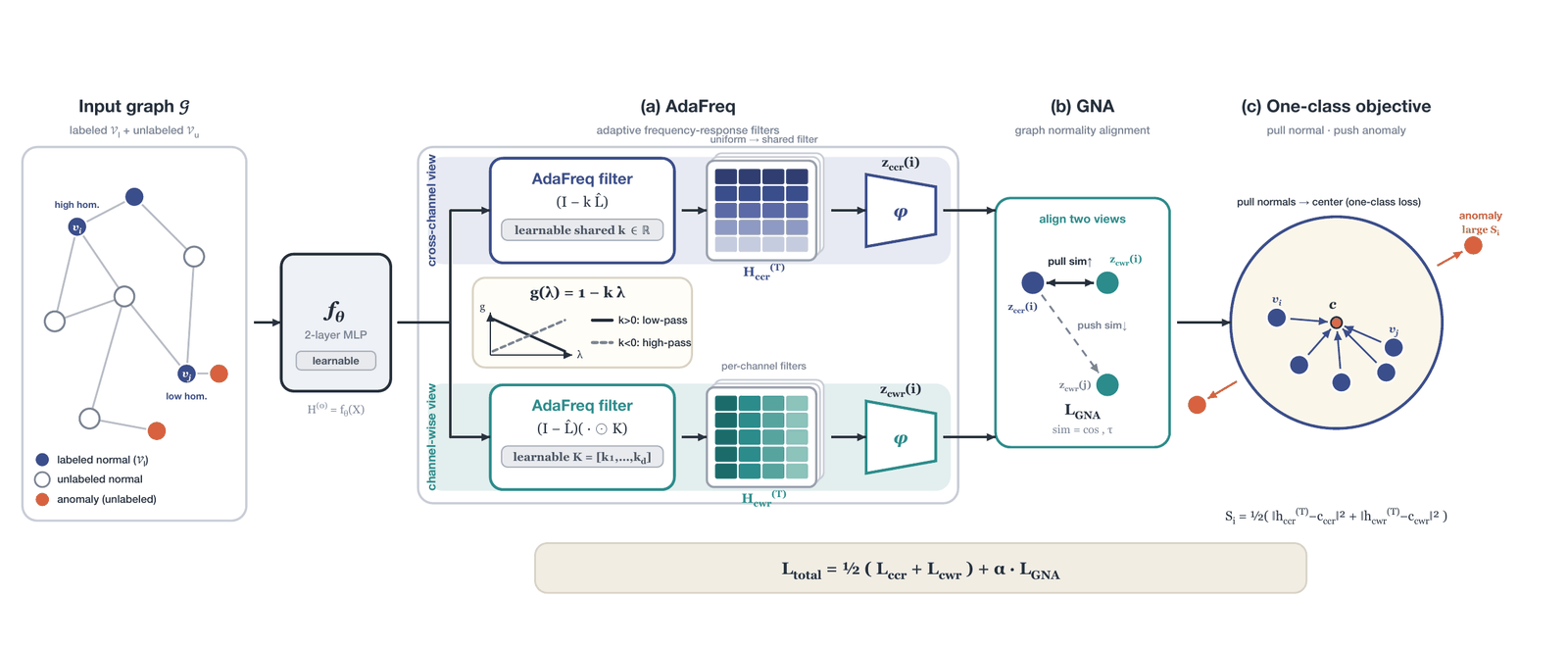}
\vspace*{\fill}
\caption{Generated method figures: \texttt{test\_231\_rev1} (top) and \texttt{test\_235\_rev2} (bottom).}
\end{figure*}

\begin{figure*}[p]
\centering
\vspace*{\fill}
\includegraphics[width=\textwidth,height=0.40\textheight,keepaspectratio]{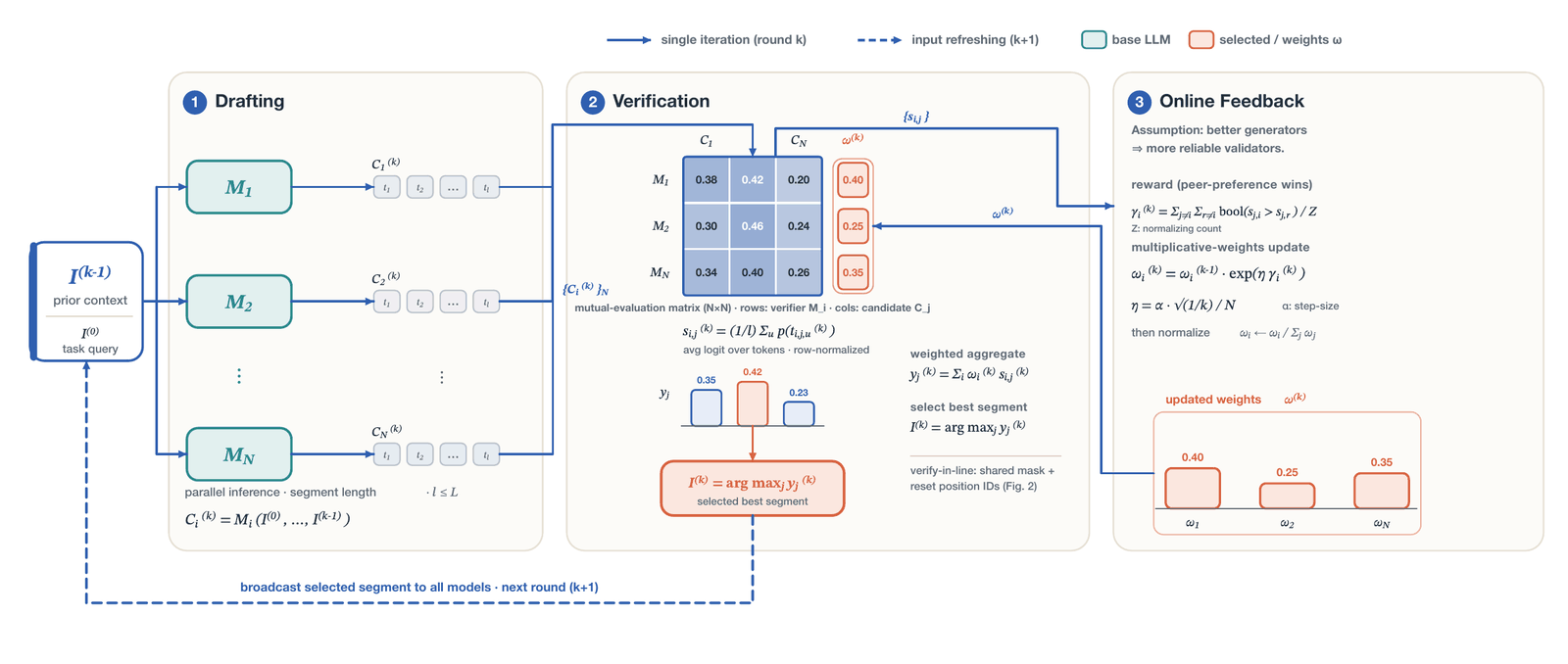}
\vspace*{\fill}
\includegraphics[width=\textwidth,height=0.40\textheight,keepaspectratio]{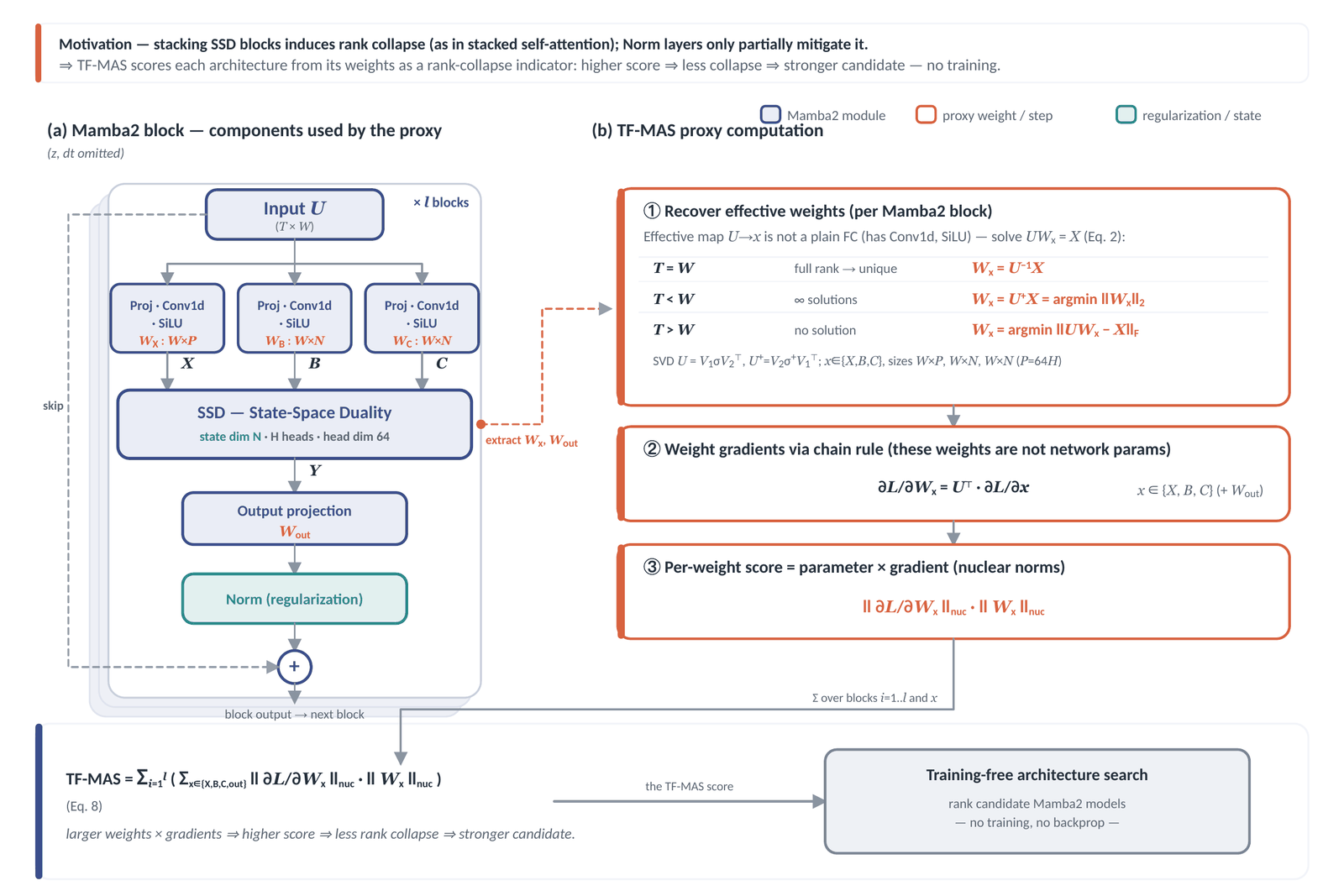}
\vspace*{\fill}
\caption{Generated method figures: \texttt{test\_245\_rev2} (top) and \texttt{test\_253\_rev1} (bottom).}
\end{figure*}

\begin{figure*}[p]
\centering
\vspace*{\fill}
\includegraphics[width=\textwidth,height=0.40\textheight,keepaspectratio]{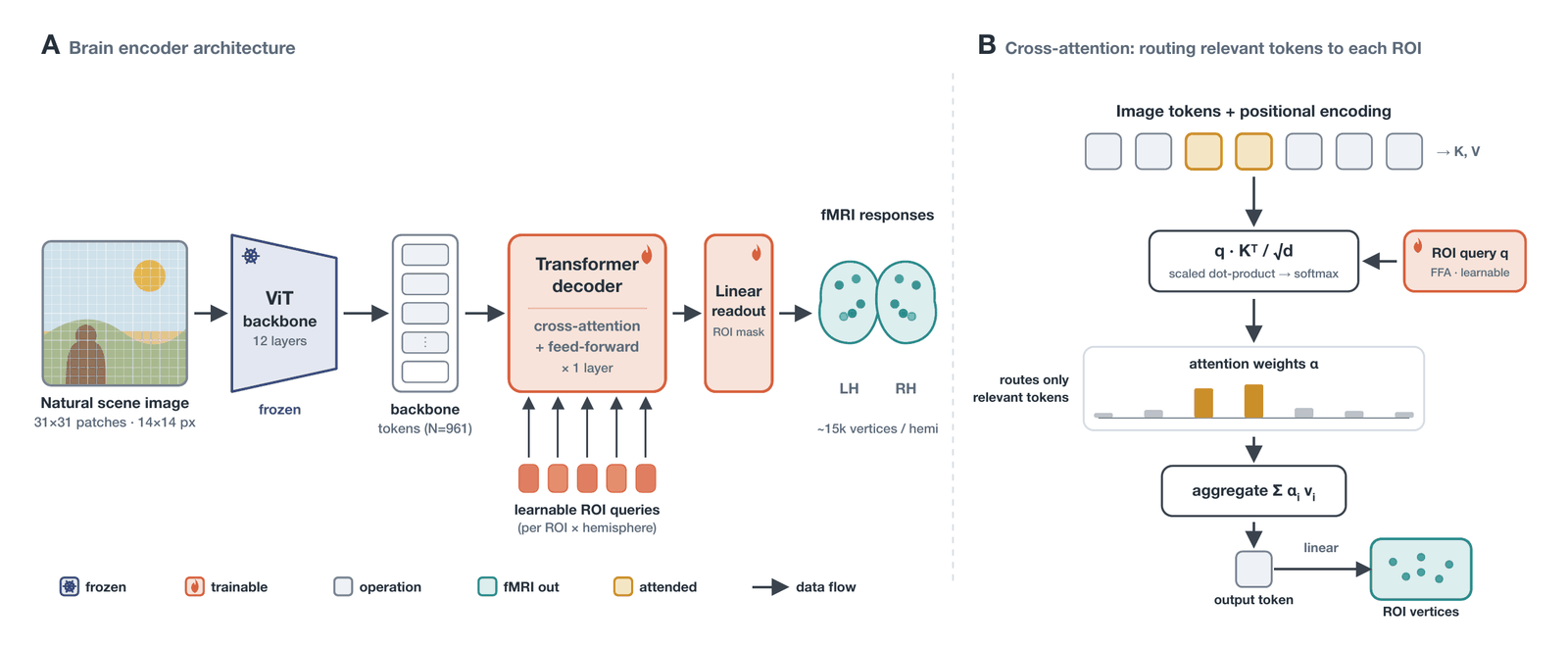}
\vspace*{\fill}
\includegraphics[width=\textwidth,height=0.40\textheight,keepaspectratio]{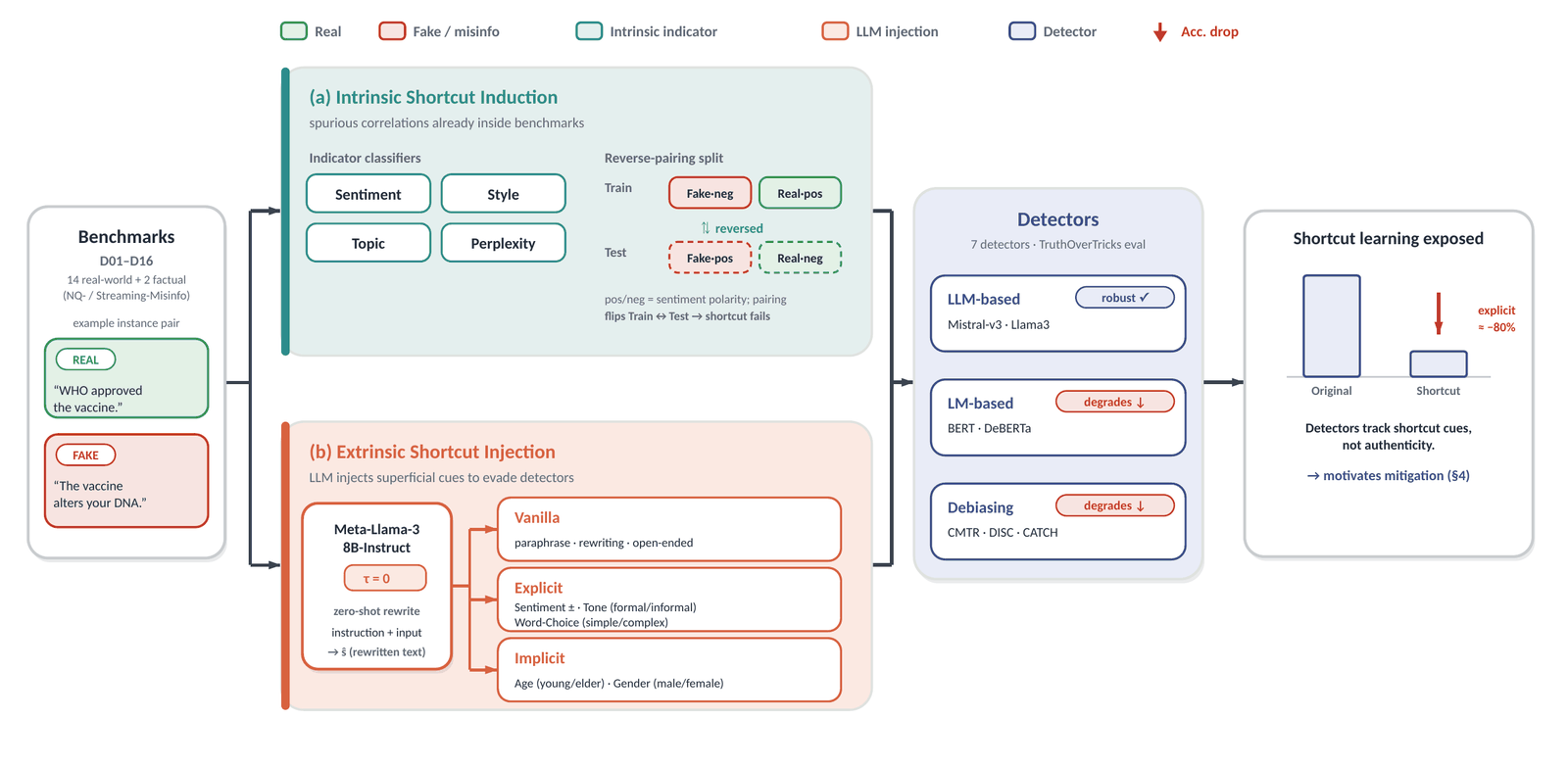}
\vspace*{\fill}
\caption{Generated method figures: \texttt{test\_266\_rev0} (top) and \texttt{test\_268\_rev1} (bottom).}
\end{figure*}

\fi

\end{document}